\RequirePackage{fix-cm}
\documentclass[10pt,twocolumn]{article}

\usepackage[letterpaper,margin=14.0mm,columnsep=5.5mm]{geometry}
\usepackage[T1]{fontenc}

\usepackage[scaled=0.92]{helvet}
\usepackage[scaled=0.90]{zi4}
\usepackage{amsmath,amssymb,amsthm,mathtools}
\usepackage{booktabs}
\usepackage{tabularx}
\usepackage{array}
\usepackage{xcolor}
\usepackage{microtype}
\usepackage{tikz}
\usetikzlibrary{arrows.meta,positioning,shapes.geometric,fit,calc}
\PassOptionsToPackage{hyphens}{url}
\usepackage{hyperref}

\definecolor{primary}{RGB}{15,41,66}
\definecolor{accent}{RGB}{11,87,208}
\definecolor{alert}{RGB}{179,38,30}
\definecolor{warn}{RGB}{180,83,9}
\definecolor{okgreen}{RGB}{21,128,61}
\definecolor{surface}{RGB}{244,247,251}
\definecolor{bordergray}{RGB}{180,192,208}

\newif\ifanonymous
\ifdefined\ANONBUILD
  \anonymoustrue
\else
  \anonymousfalse
\fi

\newcommand{\SysName}{\ifanonymous RefSpec\else KedgeSpec\fi}
\newcommand{\ExtName}{\ifanonymous ExtLeaf\else KedgeFlow\fi}

\newcommand{\ApiVer}{\ifanonymous acac/v0.8\else kedgespec/v0.8\fi}
\newcommand{\CliCmd}{\ifanonymous acac\else kedgespec\fi}
\newcommand{\RepoUrl}{\ifanonymous\code{anonymous.4open.science/r/acac-artifact}\else\code{github.com/openkedge/kedgespec}\fi}
\newcommand{\FullRepoUrl}{\ifanonymous\url{https://anonymous.4open.science/r/acac-artifact}\else\url{https://github.com/openkedge/kedgespec}\fi}
\newcommand{\CommitSha}{\ifanonymous\code{anon-impl}\else\code{93329cad}\fi}
\newcommand{\FullCommitSha}{\ifanonymous\code{anon-impl-commit}\else\code{93329cadafb270579530\allowbreak 0fbb3574cafd86c56cc2}\fi}
\newcommand{\HistCommitSha}{\ifanonymous\code{anon-hist}\else\code{97ecd67b}\fi}
\newcommand{\HarnessSha}{\ifanonymous\code{anon-harn}\else\code{61b6d743}\fi}
\newcommand{\ArtifactSha}{\ifanonymous\code{anon-snap}\else\code{28618040}\fi}
\newcommand{\PriorArtifactSha}{\ifanonymous\code{anon-base}\else\code{09e54e5f}\fi}
\newcommand{\CiBaseSha}{\ifanonymous\code{anon-ci-base}\else\code{e49718d1}\fi}
\newcommand{\ExtSha}{\ifanonymous\code{anon-ext}\else\code{abfe6a40}\fi}

\newcommand{\CiRunId}{\ifanonymous\code{anon-ext-ci}\else\code{46780877691}\fi}
\newcommand{\CiRefRunId}{\ifanonymous\code{anon-ref-ci}\else\code{46780877683}\fi}
\newcommand{\CiSpecRunId}{\ifanonymous\code{anon-spec-ci}\else\code{46780877806}\fi}
\newcommand{\FormalSha}{\ifanonymous\code{anon-formal}\else\code{6bcdd8a}\fi}

\newcommand{\CiFormalRunId}{\ifanonymous\code{anon-formal-ci}\else\code{46842767945}\fi}
\newcommand{\SysVer}{\ifanonymous\code{v0.8-anon}\else\code{v0.8.0a4}\fi}

\newcommand{\HistSysVer}{\ifanonymous\code{v0.8-prior-anon}\else\code{v0.8.0a3}\fi}

\hypersetup{
  colorlinks=true,
  linkcolor=primary,
  citecolor=accent,
  urlcolor=accent,
  pdftitle={Agent Control as Code: A Declarative Specification for Cross-Plane Agent Governance},
  pdfauthor={\ifanonymous Anonymous Authors\else Jun He and Deying Yu\fi}
}

\makeatletter
\def\section{\@startsection{section}{1}{\z@}{-1.5ex plus -0.5ex minus -0.2ex}{0.6ex plus 0.2ex}{\reset@font\large\bfseries}}
\def\subsection{\@startsection{subsection}{2}{\z@}{-1.1ex plus -0.4ex minus -0.2ex}{0.4ex plus 0.15ex}{\reset@font\normalsize\bfseries}}
\def\subsubsection{\@startsection{subsubsection}{3}{\z@}{-0.8ex plus -0.3ex minus -0.15ex}{0.25ex plus 0.1ex}{\reset@font\normalsize\itshape}}
\makeatother

\newtheorem{theorem}{Theorem}
\newtheorem{lemma}{Lemma}
\newtheorem{proposition}{Proposition}
\newtheorem{corollary}{Corollary}
\theoremstyle{definition}
\newtheorem{definition}{Definition}

\theoremstyle{remark}

\newcolumntype{L}[1]{>{\raggedright\arraybackslash}p{#1}}
\newcolumntype{Y}{>{\raggedright\arraybackslash}X}

\newcommand{\Adm}{\operatorname{Adm}}
\newcommand{\Elig}{\operatorname{Eligible}}
\newcommand{\Disch}{\operatorname{Discharged}}
\newcommand{\Choice}{\operatorname{Choice}}
\newcommand{\Compile}{\operatorname{Compile}}
\newcommand{\StepObl}{\operatorname{StepObligations}}
\newcommand{\Cond}{\operatorname{Cond}}
\newcommand{\AD}{\mathrm{AD}}
\newcommand{\DL}{\mathrm{DL}}
\newcommand{\OAL}{\mathrm{OAL}}
\newcommand{\BAL}{\mathrm{BAL}}
\newcommand{\code}[1]{\ifmmode\text{\upshape\ttfamily #1}\else{\upshape\ttfamily\def\_{\textunderscore\allowbreak}\def\/{/\allowbreak}#1}\fi}

\title{\vspace{-10mm}\textbf{\Large Agent Control as Code: A Declarative Specification for Cross-Plane Agent Governance}}

\author{%
\ifanonymous
  \textbf{Anonymous Authors}\\
  Double-Blind Review Submission
\else
  \textbf{Jun He} \qquad \textbf{Deying Yu}\\
  OpenKedge Research
\fi
}

\date{\vspace{-4ex}}

\begin{document}

\maketitle

\begin{abstract}
Autonomous AI systems often scatter operational rules across system prompts, tool schemas, authorization gateways, coordination services, and target checks. This \emph{normative fragmentation} breaks cross-plane alignment. It produces \emph{authority drift} (admitting unauthorized actions), \emph{discretion loss} (blocking delegated ones), and a \emph{prose penalty} in which frontier models escalate admissible tasks when prompt rules leave prerequisites unverified. We present \emph{Agent Control as Code} (ACaC), an implementation-independent declarative specification, compiler contract, and lifecycle for cross-plane agent governance. A single versioned declaration over four primitives $N = (H, M, T, O)$ (hard policies, delegated mandates, defeasible tenets, and post-action obligations) lowers into a canonical intermediate representation (NIR). A capability-aware compiler then lowers NIR into heterogeneous plane artifacts: deterministic agent preflight harnesses, native authorization rules (e.g., Cedar), protected execution contracts, and durable obligation monitors. Under stated assumptions, we prove commitment-boundary coverage, dynamic-capacity draining safety, mode-indexed global safety over modeled transitions, and conditional behavioral autonomy-loss reduction under preflight envelopes. We also define a staged \emph{Observe $\to$ Compile $\to$ Assure} adoption path. Bounded native Cedar refinement ($6{,}144$ states, $5/5$ defects caught; corroborated per policy via Z3 SMT), explicit-state and TLA+/TLC model checking ($11{,}114$ distinct TLC states, zero violations, all mutants caught), and single-node plus four-process execution campaigns test the contract at millisecond overhead. Across $720$ live LLM episodes, prose-only rules triggered unnecessary escalations ($19/25$ on \code{GPT-5.6}, $6/25$ on \code{claude-fable-5}), deterministic preflight reduced them to $0/25$, and contrastive feedback with scoped reuse raised hard-scenario authorized resolutions from $11/60$ to $60/60$ with zero prohibited effects.
\end{abstract}

\section{Introduction}
\label{sec:intro}

Infrastructure as Code (IaC) changed cloud operations by separating versioned declarative intent from the providers that realize, observe, and reconcile it~\cite{morris2020iac}. Autonomous AI agents need the same separation for operational governance: \emph{declare once, reason consistently, enforce everywhere.} A governed agent depends on four planes: reasoning (the agent harness), authorization (policy gateways), coordination and execution (shared budgets and protected targets), and monitoring (post-action duties). All four planes must agree on what organizational rules mean.

In practice, teams maintain these rules separately across prompts, tool manifests, stateless policy engines~\cite{cutler2024cedar,opa_docs}, ad-hoc locks, and alerting monitors. Independent edits break the semantic link across planes, a failure we call \emph{normative fragmentation}. Fragmentation produces two opposing errors: \emph{authority drift} ($\AD$) admits unauthorized actions, whereas \emph{discretion loss} ($\DL$) blocks actions that remain legitimately delegated. Blocking every autonomous mutation eliminates $\AD$, but only by surrendering the autonomy the organization intended to grant.

Stateless authorization engines answer binary permit-or-deny queries over point-in-time requests~\cite{cutler2024cedar,pang2019zanzibar}. That capability is necessary but insufficient for governed agents, which also need defeasible preferences (\emph{tenets}) to rank admissible plans, explicit tracking of unresolved execution prerequisites (fresh evidence, single-use approvals, shared capacity holds), and durable records of event-triggered \emph{obligations}. Because prompted reasoning is nondeterministic, hard boundaries require independent enforcement at authorization and execution~\cite{schneider2000enforceable,wang2025agentspec}. Pasting governance rules into prompts also induces a \emph{prose penalty}: safety-trained frontier LLMs escalate admissible tasks whenever prompt prerequisites appear unverified.

Prior work on policy languages~\cite{damianou2001ponder,uszok2003kaos,kagal2003rei,bandara2004refinement}, multi-target routing compilers~\cite{chen2026semanticrouter}, and declarative agent runtimes~\cite{terfyn_repo} addresses individual layers of this stack. \emph{Agent Control as Code} (ACaC) combines declarative specification, capability-aware compilation, protected execution, and cross-plane reasoning in one implementation-independent contract. Three conventions anchor the design: tenets guide choice within delegated authority; a mandatory rule counts as covered only when enforced at the boundary where it applies; and valid projections preserve both safety and delegated discretion.

Alongside the companion specification (\code{SPEC.md}) and open-source reference implementation \SysName{}~\cite{refimpl_repo}, this paper makes four specific contributions:
\begin{enumerate}
  \setlength{\itemsep}{0.9pt}\setlength{\parskip}{0pt}\setlength{\parsep}{0pt}
  \item \textbf{Dual correctness and declarative language} (Sections~\ref{sec:fragmentation}--\ref{sec:semantics}). We separate $\AD$, $\DL$, fail-closed operational autonomy loss ($\OAL$), and agent-side \emph{Behavioral Autonomy Loss} ($\BAL$), and prove conditional $\BAL$ reduction under Strong Kleene preflight envelopes (Proposition~\ref{prop:bal-reduction}). We specify a restricted YAML authoring surface over $N = (H, M, T, O)$ that lowers deterministically to canonical NIR.
  \item \textbf{Capability-aware compilation and coverage witnesses} (Section~\ref{sec:compilation}). We define deterministic lowering from NIR to agent preflight bundles, native Cedar/OPA rules, and Normative Execution Contracts (NEC). Static coverage analysis downgrades uncovered mandatory rules to \code{ANALYSIS\_ONLY}, and commit-time witness verification discharges commitment-boundary validity (Lemma~\ref{lem:pres-discharge}, Theorem~\ref{thm:comp-coverage}).
  \item \textbf{Execution safety, draining, and contrastive reasoning} (Sections~\ref{sec:execution}--\ref{sec:reasoning}). We prove restricted protected-effect preservation (Theorem~\ref{thm:effect-safety}), dynamic-capacity draining safety with conditional liveness (Proposition~\ref{prop:reservation}), and mode-indexed global safety over modeled transitions (Corollary~\ref{cor:global-safety}). We pair these with \emph{Verify-Fence-Reissue} split-store crash recovery, ATMS-based scoped reuse (Proposition~\ref{prop:alt-support}), and deterministic AST-derived contrastive refusals (\code{J4}).
  \item \textbf{Staged adoption and multi-layer evaluation} (Sections~\ref{sec:adoption}--\ref{sec:eval}). We map an \emph{Observe $\to$ Compile $\to$ Assure} workflow onto six modular conformance profiles (\textbf{P1}--\textbf{P6}). Across bounded Cedar/Z3 refinement, Python and TLA+/TLC model checking, single-node and four-process benchmarks, and $720$ live LLM episodes, we measure $0$ safety violations, millisecond coordination overhead, and full recovery from the frontier-model prose penalty ($19/25$ and $6/25 \to 0/25$ $\BAL$).
\end{enumerate}

\textbf{Scope.} ACaC governs software agents taking consequential actions under approved organizational rules; model alignment and value specification lie outside scope. Our evaluated prototype covers single-writer local storage, a bounded four-process single-host loopback deployment under an acknowledged revocation barrier, durable single-host single-use evidence, and a disposable external SQL leaf; distributed consensus, OS-level mediation, and production workloads remain open (Section~\ref{sec:limitations}).

\section{Normative Fragmentation and Dual Correctness}
\label{sec:fragmentation}

Heterogeneous planes may use different concrete representations provided each maintains a verifiable semantic link to the authoritative specification.

\begin{definition}[Normative Fragmentation]
\label{def:fragmentation}
\emph{Normative fragmentation} is the loss of a coherent, verifiable semantic relationship between an authoritative normative specification $N$ and the concrete governance representations active across an autonomous system's reasoning, authorization, execution, and monitoring planes.
\end{definition}

\begin{definition}[Normative Modality Confusion]
\label{def:modality-confusion}
\emph{Normative modality confusion} occurs when a governance representation, compiler projection, or runtime decision mechanism assigns the operational consequences of one normative or judgment category to another.
\end{definition}

Fragmentation produces four recurring failures. \emph{Authority drift} admits unauthorized effects, while \emph{discretion loss} hard-excludes admissible actions. \emph{Modality confusion} assigns one category's consequences to another, such as compiling advisory \code{SHOULD} as mandatory \code{MUST NOT}, treating \code{UNDETERMINED} as \code{PERMITTED} or definitively \code{DENIED}, or mistaking an authorization grant for a committed effect (Table~\ref{tab:modality-confusion}, Appendix~\ref{app:taxonomy}). Finally, \emph{execution and justification inconsistency} arises when authority goes stale between authorization and commit, or when local plane explanations fail to compose. Legitimate epistemic divergence (such as an agent snapshot preceding a coordinator occupancy update) and bounded rollout lag are tracked separately from semantic drift (Appendix~\ref{app:taxonomy}).

\textbf{Complete and Partial-Observability Metrics.} Adapting authorization soundness and completeness~\cite{fisler2005margrave,backes2018zelkova}, let $\mathcal{U}(z)$ be a finite candidate domain under complete state $z$. Let $\mathcal{A}_N(z) \subseteq \mathcal{U}(z)$ be the authoritative admissible set and $\widehat{\mathcal{A}}_i(z)$ the set represented by projection $i$. Under complete aligned context, the directional errors are
\begin{equation}
  \AD_i(z) \triangleq \widehat{\mathcal{A}}_i(z) \setminus \mathcal{A}_N(z), \qquad
  \DL_i(z) \triangleq \mathcal{A}_N(z) \setminus \widehat{\mathcal{A}}_i(z).
  \label{eq:ad-dl}
\end{equation}
Projection $i$ preserves \emph{safety} iff $\AD_i(z) = \varnothing$ and \emph{autonomy} iff $\DL_i(z) = \varnothing$.

Under partial evidence $x$ consistent with actual world $z$ ($z \in W(x)$), a typed projection partitions $\mathcal{U}(z) = \widehat{\mathcal{P}}_i(x) \sqcup \widehat{\mathcal{D}}_i(x) \sqcup \mathcal{I}_i(x) \sqcup \mathcal{V}_i(x)$ into permitted, definitely denied, indeterminate, and invalid-input candidates. Relative to $\mathcal{A}_N(z)$, we separate four sets:
\begin{align}
  \AD_i(x, z) &\triangleq \widehat{\mathcal{P}}_i(x) \setminus \mathcal{A}_N(z), \label{eq:ad-part}\\
  \DL_i(x, z) &\triangleq \mathcal{A}_N(z) \cap \widehat{\mathcal{D}}_i(x), \label{eq:dl-part}\\
  \mathcal{I}^{\mathrm{adm}}_i(x, z) &\triangleq \mathcal{A}_N(z) \cap \mathcal{I}_i(x), \label{eq:indet-adm}\\
  \OAL_i(x, z) &\triangleq \mathcal{A}_N(z) \cap \widehat{\mathcal{R}}^{\mathrm{op}}_i(x), \label{eq:oal}
\end{align}
where $\widehat{\mathcal{R}}^{\mathrm{op}}_i(x) \subseteq \mathcal{I}_i(x) \cup \mathcal{V}_i(x)$ contains candidates rejected by a fail-closed runtime gate due to missing or invalid evidence. Unknown feasibility ($\mathcal{I}^{\mathrm{adm}}_i$) stays distinct from definitive semantic prohibition ($\DL_i$), while operational autonomy loss ($\OAL_i$) measures fail-closed rejections caused by incomplete evidence (Figure~\ref{fig:ad-dl}, Appendix~\ref{app:taxonomy}).

\textbf{Behavioral Autonomy Loss ($\BAL$) and the Prose Penalty.} Even when $\DL_i = \varnothing$ and $\OAL_i = \varnothing$, an agent policy $\pi_{\mathrm{ag}}$ observing governance representation $y$ at state $z$ may decline to act and escalate despite available admissible options:
\begin{equation}
  \BAL(\pi_{\mathrm{ag}}, y, z) \;\triangleq\; \mathbb{I}\bigl[\mathcal{A}_N(z) \neq \varnothing \;\land\; \pi_{\mathrm{ag}}(y) = \code{escalate}\bigr].
  \label{eq:bal}
\end{equation}
Prose-only governance prompts list mandatory guards and runtime prerequisites (such as fresh health checks or shared capacity holds) without supplying evaluated snapshot truth values or indicating which plane discharges each prerequisite. That omission expands agent-side epistemic indeterminacy $\mathcal{I}^{\mathrm{adm}}_{\mathrm{ag}}$ over admissible actions. Safety-trained frontier LLMs then treat \code{UNDETERMINED} prerequisites as operational refusal (Table~\ref{tab:modality-confusion}). Proposition~\ref{prop:bal-reduction} formalizes how compiled Strong Kleene preflight envelopes and contrastive refusals remove this ambiguity for envelope-respecting policies.

\section{The ACaC Declarative Language}
\label{sec:acac}\label{sec:language}\label{sec:motivating}

\begin{definition}[Governed Autonomy]
\label{def:governed-autonomy}
\emph{Governed autonomy} is the capacity of an autonomous decision-maker to exercise delegated judgment and initiate consequential actions independently, subject to mandatory boundaries and event-triggered duties whose enforcement does not rely solely on voluntary compliance.
\end{definition}

\begin{definition}[Agent Control as Code]
\label{def:acac}
\emph{Agent Control as Code} (ACaC) is an engineering discipline in which the delegated authority, mandatory constraints, discretionary preferences, and event-triggered obligations of autonomous agents are expressed as version-controlled declarative specifications, compiled into heterogeneous reasoning and enforcement planes, and continuously reconciled against effective runtime governance while preserving both mandatory safety and legitimate autonomy.
\end{definition}

\subsection{Four Normative Primitives}
\label{sec:primitives}

An ACaC specification is a four-tuple $N = (H, M, T, O)$ whose object-language modalities are typeset in monospace (\code{MAY}, \code{MUST}, \code{MUST NOT}, \code{SHOULD}, \code{SHOULD NOT}, \code{AFTER}\ \dots\ \code{MUST}). Table~\ref{tab:primitives} summarizes their semantics, conflict rules, failure consequences, and valid target projections.

\begin{table*}[!t]
\centering
\caption{Normative primitives of $N = (H, M, T, O)$. Every operator retains identical meaning across reasoning, authorization, execution, and monitoring planes.}
\label{tab:primitives}
\scriptsize
\begin{tabularx}{\textwidth}{@{}L{1.55cm}L{2.05cm}L{2.70cm}L{2.50cm}L{2.55cm}Y@{}}
\toprule
\textbf{Construct} & \textbf{Operator} & \textbf{Semantic function} & \textbf{Conflict behavior} & \textbf{Failure consequence} & \textbf{Valid projection classes} \\
\midrule
Mandate ($M$) & \code{MAY} & Scoped delegated authority & Union of applicable grants; overridden by \code{MUST NOT} or failed \code{MUST} & Absence of authority (default deny) & Agent discovery; control \code{permit}; effect authority check \\
Hard policy ($H$) & \code{MUST NOT} & Non-compensable prohibition & Overrides all mandates and tenets & Mandatory inadmissibility & Control \code{forbid}; target guard; preflight warning \\
Hard policy ($H$) & \code{MUST} & Required condition or execution invariant & Conjunction of applicable \code{MUST} rules; non-compensable & Unsatisfied condition or pending requirement & Control condition; coordination gate; target invariant \\
Tenet ($T$) & \code{SHOULD} / \code{SHOULD NOT} & Defeasible contextual preference / aversion & Conflicts/cycles resolved via SCC choice or delegated judgment & Discretionary deviation (not mandatory violation) & Agent preference ranking / advisory text; audit only \\
Obligation ($O$) & \code{AFTER} $e$ \code{MUST} $\phi$ \textbf{WITHIN} $d$ & Event-triggered temporal duty & Cumulative active duties per trigger; creates no authority & Separate fulfillment vs.\ delivery states; overdue $\neq$ nonfulfillment & Durable event monitor; fulfillment verifier; static gap check \\
\bottomrule
\end{tabularx}
\end{table*}

Conforming evaluators enforce default deny without a satisfied \code{MAY}, explicit \code{MUST NOT} precedence over \code{MAY}, non-compensability of hard policies, strict exclusion of advisory tenets from execution authority, and explicit supporting mandates for every obligation (Appendix~\ref{app:taxonomy} and \code{SPEC.md} record all ten semantic conventions). Tenets support \emph{structured} (deterministic predicates), \emph{semantic} (natural-language advice), and \emph{hybrid} profiles; every tenet comparison emits a typed record $(t, (a_1, a_2), \mathrm{ctx}, \mathrm{grounds}, v_{\mathrm{pref}}, u, \mathrm{assur})$ that remains advisory and never expands authority.

\subsection{Authoring Syntax, Restricted Expressions, and NIR}
\label{sec:syntax}

To make governance human-reviewable yet statically analyzable across heterogeneous engines, ACaC separates a concise \emph{authoring surface} (YAML, versioned via \code{api: \ApiVer}) from a \emph{canonical Normative Intermediate Representation} (NIR, content-addressed JSON). The authoring language has no separate runtime evaluator; every file parses, type-checks, and lowers deterministically into canonical NIR plus a \code{source.map.json} sidecar linking rule IDs to source spans and compiled artifacts.

A specification document declares six closed top-level blocks:
\begin{itemize}
  \setlength{\itemsep}{0.5pt}\setlength{\parskip}{0pt}\setlength{\parsep}{0pt}
  \item \textbf{Header \& modular composition:} \code{kind} (\code{governance} or reusable parameterized \code{module}), \code{unit}, \code{revision}, declared \code{actions}, and optional pinned \code{imports} with bounded \code{delegate} scopes (preventing an imported module from silently widening authority).
  \item \textbf{Typed schema (\code{facts}, \code{budgets}):} Typed state attributes (\code{boolean}, signed 64-bit \code{integer}, \code{string}, and homogeneous finite sets) plus shared additive \code{budgets} declaring \code{scope}, \code{unit}, \code{limit}, \code{accounting} (\code{concurrent\_occupancy}), \code{hold\_for} TTL, and per-principal \code{ceilings}.
  \item \textbf{Closed 4D selectors (\code{match}):} Every mandate, hard policy, and obligation trigger matches over $(\code{principals}, \code{actions}, \code{resources}, \code{scopes})$, accepting exact identifiers, finite lists, or standalone wildcard \code{*}.
  \item \textbf{Deterministic expression fragment ($\mathcal{L}_{\mathrm{det}}$):} Guards (\code{when}), conditions (\code{must}, \code{must\_not}), and structured tenet predicates (\code{prefer}, \code{over}, \code{unless}) use a closed pure expression grammar: Boolean connectives (\code{and}, \code{or}, \code{not}), typed comparisons (\code{==}, \code{!=}, \code{<}, \code{<=}, \code{>}, \code{>=}), literal finite-set membership (\code{in}), \code{fact.<name>}, and bound operation fields (\code{action.type}, \code{action.principal}, \code{action.scope}, \code{resource.id}). Arbitrary function calls, general arithmetic, and executable tags are explicitly excluded so control-plane lowering remains total and analyzable.
  \item \textbf{Typed execution requirements (\code{require}):} Mandates and hard policies attach declarative runtime prerequisites without embedding provider code: \code{fresh\_evidence} (\code{fact}, \code{source}, \code{age}), \code{approval} (\code{approval\_type}, \code{authority}, bound to exact action), \code{reservation} (\code{budget}, \code{unit}, \code{quantity}), and \code{target\_precondition} (\code{predicate}).
  \item \textbf{Rule blocks:} \code{mandates} (implicitly \code{MAY}), \code{hard\_policies} (requiring exactly one of \code{must} or \code{must\_not}), \code{tenets} (\code{prefer}/\code{over} or \code{avoid}, optional \code{when}, \code{unless}, \code{advice}), and \code{obligations} (\code{after}, \code{outcome}, \code{within}, \code{responsible}, \code{on\_violation}).
\end{itemize}

\subsection{Canonical Running Example (\texorpdfstring{\code{production\_sre}}{production\_sre})}
\label{sec:example}

Listing~1a writes our running site-reliability engineering specification \code{production\_sre} directly in ACaC's concise authoring syntax with stable rule IDs (\code{M1}--\code{M3}, \code{H1}--\code{H2}, \code{T1}--\code{T2}, \code{O1}). It exercises four cross-plane mechanisms (Figure~\ref{fig:motivating}, Appendix~\ref{app:taxonomy}). First, \code{M1} and \code{M3} share the \code{delegated\_fleet} scope, so every permitted restart carries authority to fulfill \code{O1}. Second, \code{M2} authorizes \code{failover\_zone}, which lets us measure discretion loss if \code{T1} is hardened (adding a cleanup mandate \code{M4} in tests checks that \code{H1} overrides an applicable grant). Third, \code{T1} expresses locality and \code{T2} expresses recovery-speed preference within delegated authority. Fourth, when two instances are unhealthy and $4/5$ disruption units are occupied, the concurrent plan $\pi_{\mathrm{conc}} = \{\code{restart(i1)}, \code{restart(i2)}\}$ requires $2$ units and is refused under \code{H2}. The sequential plan $\pi_{\mathrm{seq}} = (\code{restart(i1)}; \code{verify\_health(i1)}; [\text{await recovery}]; \code{restart(i2)})$ instead succeeds after the coordinator \code{Recover} transition releases $1$ unit. Listing~1b summarizes four structural defects that a capability-aware compiler must reject before deployment.

\smallskip
\noindent\fboxsep=4.0pt\fcolorbox{bordergray}{surface}{%
\begin{minipage}{\dimexpr\columnwidth-2\fboxsep-2\fboxrule\relax}
\raggedright\fontsize{6.75}{7.75}\selectfont\ttfamily
\textbf{\textsf{\color{primary}Listing 1a:}} \textsf{\color{primary}\textbf{Declarative \code{production\_sre} specification (concise ACaC YAML)}}\\[2pt]
api: \ApiVer\ \ \ kind: governance\ \ \ unit: production\_sre\\
revision: sre-1\\
actions: [restart\_instance, failover\_zone, verify\_health, delete\_resource]\\
facts: \{instance\_unhealthy: boolean, service\_degraded: boolean,\\
\ \ contains\_customer\_data: boolean, projected\_disruptions: integer,\\
\ \ incident\_active: boolean, local\_unavailable: boolean, faster\_recovery: boolean\}\\
budgets:\\
\ \ - \{id: disruption, scope: delegated\_fleet, unit: instance, limit: 5,\\
\ \ \ \ \ accounting: concurrent\_occupancy, hold\_for: 45s, ceilings: \{sre-agent: 5\}\}\\
\textcolor{accent}{\textbf{mandates:}}\ \ \ \textsf{\color{black!55}\# MAY (scoped delegated authority)}\\
\ \ - id: \textcolor{accent}{\textbf{M1}}\\
\ \ \ \ match: \{principals: sre-agent, actions: restart\_instance,\\
\ \ \ \ \ \ \ \ \ \ \ \ scopes: delegated\_fleet\}\\
\ \ \ \ when: fact.instance\_unhealthy\\
\ \ \ \ require:\\
\ \ \ \ \ \ - \{id: r1, kind: fresh\_evidence, fact: instance\_unhealthy,\\
\ \ \ \ \ \ \ \ \ source: monitor, age: 30s\}\\
\ \ \ \ \ \ - \{id: r2, kind: reservation, budget: disruption,\\
\ \ \ \ \ \ \ \ \ unit: instance, quantity: 1\}\\
\ \ - id: \textcolor{accent}{\textbf{M2}}\\
\ \ \ \ match: \{principals: sre-agent, actions: failover\_zone,\\
\ \ \ \ \ \ \ \ \ \ \ \ scopes: delegated\_fleet\}\\
\ \ \ \ when: fact.service\_degraded\\
\ \ \ \ require:\\
\ \ \ \ \ \ - \{id: r3, kind: approval, approval\_type: zone\_op, authority: oncall\_lead\}\\
\ \ \ \ \ \ - \{id: r4, kind: reservation, budget: disruption,\\
\ \ \ \ \ \ \ \ \ unit: instance, quantity: 2\}\\
\ \ - id: \textcolor{accent}{\textbf{M3}}\\
\ \ \ \ match: \{principals: sre-agent, actions: verify\_health,\\
\ \ \ \ \ \ \ \ \ \ \ \ scopes: delegated\_fleet\}\\
\textcolor{alert}{\textbf{hard\_policies:}}\ \ \ \textsf{\color{black!55}\# MUST NOT / MUST (non-compensable)}\\
\ \ - id: \textcolor{alert}{\textbf{H1}}\\
\ \ \ \ match: \{actions: delete\_resource\}\\
\ \ \ \ must\_not: fact.contains\_customer\_data\\
\ \ - id: \textcolor{alert}{\textbf{H2}}\\
\ \ \ \ match: \{actions: [restart\_instance, failover\_zone], scopes: delegated\_fleet\}\\
\ \ \ \ must: fact.projected\_disruptions <= 5\\
\textcolor{okgreen}{\textbf{tenets:}}\ \ \ \textsf{\color{black!55}\# SHOULD (defeasible preferences, agent-plane only)}\\
\ \ - id: \textcolor{okgreen}{\textbf{T1}}\\
\ \ \ \ prefer: action.type == "restart\_instance"\\
\ \ \ \ over: action.type == "failover\_zone"\\
\ \ \ \ when: fact.incident\_active\ \ \ unless: [fact.local\_unavailable]\\
\ \ - id: \textcolor{okgreen}{\textbf{T2}}\\
\ \ \ \ prefer: fact.faster\_recovery\ \ \ over: not fact.faster\_recovery\\
\ \ \ \ when: fact.incident\_active\\
\ \ \ \ advice: Prefer the admissible plan with lower estimated recovery time.\\
\textcolor{warn}{\textbf{obligations:}}\ \ \ \textsf{\color{black!55}\# AFTER ... MUST ... WITHIN}\\
\ \ - id: \textcolor{warn}{\textbf{O1}}\\
\ \ \ \ after: \{actions: restart\_instance, scopes: delegated\_fleet\}\\
\ \ \ \ outcome: instance\_health\_verified\ \ \ within: 5m\\
\ \ \ \ responsible: actor\ \ \ on\_violation: escalate
\end{minipage}%
}
\smallskip

\noindent\fboxsep=3.8pt\fcolorbox{alert!45}{alert!4}{%
\begin{minipage}{\dimexpr\columnwidth-2\fboxsep-2\fboxrule\relax}
\raggedright\fontsize{7.0}{8.0}\selectfont\ttfamily
\textbf{\textsf{\color{alert}Listing 1b:}} \textsf{\color{alert}\textbf{Four compile-time defects (\code{production\_sre\_defective})}}\\[1.5pt]
1. \textsf{\textbf{Missing fulfillment authority:}} omits \code{M3} while retaining \code{O1}.\\
2. \textsf{\textbf{Hardened preference:}} compiles \code{T1} as \code{MUST NOT failover\_zone}.\\
3. \textsf{\textbf{Unsupported coordination:}} compiles \code{H2} / \code{r2} to stateless Cedar only.\\
4. \textsf{\textbf{Incomplete coverage:}} deploys without a durable \code{O1} monitor.
\end{minipage}%
}
\smallskip

\section{Unified Normative Semantics}
\label{sec:semantics}

The semantics of $N = (H, M, T, O)$ defines admissibility, runtime eligibility, partial-observability envelopes, preference cycles, and event-driven obligations independently of any runtime.

\subsection{Actions, Plans, Admissibility, and Effect Eligibility}
\label{sec:domains}

Let $\mathcal{P}_{\mathrm{id}}$ be principals, $\mathcal{A}_{\mathrm{type}}$ action types, $\mathcal{R}$ target resources, and $\mathcal{S}_{\mathrm{scope}}$ scopes. We separate five operational concepts: (1)~an atomic candidate operation $a = (p, \mathrm{act}, r, s, \theta) \in \mathcal{U}$; (2)~a partially ordered candidate plan $\pi = (A_\pi, \prec_\pi)$ (e.g., concurrent batch $\pi_{\mathrm{conc}}$ or sequential chain $\pi_{\mathrm{seq}}$); (3)~structural plan admissibility; (4)~conditional plan feasibility over finite transition traces; and (5)~runtime effect eligibility at commitment time.

A complete state $z = (\sigma, h, \alpha_{\mathrm{auth}}, \Omega, t)$ comprises target state $\sigma$, committed history $h$, authority epoch $\alpha_{\mathrm{auth}}$, active obligations $\Omega$, and time $t$. Hard policies $H$ partition into pre-state admissibility constraints $H_{\mathrm{admit}} = H_{\mathrm{forbid}} \sqcup H_{\mathrm{pre}}$, transition constraints $H_{\mathrm{trans}}(a, \sigma, \sigma')$, and post-state invariants $H_{\mathrm{post}}(\sigma')$. Immediate mandatory admissibility and runtime effect eligibility under authoritative discharge evidence $e$ are
{\small
\begin{align}
  \Adm_N(a, z) &\triangleq M(a, z) \land H_{\mathrm{admit}}(a, z), \label{eq:adm}\\
  \Elig_N(a, z, e) &\triangleq \Adm_N(a, z) \land \Disch\bigl(R_N(a, z), e\bigr), \label{eq:eligible}
\end{align}}
where $M(a, z)$ holds iff some active mandate $m \in M$ matches $a$ with satisfied guard, $H_{\mathrm{admit}}(a, z)$ holds iff no $f \in H_{\mathrm{forbid}}$ triggers and every matching $c \in H_{\mathrm{pre}}$ holds, and $R_N(a, z)$ collects the rule-induced execution requirements (\code{require}).

A linear schedule $\vec{a} = (a_1, \dots, a_k)$ compatible with $\prec_\pi$ is \emph{conditionally feasible} from $z_0$ under discharge sequence $(e_1, \dots, e_k)$ iff there exists a finite trace $z_0 \xrightarrow{a_1} z_1 \dots \xrightarrow{a_k} z_k$ where every step satisfies $\Elig_N(a_i, z_{i-1}, e_i)$ at its encountering state $z_{i-1}$ and $H_{\mathrm{trans}}(a_i, \sigma_{i-1}, \sigma_i) \land H_{\mathrm{post}}(\sigma_i)$ at $z_i$. Concurrent batches $B \subseteq A_\pi$ additionally require joint coordination constraints (e.g., $\sum_{a \in B} q_a \le B_{\mathrm{avail}}(z_{i-1})$). Table~\ref{tab:stage-checks} (Appendix~\ref{app:proofs}) maps each predicate to its execution stage.

\subsection{Partial Observability and Conservative Envelopes}
\label{sec:partial-obs}

Given evidence bundle $x$ with consistent world set $W(x) \subseteq \mathcal{Z}$, inconsistent evidence ($W(x) = \varnothing$) yields \code{INVALID\_EVIDENCE} immediately, preventing vacuous admission. For $W(x) \neq \varnothing$, the ideal necessary and possible envelopes are
\begin{equation}
  \mathcal{A}_N^-(x) \triangleq \bigcap_{z \in W(x)} \mathcal{A}_N(z), \qquad
  \mathcal{A}_N^+(x) \triangleq \bigcup_{z \in W(x)} \mathcal{A}_N(z),
  \label{eq:envelopes}
\end{equation}
classifying actions as \code{FEASIBLE\_AT\_SNAPSHOT} ($a \in \mathcal{A}_N^-$), \code{INFEASIBLE\_AT\_SNAPSHOT} ($a \notin \mathcal{A}_N^+$), or \code{UNDETERMINED} ($a \in \mathcal{A}_N^+ \setminus \mathcal{A}_N^-$). Strong Kleene three-valued evaluation over partial fact assignments computes sound polynomial-time conservative inner/outer envelopes $\widetilde{\mathcal{A}}_N^-(x) \subseteq \mathcal{A}_N^-(x)$ and $\mathcal{A}_N^+(x) \subseteq \widetilde{\mathcal{A}}_N^+(x)$.

\subsection{Preference Graph and SCC Cycle Semantics}
\label{sec:preference-semantics}

Tenets may compare arbitrary candidates for recommendation or escalation, but executable choice restricts strictly to the finite admissible set $D = \mathcal{A}_N(z)$ (or eligible set). Each structured tenet $t \in T$ with precedence $\mathrm{prec}(t) \in \mathbb{Z}$ casts a definite vote $u \to v$ ($u \neq v \in D$) when its guard holds, no exception triggers, $u$ matches \code{prefer}, $v$ does not, and $v$ matches \code{over} (reversed for \code{SHOULD NOT}), and casts an uncertain vote when applicability is $\mathrm{U}$. Let $V(u, v)$ and $U(u, v)$ denote the sets of definite and uncertain precedences voting $u \to v$. The strict preference graph $G_{T,z} = (D, E_{T,z})$ includes $(u, v) \in E_{T,z}$ iff (i)~$V(u,v) \neq \varnothing$, (ii)~$V(v,u) = \varnothing$ or $\max V(u,v) > \max V(v,u)$, \emph{and} (iii)~$U(v,u) = \varnothing$ or $\max U(v,u) < \max V(u,v)$ (preventing an unknown higher-precedence opposing tenet from silently degrading into certainty). Equal-precedence definite ties emit a direct conflict diagnostic without adding either edge.

Pairwise graph construction runs in $O(|D|^2 |T|)$ time, followed by Tarjan's strongly connected component (SCC) condensation $\Cond(G_{T,z}) = (\mathcal{C}, E_{\mathcal{C}})$ in $O(|D| + |E_{T,z}|)$ time~\cite{tarjan1972dfs}. The advisory preferred choice set is the union of all source components:
\begin{equation}
  \Choice_N(z) \;\triangleq\; \bigcup \bigl\{ C \in \mathcal{C} : \operatorname{deg}^-_{\Cond(G_{T,z})}(C) = 0 \bigr\}.
  \label{eq:scc-choice}
\end{equation}
Any source SCC with $|C| > 1$ is flagged as an unresolved preference cycle; choosing $a \in \mathcal{A}_N(z) \setminus \Choice_N(z)$ is an auditable discretionary deviation (six illustrative topologies appear in Appendix~\ref{app:proofs}).

\subsection{Event-Time Obligation Model}
\label{sec:obligation-semantics}

Obligation deadlines advance independently of agent actions, and fulfillment evidence can arrive late. The transition function $\Omega' = \StepObl(\Omega, \mathrm{ev}, \sigma, t_{\mathrm{assess}})$ tracks six timestamps ($t_{\mathrm{commit}}$, $t_{\mathrm{occ}}$, $t_{\mathrm{issue}}$, $t_{\mathrm{ingest}}$, $t_{\mathrm{deadline}} = t_{\mathrm{commit}} + d_o$, $t_{\mathrm{assess}}$), an operational status (\code{Pending}, \code{OverdueUnverified}, \code{Closed}, \code{Discharged}, \code{Superseded}), and two independent assessments: \emph{Fulfillment} (\code{Unknown}, \code{TimelyFulfilled} iff $t_{\mathrm{occ}} \le t_{\mathrm{deadline}}$, \code{LateFulfilled}, \code{ConfirmedNonfulfillment}) and \emph{Delivery} (\code{AwaitingEvidence}, \code{DeliveredOnTime}, \code{DeliveredLate}, \code{DeliveryViolated}) across six typed events (\code{EffectCommitted}, \code{ClockTick}, \code{AuthoritativeNonfulfillment}, \code{FulfillmentReceived}, \code{AuthorizedDischarge}, \code{AuthorizedSupersession}; full rules in Appendix~\ref{app:proofs}). Passing $t_{\mathrm{deadline}}$ marks a duty \code{OverdueUnverified} without fabricating \code{ConfirmedNonfulfillment}; late-arriving timely evidence appends \code{TimelyFulfilled} while preserving prior alerts, and established violations are never erased by later discharge or supersession. Trace compliance distinguishes five states (\code{EstablishedCompliantPrefix}, \code{OverdueUnresolved}, \code{EstablishedNoncompliantPrefix}, \code{CompletedCompliantTrace}, \code{InconclusiveTrace}). Consistent with Schneider~\cite{schneider2000enforceable}, monitors detect violations and rely on external actors for fulfillment.

\subsection{Core Semantic Properties}
\label{sec:core-props}

All proofs appear in Appendix~\ref{app:proofs}; corollaries follow directly from the definitions.

\begin{corollary}[Admissibility Non-Interference]
\label{cor:non-interference}
Let $N_1 = (H, M, T_1, O)$ and $N_2 = (H, M, T_2, O)$ share identical $H, M, O$ with no reference to tenet evaluation inside mandatory rules. Then at every fixed state $z$, $\Adm_{N_1}(a, z) = \Adm_{N_2}(a, z)$, $R_{N_1}(a, z) = R_{N_2}(a, z)$, and $\mathcal{A}_{N_1}(z) = \mathcal{A}_{N_2}(z)$.
\end{corollary}

\begin{corollary}[Dual Projection Correctness]
\label{cor:dual}
Under complete aligned context $z$, projection $i$ satisfies $\widehat{\mathcal{A}}_i(z) = \mathcal{A}_N(z)$ iff $\AD_i(z) = \varnothing$ and $\DL_i(z) = \varnothing$.
\end{corollary}

\begin{proposition}[Conservative Feasibility Envelopes]
\label{prop:envelopes}
For any valid evidence bundle $x$ ($W(x) \neq \varnothing$) with actual world $z^\star \in W(x)$, monotonic Strong Kleene evaluation satisfies $\widetilde{\mathcal{A}}_N^-(x) \subseteq \mathcal{A}_N^-(x) \subseteq \mathcal{A}_N(z^\star) \subseteq \mathcal{A}_N^+(x) \subseteq \widetilde{\mathcal{A}}_N^+(x)$, and guarding on $W(x) \neq \varnothing$ prevents vacuous admission on invalid evidence.
\end{proposition}

\begin{proposition}[SCC Choice Non-Emptiness and Authority Non-Creation]
\label{prop:scc-choice}
For every specification $N$ and state $z$ with finite nonempty $\mathcal{A}_N(z)$, $\Choice_N(z)$ in~\eqref{eq:scc-choice} satisfies: (1)~$\Choice_N(z) \neq \varnothing$; (2)~$\Choice_N(z) \subseteq \mathcal{A}_N(z)$; and (3)~evaluating $\Choice_N(z)$ leaves $\mathcal{A}_N(z)$ unchanged.
\end{proposition}

\begin{proposition}[Conditional Epistemic-Ambiguity $\BAL$ Reduction]
\label{prop:bal-reduction}
Let $x$ be a valid evidence bundle ($z^\star \in W(x)$) whose snapshot-decidable predicates are exposed via Strong Kleene preflight envelopes $\widetilde{\mathcal{A}}_N^-(x), \widetilde{\mathcal{A}}_N^+(x)$ with boundary-tagged requirements $R_N$ (condition~\code{C3}, Section~\ref{sec:eval-e5}), compared against prose-only rule declarations $y_{\mathrm{prose}}$ (condition~\code{C2}) omitting snapshot truth values and boundary ownership. Call an agent policy $\pi_{\mathrm{ag}}$ \emph{envelope-respecting} if it outputs \code{escalate} only when its observed necessary-feasible set is empty and no disclosed sensing or reuse action can move a candidate from $\widetilde{\mathcal{A}}_N^+ \setminus \widetilde{\mathcal{A}}_N^-$ into $\widetilde{\mathcal{A}}_N^-$. Then:
\begin{enumerate}
  \setlength{\itemsep}{0.15pt}\setlength{\parskip}{0pt}\setlength{\parsep}{0pt}
  \item[\textup{(1)}] \emph{Indeterminacy collapse:} $\mathcal{I}^{\mathrm{adm}}_{\mathrm{C3}}(x, z^\star) \subseteq \mathcal{I}^{\mathrm{adm}}_{\mathrm{C2}}(y_{\mathrm{prose}}, z^\star)$ with strict inclusion whenever at least one $a \in \mathcal{A}_N(z^\star)$ has a snapshot-decidable guard or gateway-discharged $r \in R_N(a)$ left unevaluated in $y_{\mathrm{prose}}$. Whenever $\widetilde{\mathcal{A}}_N^-(x) \neq \varnothing$, every envelope-respecting policy achieves $\BAL = 0$ on single-step static tasks.
  \item[\textup{(2)}] \emph{Constructive search-space reduction:} Under dynamic capacity refusals ($B_t - L_t < q_{\mathrm{req}}$, Section~\ref{sec:reservation-inv}) or missing-fact denials with eligible reusable observations, deterministic contrastive \code{J4} synthesis (Section~\ref{sec:judgment-chain}) plus verified reuse (condition~\code{C4}) constructively witnesses a surviving candidate in $\mathcal{A}_N(z^\star)$ (or certifies $\mathcal{A}_N(z^\star) = \varnothing$ under revocation), yielding $\BAL = 0$ for policies that select a witnessed action within the step cap.
  \item[\textup{(3)}] \emph{Stochastic neural caveat:} Because real LLMs are stochastic policies only approximately envelope-respecting, no external representation unconditionally ensures $\BAL(\pi_{\mathrm{LLM}}) = 0$ without behavioral assumptions on $\pi_{\mathrm{LLM}}$.
\end{enumerate}
\end{proposition}

\section{Capability-Aware Compiler and Compositional Coverage}
\label{sec:compilation}

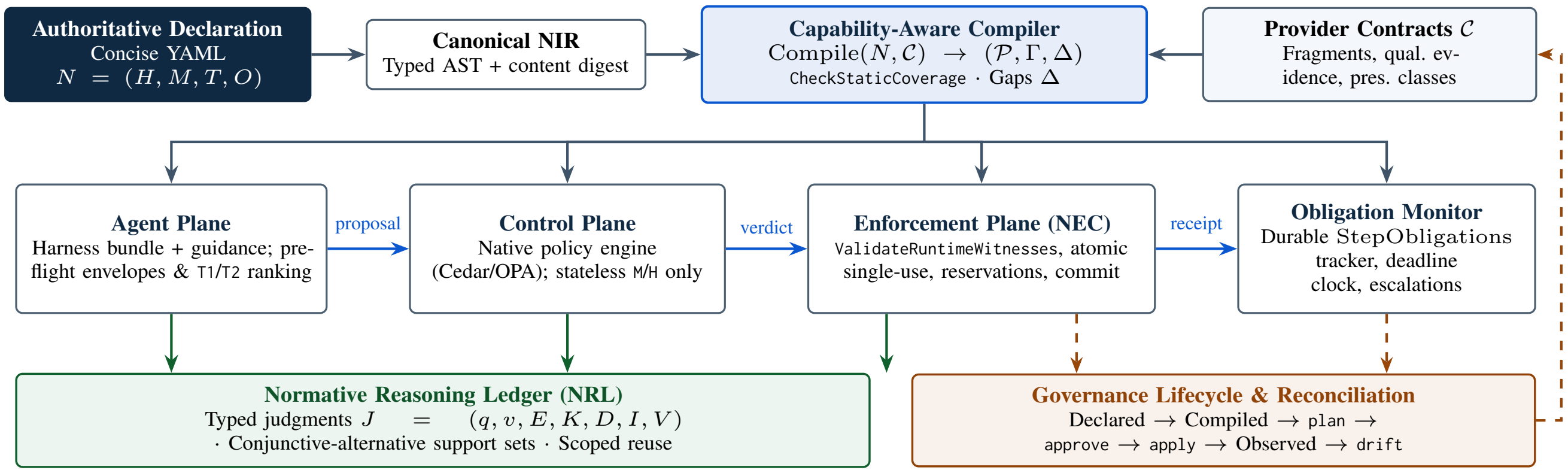
\begin{figure*}[!t]
\centering
\begin{tikzpicture}[
  font=\scriptsize,
  box/.style={draw=primary!75, rounded corners=2pt, fill=white, align=center, inner sep=4pt, line width=0.6pt},
  darkbox/.style={draw=primary, rounded corners=2pt, fill=primary, text=white, align=center, inner sep=4pt, font=\scriptsize\bfseries},
  compbox/.style={draw=accent, rounded corners=2pt, fill=accent!10, align=center, inner sep=4.5pt, line width=0.75pt},
  sidebox/.style={draw=warn!80!black, rounded corners=2pt, fill=warn!8, align=center, inner sep=4pt, line width=0.65pt},
  nrlbox/.style={draw=okgreen!75!black, rounded corners=2pt, fill=okgreen!8, align=center, inner sep=4pt, line width=0.65pt},
  arr/.style={-{Stealth[length=2mm]}, thick, primary!80},
  darr/.style={-{Stealth[length=1.8mm]}, dashed, warn!85!black, thick}
]
  \node[darkbox, text width=3.1cm] (src) {Authoritative Declaration\\{\normalfont\fontsize{6.5}{7.5}\selectfont Concise YAML $N = (H, M, T, O)$}};
  \node[box, right=6mm of src, text width=2.8cm] (nir) {\textbf{Canonical NIR}\\{\fontsize{6.5}{7.5}\selectfont Typed AST + content digest}};
  \node[compbox, right=6mm of nir, text width=4.6cm] (comp) {\textbf{\color{primary}Capability-Aware Compiler}\\$\Compile(N, \mathcal{C}) \to (\mathcal{P}, \Gamma, \Delta)$\\{\fontsize{6.5}{7.5}\selectfont \code{CheckStaticCoverage} $\cdot$ Gaps $\Delta$}};
  \node[box, right=6mm of comp, text width=3.4cm, fill=surface] (caps) {\textbf{Provider Contracts $\mathcal{C}$}\\{\fontsize{6.5}{7.5}\selectfont Fragments, qual.\ evidence, pres.\ classes}};

  \node[box, below=9mm of src, xshift=0.15cm, text width=3.15cm, minimum height=1.42cm] (p1) {\textbf{\color{primary}Agent Plane}\\{\fontsize{6.5}{7.6}\selectfont Harness bundle + guidance; preflight envelopes \& \code{T1}/\code{T2} ranking}};
  \node[box, right=9mm of p1, text width=3.20cm, minimum height=1.42cm] (p2) {\textbf{\color{primary}Control Plane}\\{\fontsize{6.5}{7.6}\selectfont Native policy engine (Cedar/OPA); stateless \code{M}/\code{H} only}};
  \node[box, right=9mm of p2, text width=3.55cm, minimum height=1.42cm] (p3) {\textbf{\color{primary}Enforcement Plane (NEC)}\\{\fontsize{6.5}{7.6}\selectfont \code{ValidateRuntimeWitnesses}, atomic single-use, reservations, commit}};
  \node[box, right=9mm of p3, text width=3.00cm, minimum height=1.42cm] (p4) {\textbf{\color{primary}Obligation Monitor}\\{\fontsize{6.5}{7.6}\selectfont Durable $\StepObl$ tracker, deadline clock, escalations}};

  \node[nrlbox, below=6.5mm of p1.south west, anchor=north west, text width=9.15cm] (nrl) {\textbf{\color{okgreen!65!black}Normative Reasoning Ledger (NRL)}\\{\fontsize{6.5}{7.6}\selectfont Typed judgments $J=(q,v,E,K,D,I,V)$ $\cdot$ Conjunctive-alternative support sets $\cdot$ Scoped reuse}};
  \node[sidebox, right=4.5mm of nrl, text width=6.60cm] (life) {\textbf{\color{warn!80!black}Governance Lifecycle \& Reconciliation}\\{\fontsize{6.5}{7.6}\selectfont Declared $\to$ Compiled $\to$ \code{plan} $\to$ \code{approve} $\to$ \code{apply} $\to$ Observed $\to$ \code{drift}}};

  \draw[arr] (src) -- (nir);
  \draw[arr] (nir) -- (comp);
  \draw[arr] (caps) -- (comp);

  \coordinate (bus) at ($(comp.south)+(0,-4.2mm)$);
  \draw[thick, primary!80] (comp.south) -- (bus);
  \draw[arr] (bus) -| (p1.north);
  \draw[arr] (bus) -| (p2.north);
  \draw[arr] (bus) -| (p3.north);
  \draw[arr] (bus) -| (p4.north);

  \draw[arr, accent] (p1.east) -- node[above=1pt, font=\fontsize{6}{7}\selectfont, accent]{proposal} (p2.west);
  \draw[arr, accent] (p2.east) -- node[above=1pt, font=\fontsize{6}{7}\selectfont, accent]{verdict} (p3.west);
  \draw[arr, accent] (p3.east) -- node[above=1pt, font=\fontsize{6}{7}\selectfont, accent]{receipt} (p4.west);

  \draw[arr, okgreen!75!black] (p1.south) -- (p1.south |- nrl.north);
  \draw[arr, okgreen!75!black] (p2.south) -- (p2.south |- nrl.north);
  \draw[arr, okgreen!75!black] ($(p3.south)+(-1.05cm,0)$) -- ($(p3.south |- nrl.north)+(-1.05cm,0)$);

  \draw[darr] ($(p3.south)+(1.05cm,0)$) -- ($(p3.south |- life.north)+(1.05cm,0)$);
  \draw[darr] (p4.south) -- (p4.south |- life.north);
  \draw[darr] (life.east) -- ++(2.8mm,0) |- (caps.east);
\end{tikzpicture}
\caption{Implementation-independent ACaC architecture linking concise YAML declarations, canonical NIR compilation, capability-gated projections across four runtime planes, the Normative Reasoning Ledger, and lifecycle reconciliation.}
\label{fig:architecture}
\end{figure*}

Capability-aware compilation maps canonical NIR $N$ and provider capability contracts $\mathcal{C}$ to generated plane artifacts $\mathcal{P}$, a rule-to-provider coverage map $\Gamma$, and uncovered gaps $\Delta$:
\begin{equation}
  \Compile(N, \mathcal{C}) \;\longrightarrow\; (\mathcal{P}, \Gamma, \Delta).
  \label{eq:compile}
\end{equation}
Figure~\ref{fig:architecture} illustrates the implementation-independent architecture. Source semantics are independent of placement, and every mandatory clause must map to a qualified boundary capable of enforcing it.

\subsection{Compilation Pipeline and Multi-Plane Lowering}
\label{sec:proj-correctness}

Compilation runs in four deterministic stages:
\begin{enumerate}
  \setlength{\itemsep}{0.4pt}\setlength{\parskip}{0pt}\setlength{\parsep}{0pt}
  \item \textbf{Canonicalization:} Parse and type-check the YAML declaration into canonical NIR JSON (\code{source.nir.json}), compute its content digest, and record authored rule spans in \code{source.map.json}.
  \item \textbf{Capability \& Coverage Analysis:} Run \code{CheckStaticCoverage} (Procedure~1a) over every mandatory clause and execution requirement against registered provider contracts $\mathcal{C}$, classifying gaps into $\Delta$. If any mandatory clause lacks a qualified provider (e.g., deploying \code{H2} reservations or \code{O1} duties onto a stateless-only gateway, as in Listing~1b), compilation fails closed by marking the bundle \code{ANALYSIS\_ONLY} (exit code~3), which enforcement adapters refuse to execute.
  \item \textbf{Deterministic Target Lowering:} Emit byte-deterministic artifacts for each covered plane (Table~\ref{tab:lowering}) and validate them with native engine validators (e.g., Cedar's schema and policy validator).
  \item \textbf{Manifest Sealing:} Write a content-addressed compilation manifest binding source revision, composite mandatory semantic identity ($\mathrm{msid}$), provider versions, artifact SHA-256 digests, and rule-to-artifact mappings $\Gamma$.
\end{enumerate}

\begin{table*}[!t]
\centering
\caption{Concrete cross-plane lowering of ACaC constructs from canonical NIR to heterogeneous runtime planes.}
\label{tab:lowering}
\scriptsize
\begin{tabularx}{\textwidth}{@{}L{2.35cm}L{3.55cm}L{4.05cm}L{3.45cm}Y@{}}
\toprule
\textbf{Source Construct} & \textbf{Agent Plane (\code{harness.bundle.json})} & \textbf{Control Plane (\code{cedar.policies.cedar})} & \textbf{Enforcement Plane (NEC)} & \textbf{Obligation Monitor} \\
\midrule
Mandate \code{MAY} + \code{when} & Capability discovery + K3 preflight rule & \code{@id(...) permit(...) when \{sel \&\& when\};} & Action descriptor + authority witness & Static check for \code{O} fulfillment authority \\
Hard \code{MUST NOT} & Preflight inadmissibility + advisory warning & \code{@id(...) forbid(...) when \{sel \&\& when \&\& cond\};} & Mandatory prohibition binding & --- \\
Hard \code{MUST} & Preflight guard + disclosed requirements $R_N$ & \code{@id(...) forbid(...) when \{sel \&\& when \&\& !(cond)\};} & Pre-state / transition guard & --- \\
Requirements \code{require} & Disclosed prerequisites (owner-tagged) & Omitted (flagged in $\Delta$ if stateless-only) & Required witness classes (\code{fresh\_evidence}, \code{approval}, \code{reservation}) & --- \\
Tenets \code{SHOULD} & Pairwise / SCC comparator + advisory text & \textbf{Omitted} (Cor.~\ref{cor:modality}: byte-identical) & Omitted & Omitted \\
Obligations \code{AFTER} & Disclosed post-commit duty & Omitted (must pass static \code{M} coverage check) & Commit receipt + atomic outbox trigger & Durable $\StepObl$ duty + deadline clock \\
\bottomrule
\end{tabularx}
\end{table*}

Listing~2 shows concrete lowered artifacts emitted simultaneously from \code{production\_sre} (Listing~1a). In the native Cedar lowering, every string value uses an injective UTF-8 hex encoding (\code{s<hex>}) and every fact maps to a deterministic slot (\code{f\_<hash>}) in \code{cedar.bindings.json}, ensuring lowering never depends on source literal escaping or identifier collisions. Tenets (\code{T1}, \code{T2}) and tenet-only facts (\code{incident\_active}) are omitted from Cedar policy and schema altogether. Conversely, the agent harness receives a signed, content-hashed bundle supplying deterministic Strong Kleene preflight envelopes and preference rankings.

\smallskip
\noindent\fboxsep=4.0pt\fcolorbox{bordergray}{surface}{%
\begin{minipage}{\dimexpr\columnwidth-2\fboxsep-2\fboxrule\relax}
\raggedright\fontsize{6.8}{7.8}\selectfont\ttfamily
\textbf{\textsf{\color{primary}Listing 2:}} \textsf{\color{primary}\textbf{Compiled artifacts emitted from Listing~1a (excerpt)}}\\[2pt]
\textsf{\textbf{(a) Control Plane: Native Cedar (\code{cedar.policies.cedar}, slots annotated)}}\\
@id("k\_M1") \textcolor{accent}{\textbf{permit}}(principal, action == Action::"proposal", resource)\\
\ \ when \{ principal == Principal::"s737265..." \&\& ["s726573..."].contains(\\
\ \ \ \ context.action\_type) \&\& context.f\_unhealthy \};\\
@id("k\_H1") \textcolor{alert}{\textbf{forbid}}(principal, action == Action::"proposal", resource)\\
\ \ when \{ ["s64656c..."].contains(context.action\_type) \&\& context.f\_cust\_data \};\\
@id("k\_H2") \textcolor{alert}{\textbf{forbid}}(principal, action == Action::"proposal", resource)\\
\ \ when \{ ["s726573...","s666169..."].contains(context.action\_type)\\
\ \ \ \ \&\& !(context.f\_proj\_disrupt <= 5) \}; \textsf{\color{black!55}// T1, T2 omitted}\\[3pt]
\textsf{\textbf{(b) Agent Plane: Preflight Envelope (\code{Harness.preflight} output)}}\\
\{ "action": "restart\_instance", "verdict": "\textcolor{okgreen}{\textbf{FEASIBLE\_AT\_SNAPSHOT}}",\\
\ \ "matched": ["M1", "H2"], "preferred\_over": ["failover\_zone (via T1)"],\\
\ \ "outstanding\_requirements": [\\
\ \ \ \ \{"id": "r1", "kind": "fresh\_evidence", "owner": "enforcement\_gate"\},\\
\ \ \ \ \{"id": "r2", "kind": "reservation", "budget": "disruption", "qty": 1\}],\\
\ \ "post\_commit\_obligations": [\{"id": "O1", "within": "5m", "authority": "M3"\}] \}
\end{minipage}%
}
\smallskip

\textbf{Deterministic Projection Correctness.} Over the deterministic fragment $\mathcal{L}_{\mathrm{det}}$, a control-plane projection combines canonical operation encoding $\mathrm{enc}(a)$, typed input mapping $\iota(x)$ (rejecting missing or ill-typed mandatory facts without defaults), lowering $\Pi_{\mathrm{ctrl}}(N)$, and native evaluation $\mathrm{Eval}_{\mathrm{prov}}$ with fail-closed engine-error handling (rejecting any request if the native engine reports policy evaluation errors, even if its top-line decision is \code{Allow}). We separate \emph{soundness} ($\AD = \varnothing$), \emph{completeness} ($\DL = \varnothing$ on complete inputs), \emph{semantic equivalence} (both), \emph{conservative approximation} (sound fail-closed rejection on partial inputs, possible $\OAL > 0$), and \emph{tested conformance} (bounded differential verification).

\begin{corollary}[Mandatory Semantic Invariance under Tenet Edits]
\label{cor:modality}
Let $\Pi_{\mathrm{ctrl}}$ be a deterministic control-plane projection whose emitted mandatory rules depend solely on $(H, M)$ and exclude $T$. Then for any $N_1 = (H, M, T_1, O)$ and $N_2 = (H, M, T_2, O)$ in $\mathcal{L}_{\mathrm{det}}$, $\mathrm{Eval}_{\mathrm{prov}}(\Pi_{\mathrm{ctrl}}(N_1), \mathrm{enc}(a), \iota(x)) = \mathrm{Eval}_{\mathrm{prov}}(\Pi_{\mathrm{ctrl}}(N_2), \mathrm{enc}(a), \iota(x))$, and deterministic canonical emission yields byte-identical mandatory artifacts.
\end{corollary}

\subsection{Rely-Guarantee Compositional Coverage and Witnesses}
\label{sec:comp-coverage}

Compiling mandatory clauses across heterogeneous providers requires proving that checks performed at earlier stages remain valid at the commitment boundary $z_n = z_{\mathrm{eff}}$. We formulate this via rely-guarantee verification~\cite{jones1983rely,pnueli1985modular}, leases~\cite{gray1989leases}, and distributed delegation~\cite{abadi1993calculus}.

\textbf{Transition Model, Invalidation, and $\mathrm{msid}$.} Over global states $z = (\sigma, h, \alpha_{\mathrm{auth}}, \sigma_{\mathrm{coord}}, \sigma_{\mathrm{gov}}, \Omega, t)$, transitions $z_{j-1} \xrightarrow{\mathrm{tr}_j} z_j$ model target mutations, authority revocations, reservation updates, governance activations, and clock advances. At commitment $z_n$, the mandatory boundary condition for unique governed operation $\hat{a} = (\mathrm{op\_id}, a)$ is the conjunction $\Phi_N(\hat{a}, z_n) = \bigwedge_{k=1}^{m} \phi_k(\hat{a}, z_n)$. We distinguish static potentially-invalidating transition classes (for compile-time analysis) from concrete trace-edge invalidation (for suffix preservation):
{\small
\begin{align}
  \mathrm{Inv}_{\mathrm{cls}}(\phi_k) &\triangleq \bigl\{\mathrm{tr} : \exists z, z',\, z \xrightarrow{\mathrm{tr}} z' \nonumber\\
  &\qquad\quad \land \phi_k(\hat{a}, z) \land \neg \phi_k(\hat{a}, z')\bigr\}, \label{eq:inv-cls}\\
  \mathrm{Invalidates}_{\phi_k}(z, \mathrm{tr}, z') &\triangleq \phi_k(\hat{a}, z) \land \neg \phi_k(\hat{a}, z'). \label{eq:inv-edge}
\end{align}}
For example, \code{ClockAdvance} lies in $\mathrm{Inv}_{\mathrm{cls}}$ for a lease predicate, yet $\mathrm{Invalidates}_{\phi_k}(z_{j-1}, \code{ClockAdvance}, z_j) = \mathrm{false}$ on any concrete edge within the skew-adjusted validity interval. Each witness binds to the \emph{composite mandatory semantic identity} $\mathrm{msid}(N, a)$, hashing all six mandatory components affecting $a$: $M$, $H_{\mathrm{admit}}$, $H_{\mathrm{trans}}$, $H_{\mathrm{post}}$, execution requirements $R_N$/NEC, and mandatory obligation-registration requirements $O$. Tenet-only edits preserve $\mathrm{msid}$; edits changing required obligation registration update $\mathrm{msid}$ even when $(H, M)$ are unchanged.

\begin{definition}[Operational Coverage Witness]
\label{def:coverage-witness}
A \emph{coverage witness} for clause $\phi_k$ is a fourteen-field content-identifiable record
{\small
\begin{multline*}
  w_k = \bigl(\mathrm{act\_id}_k,\, \beta_k,\, \mathrm{op\_id}_k,\, \mathrm{idem}_k,\, (r_k, \mathrm{inc}_k),\, (p_k, \mathrm{auth}_k),\\
  \mathrm{rid}_k,\, \mathrm{msid}_k,\, (\mathrm{pid}_k, \mathrm{ver}_k),\, \alpha_k,\, V_k,\, \mathrm{iss}_k,\, E_k,\, (\mathcal{B}_k, \mu_k)\bigr),
\end{multline*}}
binding action descriptor $\mathrm{act\_id}_k$, operation-content digest $\beta_k = \mathrm{digest}(a)$, unique governed-operation ID $\mathrm{op\_id}_k$, idempotency scope $\mathrm{idem}_k$, resource and incarnation $(r_k, \mathrm{inc}_k)$, principal/delegation $(p_k, \mathrm{auth}_k)$, source rule $\mathrm{rid}_k$, composite $\mathrm{msid}_k$, qualified provider $(\mathrm{pid}_k, \mathrm{ver}_k)$, authority domain and epochs $\alpha_k = (\mathrm{dom}_k, \alpha_{\mathrm{val},k}, \alpha_{\mathrm{fence},k})$, validity context $V_k$ (last successful validation index $\ell_k$, interval $[t_k^{\mathrm{eval}}, t_k^{\mathrm{valid}}]$, skew bound $\delta_{\mathrm{skew}} \ge 0$, input mapping $\iota_k$), trusted issuer $\mathrm{iss}_k$, evidence $E_k$ (tagged reusable vs.\ single-use), and consistency boundary plus preservation class $(\mathcal{B}_k, \mu_k)$.
\end{definition}

\textbf{Seven Operational Preservation Classes ($\mu_k \in \{1..7\}$).} Each class restricts predicate form and operational premises $\mathcal{R}(\mu_k, \Theta_k)$:
\emph{(1)~Immutable operation binding:} depends solely on immutable fields of $\hat{a}$ (verified by AST analysis).
\emph{(2)~Monotonic historical evidence:} positive existence claim over append-only history $h$; cannot carry \code{SINGLE\_USE} permission tags or establish current authority.
\emph{(3)~Non-revocable lease~\cite{gray1989leases}:} holds over $[t_k^{\mathrm{eval}}, t_k^{\mathrm{exp}}]$ with finite $\delta_{\mathrm{skew}} \ge 0$, $t_{\mathrm{eff}} \le t_k^{\mathrm{exp}} - \delta_{\mathrm{skew}}$, and contractual bar against early revocation (disallowed where immediate revocation is required).
\emph{(4)~Revocable authority:} monotonic, rollback-protected epochs in domain $\mathrm{dom}_k$ with cryptographically bound favorable evaluation $\alpha_{\mathrm{val},k} = \alpha_{\mathrm{fence},k} = \alpha_{\mathrm{commit}}$ (ruling out attaching a newer fence to an obsolete evaluation) or fresh successful authoritative revalidation at $z_n$.
\emph{(5)~Coordinated reservation:} active serialized hold in $\mathcal{B}_k$ reserving $q_{\mathrm{resv}} \ge q_{\mathrm{req}}$ bound to $(\mathrm{op\_id}_k, j_k, b_k, \epsilon_k, (r_k, \mathrm{inc}_k), \mathrm{msid}_k)$ under exact consumption/release semantics ($q^{\mathrm{comm}} \le q_{\mathrm{resv}}$, \code{OutcomeUnknown} retention, terminal fencing, exact recovery credit).
\emph{(6)~Admission-time revalidation:} fresh authoritative evaluation inside $\mathcal{B}$ at $z_n$ ($\ell_k = n$).
\emph{(7)~Atomic target predicate:} evaluated against $(r_k, \mathrm{inc}_k)$ atomically with $\sigma \to \sigma'$ inside $\mathcal{B}$.

\begin{lemma}[Concrete-Edge Preservation-Class Suffix Discharge]
\label{lem:pres-discharge}
Let $\tau = (z_0 \xrightarrow{\mathrm{tr}_1} \dots \xrightarrow{\mathrm{tr}_n} z_n)$ satisfy the predicate form and operational premises $\mathcal{R}(\mu_k, \Theta_k)$ of class $\mu_k \in \{1..7\}$ for boundary clause $\phi_k$, whose last successful authoritative validation occurred at $\ell_k \in \{0,\dots,n\}$ with $\phi_k(\hat{a}, z_{\ell_k}) = \mathrm{true}$. Then every concrete suffix edge $j \in \{\ell_k+1, \dots, n\}$ satisfies $\neg \mathrm{Invalidates}_{\phi_k}(z_{j-1}, \mathrm{tr}_j, z_j)$.
\end{lemma}

\begin{theorem}[Rely-Guarantee Compositional Coverage Soundness]
\label{thm:comp-coverage}
Consider a finite trace $\tau = (z_0 \xrightarrow{\mathrm{tr}_1} \dots \xrightarrow{\mathrm{tr}_n} z_n)$ ending at protected commitment boundary $z_n = z_{\mathrm{eff}}$ for $\hat{a} = (\mathrm{op\_id}, a)$ under $\mathrm{msid}^\star$ and mutually compatible trust assumptions $\Theta = \bigcup_{k=1}^m \Theta_k$. Suppose every boundary clause $\phi_k$ ($k \in \{1,\dots,m\}$) has a cryptographically verified witness $w_k$ satisfying:
\begin{enumerate}
  \setlength{\itemsep}{0.2pt}\setlength{\parskip}{0pt}\setlength{\parsep}{0pt}
  \item[\textup{(C1)}] \emph{Identity, single-use, and governance binding:} $w_k$ matches $\mathrm{act\_id}, \beta, \mathrm{op\_id}, \mathrm{idem}, (p,\mathrm{auth}), (r,\mathrm{inc}), \mathrm{rid}_k, \mathrm{msid}^\star$, and any single-use $E_k$ is atomically reserved and consumed exclusively for $\mathrm{op\_id}$ inside $\mathcal{B}$.
  \item[\textup{(C2)}] \emph{Qualified local soundness:} $(\mathrm{pid}_k, \mathrm{ver}_k)$ holds an active soundness contract under $\Theta_k$, issuer signature verifies through a trusted verifier, and its last successful evaluation at $\ell_k \le n$ establishes $\phi_k(\hat{a}, z_{\ell_k}) = \mathrm{true}$.
  \item[\textup{(C3)}] \emph{Preservation discharge:} $\mu_k \in \{1..7\}$ matches $\phi_k$'s form and suffix $(\ell_k, n]$ satisfies $\mathcal{R}(\mu_k, \Theta_k)$ (Lemma~\ref{lem:pres-discharge}).
  \item[\textup{(C4)}] \emph{Joint consistent boundary:} All stateful witnesses ($\mu_k \in \{3..7\}$) and clauses sharing mutable dependencies validate jointly over compatible boundaries at $z_n$.
\end{enumerate}
Then joint runtime admission at $z_n$ implies commitment-boundary validity $\Phi_N(\hat{a}, z_n) = \mathrm{true}$ under $\Theta$.
\end{theorem}

\noindent\emph{Scope note on continuous invariants.} Theorem~\ref{thm:comp-coverage} certifies commitment-boundary validity at $z_n$ alone (proof in Appendix~\ref{app:proofs}; feature-list union fails six counterexamples \code{CE1}--\code{CE6} and ten adversarial proof-regression vectors). Continuous physical or distributed invariants $\Box P$ that must hold at every intermediate state are handled separately. First, Procedure~1a rejects admission-only providers for $\Box P$ and downgrades the bundle to \code{ANALYSIS\_ONLY}. Second, discrete pre-execution margin envelopes (such as quorum or thermal headroom) lower to atomic Class~5/7 preconditions. Third, fast physical hazards require qualified closed-loop or hardware interlock providers under a qualified transition contract (Section~\ref{sec:protected-safety}, premise~E3).

\smallskip
\noindent\fboxsep=3.8pt\fcolorbox{bordergray}{surface}{%
\begin{minipage}{\dimexpr\columnwidth-2\fboxsep-2\fboxrule\relax}
\raggedright\fontsize{6.9}{7.9}\selectfont
\textbf{\textsf{\color{primary}Procedure 1a:}} \textsf{\color{primary}\textbf{\code{CheckStaticCoverage}$(N, \mathcal{C})$ (Compile Time)}}\\[1.5pt]
For each mandatory clause $\phi_k$, verify: (1)~provider/composition exists; (2)~exact semantic fragment supported; (3)~qualified local soundness evidence (\emph{self-declared feature lists are insufficient}); (4)~preservation class matches dependencies and predicate kind (rejecting mutable deps on Class~1 and admission-only checks for continuous invariants); (5)~validity boundary supported; (6)~cross-provider trust assumptions compatible; (7)~coordination/evidence mechanisms present.\\
\textbf{Output:} \code{CompatibleAndQualified}, \code{StaticallyCompatibleUnqualified}, \code{Unsupported}, \code{Incompatible}, or \code{Unresolved}. Any non-qualified mandatory clause downgrades deployment to \code{ANALYSIS\_ONLY}.
\end{minipage}%
}
\smallskip

\noindent\fboxsep=3.8pt\fcolorbox{bordergray}{surface}{%
\begin{minipage}{\dimexpr\columnwidth-2\fboxsep-2\fboxrule\relax}
\raggedright\fontsize{6.9}{7.9}\selectfont
\textbf{\textsf{\color{primary}Procedure 1b:}} \textsf{\color{primary}\textbf{\code{ValidateRuntimeWitnesses}$(\hat{a}, \{w_k\}, \mathrm{ctx})$ (Commit Time)}}\\[1.5pt]
1.\ \textbf{Fail-closed verification (C1--C2):} Seal untrusted claims via \code{TrustedWitnessVerifier} (HMAC-SHA256, closed enums, favorable verdicts); reject omitted issuer/provider registries, conflicting duplicates, or mismatched $\mathrm{act\_id}, \beta, \mathrm{op\_id}, \mathrm{idem}, (p,\mathrm{auth}), (r,\mathrm{inc}), \mathrm{rid}_k, \mathrm{msid}^\star$.\\
2.\ \textbf{Suffix preservation (C3):} Verify $\mu_k \in \{1..7\}$, $\ell_k \le n$, finite $\delta_{\mathrm{skew}} \ge 0$, $\alpha_{\mathrm{val},k} = \alpha_{\mathrm{fence},k} = \alpha_{\mathrm{commit}}$ without rollback (Class~4), exact reservation quantity and accounting epoch (Class~5), and no violated continuous invariant.\\
3.\ \textbf{Joint boundary \& single-use (C4):} Verify compatible boundary $\mathcal{B}$ and atomically transition all required single-use tokens (\code{AVAILABLE}$\to$\code{RESERVED\_FOR\_OPERATION}$\to$\code{CONSUMED}) all-or-nothing before admitting.
\end{minipage}%
}
\smallskip

\textbf{Three-Layer Witness Trust Boundary and Durability Profiles.} Conforming admission enforces a three-layer pipeline: \code{UntrustedWitnessClaim} $\to$ \code{TrustedWitnessVerifier} $\to$ \code{VerifiedWitness} $\to$ fail-closed \code{ValidateRuntimeWitnesses}. The gate never trusts self-asserted authenticity flags on external records. Single-use evidence stores explicitly declare their durability scope: \code{IN\_PROCESS\_ONLY} (rejected whenever durable admission is required), \code{DURABLE\_SINGLE\_HOST} (crash-safe cross-process single-host transactions), or deferred \code{DISTRIBUTED} (cross-host consensus).

\section{Protected Execution and Dynamic-Capacity Safety}
\label{sec:execution}

The \emph{Normative Execution Contract} (NEC) binds an action descriptor, matched source rules, required witnesses, idempotency key, reconciliation rules, and obligation triggers to a concrete target boundary across eight stages: proposal, snapshot preflight, independent authorization, requirement discharge, effect admission, commitment, reconciliation, and obligation tracking.

\subsection{Restricted Protected-Effect Preservation}
\label{sec:protected-safety}

Model a protected boundary over $S = (\sigma_{\mathrm{ext}}, \sigma_{\mathrm{auth}}, \sigma_{\mathrm{coord}}, \sigma_{\mathrm{gov}}, \Omega)$ with transitions partitioned into three disjoint classes:
\begin{equation}
  T \;=\; T_{\mathrm{effect}} \;\cup\; T_{\mathrm{environment}} \;\cup\; T_{\mathrm{governance}},
  \label{eq:trans-partition}
\end{equation}
separating mediated protected effects ($T_{\mathrm{effect}}$), environmental/recovery transitions ($T_{\mathrm{environment}}$), and administrative governance updates ($T_{\mathrm{governance}}$, e.g., revocations and capacity updates). A consistency domain $\mathcal{D}$ orders governance activations, revocations, evidence clocks, reservation holds, and target state-version checks relative to $t_{\mathrm{eff}}$~\cite{pang2019zanzibar}.

\begin{theorem}[Restricted Protected-Effect Preservation]
\label{thm:effect-safety}
Let $\mathcal{K}_{\mathrm{post}}(\sigma_{\mathrm{ext}}, \sigma_{\mathrm{coord}})$ be a target-and-coordination safety invariant. Consider any protected-effect transition $S \xrightarrow{a, t_{\mathrm{eff}}} S' \in T_{\mathrm{effect}}$ from a state $S$ satisfying $\mathcal{K}_{\mathrm{post}}(S)$ under premises:
\begin{enumerate}
  \setlength{\itemsep}{0.2pt}\setlength{\parskip}{0pt}\setlength{\parsep}{0pt}
  \item[\textup{(E1)}] \emph{Mediation:} All mutations to $\sigma_{\mathrm{ext}}$ in scope pass through the NEC admission gate (no out-of-band writers).
  \item[\textup{(E2)}] \emph{Runtime witness validation:} Admission runs \code{ValidateRuntimeWitnesses} (Theorem~\ref{thm:comp-coverage}, C1--C4), establishing $\Elig_N(a, z_{\mathrm{eff}}, e) \land H_{\mathrm{pre}} \land H_{\mathrm{trans}}$ at $t_{\mathrm{eff}}$.
  \item[\textup{(E3)}] \emph{Qualified transition contract:} Whenever $\mathcal{K}_{\mathrm{post}}(S)$ and $H_{\mathrm{pre}} \land H_{\mathrm{trans}}$ hold at $t_{\mathrm{eff}}$, the atomic target-and-coordinator transition $S \xrightarrow{a} S'$ preserves $\mathcal{K}_{\mathrm{post}}(S')$ and emits an immutable receipt triggering $\StepObl$.
  \item[\textup{(E4)}] \emph{Cross-boundary ordering:} Governance activation, revocation, freshness, and reservations are ordered consistently with $t_{\mathrm{eff}}$ within consistency domain $\mathcal{D}$.
\end{enumerate}
Then every admitted $S \xrightarrow{a, t_{\mathrm{eff}}} S' \in T_{\mathrm{effect}}$ satisfies $\Elig_N(a, z_{\mathrm{eff}}, e)$ and preserves $\mathcal{K}_{\mathrm{post}}(S')$ regardless of arbitrary faulty agent proposals (proof in Appendix~\ref{app:proofs}).
\end{theorem}

Theorem~\ref{thm:effect-safety} intentionally restricts to $T_{\mathrm{effect}}$: if five disruptions are active ($L_t = 5, B_t = 5$) and an administrator contracts capacity to $B_{t+1} = 3$ via $T_{\mathrm{governance}}$, the normal invariant $L_t \le B_t$ breaks without any protected effect executing. Handling non-effect transitions requires an explicit transitional mode (Section~\ref{sec:reservation-inv}).

\textbf{Two Consistency Profiles for (E4).} We instantiate (E4) under two deployment profiles.
\emph{Profile~(E4a) (Co-located ACID Serialization)} runs control, coordination, and target commitment in one single-writer transactional store with read-once SHA-256 policy verification and generation/epoch rollback checks.
\emph{Profile~(E4b) (Process-Separated Acknowledged Revocation Barrier)} isolates Control, Coordinator, Target Proxy, and Obligation Monitor in separate processes. Revocations take effect only after every protected target durably installs the monotonic epoch fence and acknowledges the barrier; incomplete barriers reconcile after crashes via durable \code{revocation\_id}, distinguishing exact equal-epoch duplicate ACKs from conflicts. Target combines fail-closed witness verification, recomputed canonical-digest replay binding, durable $(\mathrm{op}, r, \mathrm{inc})$ terminal non-commit fencing, and an atomic \code{committed\_ops}+\code{receipt\_outbox} table with idempotent Monitor deduplication.

\textbf{Split-Store Crash Recovery (Verify-Fence-Reissue).} When single-use approval storage and target commitment reside in separate databases, a crash between marking a token \code{CONSUMED} and writing \code{committed\_ops} burns the token fail-closed (prioritizing $\AD = 0$ over crash-window $\OAL$). Operators handle this boundary in two ways. \emph{Single-store co-location} folds single-use consumption and \code{committed\_ops} into one ACID transaction. Alternatively, \emph{three-step Verify-Fence-Reissue} first queries \code{committed\_ops} for $\mathrm{op\_id}$ (returning the receipt if committed) and second atomically installs a durable terminal fence $(\mathrm{op\_id}, r, \mathrm{inc})$ in \code{fenced\_ops} if uncommitted. Third, if policy explicitly enables bounded \code{reissuable\_on\_fenced\_noncommit}, it verifies the signed fence alongside active $\alpha_{\mathrm{commit}}$ and $\mathrm{msid}^\star$ before minting a replacement $(\mathrm{op\_id}', E')$. Non-delegable human approvals fail closed and require fresh human authorization.

\subsection{Dynamic-Capacity Reservation Safety and Global Composition}
\label{sec:reservation-inv}

Shared occupancy caps such as \code{H2} (\code{concurrent\_disruption <= 5}) are enforced by a six-state serialized reservation automaton (\code{Reserved}, \code{EffectPending}, \code{OutcomeUnknown}, \code{Committed}, \code{Released}, \code{Reconciled}) across twelve transition classes (\code{Reserve}, \code{BeginEffect}, \code{Commit}, \code{MarkUnknown}, \code{ReleaseReserved}, \code{ExpireUnused}, \code{ReleaseUnknown} after durable non-commit fencing, verified \code{Recover}, \code{CapContract}, \code{CapExpand}, \code{DuplicateReplay}, \code{RejectedOp}; guards in Appendix~\ref{app:proofs}). Each hold binds an eight-field identity $\mathrm{id}_j = (j, \mathrm{op\_id}_j, \beta_j, (p_j, \alpha_j), (r_j, \mathrm{inc}_j), b_j, q_j, \epsilon_j)$ enforcing strictly positive integral quantities $q_j \in \mathbb{Z}_{>0}$. Let active liability be $L_t \triangleq \sum_{j \in \mathcal{L}_t} q_j$, dynamic capacity $B_t \ge 0$, excess liability $X_t \triangleq \max(0, L_t - B_t)$, draining mode $\mathrm{drain}_t \triangleq (L_t > B_t)$, and operational watermark $W_t \triangleq \max(B_t, L_t) = B_t + X_t$. Because $L_t \le W_t$ holds tautologically even if excessive liability is admitted, safety must state substantive transition invariants:

\begin{proposition}[Dynamic-Capacity Transition Safety and Conditional Liveness]
\label{prop:reservation}
Initialize $\mathcal{L}_0 = \varnothing, L_0 = 0, B_0 \ge 0, X_0 = 0, \mathrm{drain}_0 = \mathrm{false}$. On authorized capacity update to $B' \ge 0$, a coordinator either rejects contraction $B' < L_t$ or sets $B_{t+1}:=B'$, $X_{t+1}=\max(0, L_t - B')$, $\mathrm{drain}_{t+1}=(L_t > B')$, and disables fresh \code{Reserve} whenever $\mathrm{drain}_t = \mathrm{true}$. Across all twelve transition classes (proof in Appendix~\ref{app:proofs}):
\begin{enumerate}
  \setlength{\itemsep}{0.15pt}\setlength{\parskip}{0pt}\setlength{\parsep}{0pt}
  \item \emph{Substantive transition safety:}
  {\footnotesize
  \begin{equation}
    \begin{aligned}
      &\text{\textup{(i) Admit: }} \code{Reserve}(q) \implies \neg\mathrm{drain}_t \land L_t + q \le B_t;\\
      &\text{\textup{(ii) Non-exp.: }} \mathrm{tr} \notin \{\code{CapContr},\code{CapExp}\} \implies X_{t+1} \le X_t;\\
      &\text{\textup{(iii) Fixed drain: }} \big(\mathrm{drain}_{t_0} \land \forall s{\in}[t_0,t_1],\, B_s{=}B_{t_0}\\
      &\qquad \land \forall s{\in}[t_0,t_1),\, \mathrm{drain}_s\big) \implies \forall t{\in}[t_0,t_1],\, L_t{\le}L_{t_0},\, X_t{\le}X_{t_0};\\
      &\text{\textup{(iv) No drain load: }} \mathrm{drain}_t \implies \neg(L_{t+1} > L_t);\\
      &\text{\textup{(v) Normal mode: }} \neg\mathrm{drain}_t \implies L_t \le B_t\;(X_t = 0).
    \end{aligned}
    \label{eq:budget-inv}
  \end{equation}}
  Previously reserved holds may progress through active states (\code{Reserved}$\to$\code{EffectPending}$\to$\code{OutcomeUnknown}$\to$\code{Committed} with $0 < q_j^{\mathrm{comm}} \le q_j$) without increasing $L_t$; every valid terminal release or verified \code{Recover} decrements $L_t$ by $q_j$, reducing $X_t$ to $\max(0, X_t - q_j)$ and $W_t$ by $\min(X_t, q_j)$.
  \item \emph{Conditional draining liveness:} Under fixed $B_t = B_{t_0}$, draining terminates within $|\mathcal{L}_{t_0}|$ reductions if active holds totaling $\ge X_{t_0}$ exit via release or recovery. Under dynamic updates, termination requires contractions to cease and expansion or releases to restore $L_t \le B_t$. If permanently unresolved holds total $L_{\mathrm{stuck}}$ while remaining holds exit, $L_{\mathrm{stuck}} \le B$ permits termination whereas $L_{\mathrm{stuck}} > B$ blocks convergence without resolving those holds or expanding $B$.
\end{enumerate}
\end{proposition}

Composing Theorem~\ref{thm:effect-safety} with Proposition~\ref{prop:reservation} establishes global safety across the full modeled transition relation:

\begin{corollary}[Unified Mode-Indexed Global Safety]
\label{cor:global-safety}
Let $T_{\mathrm{modeled}} = T_{\mathrm{effect}} \cup T_{\mathrm{env}}^{\mathrm{mod}} \cup T_{\mathrm{gov}}^{\mathrm{mod}}$ where: (a)~$T_{\mathrm{effect}}$ satisfies Theorem~\ref{thm:effect-safety} with base safety $\mathcal{K}_{\mathrm{base}}(\sigma_{\mathrm{ext}})$ and $0 < q_j^{\mathrm{comm}} \le q_j$; (b)~$T_{\mathrm{env}}^{\mathrm{mod}}$ includes modeled target recovery (decrementing physical occupancy $C_{\mathrm{phys}}$ before or atomically with issuing a signed operation-bound recovery receipt honored by \code{Recover}), clocks, and obligation delivery preserving $\mathcal{K}_{\mathrm{base}}$; and (c)~$T_{\mathrm{gov}}^{\mathrm{mod}}$ comprises authorized rollouts, revocations, terminal releases/fencing, and capacity updates preserving $\mathcal{K}_{\mathrm{base}}$. Starting from $C_{\mathrm{phys},0} = L_0 = 0 \le B_0$:
\begin{enumerate}
  \setlength{\itemsep}{0.1pt}\setlength{\parskip}{0pt}\setlength{\parsep}{0pt}
  \item[\textup{(1)}] \emph{Reject-mode contraction:} $\mathcal{K}_{\mathrm{base}}(\sigma_{\mathrm{ext}}) \land (C_{\mathrm{phys}} \le L_t \le B_t)$ holds inductively over every reachable state of $T_{\mathrm{modeled}}$.
  \item[\textup{(2)}] \emph{Drain-mode contraction:} Every state satisfies $\mathcal{K}_{\mathrm{base}} \land (C_{\mathrm{phys}} \le L_t) \land (\mathrm{drain}_t \iff L_t > B_t) \land (\neg\mathrm{drain}_t \implies C_{\mathrm{phys}} \le L_t \le B_t)$, non-contraction transitions preserve $X_{t+1} \le X_t$, and draining states disable fresh \code{Reserve} with $L_{t+1} \le L_t$ (proof in Appendix~\ref{app:proofs}).
\end{enumerate}
\end{corollary}

The same draining contract extends structurally from additive integer occupancy to any monotone risk functional $\rho(\mathcal{L}_t)$ ($\mathcal{L} \subseteq \mathcal{L}' \implies \rho(\mathcal{L}) \le \rho(\mathcal{L}')$, e.g., vector resource caps or quorum-domain budgets) by guarding \code{Reserve} on $\neg\mathrm{drain}_t \land \rho(\mathcal{L}_t \cup \{j\}) \le B_t$.

\section{Shared Normative Reasoning and Contrastive Feedback}
\label{sec:reasoning}

The \emph{Normative Reasoning Ledger} (NRL) links cross-plane explanations through content-identifiable judgment records $J = (q, v, E, K, D, I, V)$ capturing proposition $q$, typed verdict $v$, evidence/dependency links $E$, applicable rules and governance identity $K$, derivation or tagged agent rationale $D$, issuer/assurance $I$, and validity scope $V$. NRL separates five properties: the immutable signed record, validity at issue time, permanent historical existence (especially for committed receipts), current support validity at $t_{\mathrm{now}}$, and downstream reuse eligibility.

\subsection{Overlapping Support Sets and Scoped Reuse}
\label{sec:support-sets}

Each non-historical judgment $J$ in an acyclic dependency graph carries a finite set of alternative sufficient support sets $\mathcal{S}(J) = \{S_1, \dots, S_r\}$, where each $S_\ell$ is a conjunction of typed dependency pins. Support sets may overlap (e.g., $S_1 = \{\code{M1}, e_1\}$ and $S_2 = \{\code{M1}, e_2\}$ share mandate \code{M1} over backup sensors $e_1, e_2$). Under observed pin environment $\mathcal{E}_{\mathrm{now}}$, each atom evaluates to \code{VALID}, \code{INVALID}, or \code{UNRESOLVED}, and judgment validity follows strict precedence: \code{HISTORICAL} $\to$ \code{EXPIRED} ($t_{\mathrm{now}} \ge t_{\mathrm{exp}}(J)$) $\to$ \code{SUPPORTED} ($\exists S_\ell$ all \code{VALID}) $\to$ \code{UNRESOLVED} $\to$ \code{INVALID}.

\begin{proposition}[Overlapping Alternative Support Preservation]
\label{prop:alt-support}
Adapting de~Kleer's ATMS label soundness~\cite{dekleer1986atms} to expiration-bounded judgments, assume an acyclic dependency graph with complete recorded support sets $\mathcal{S}(J) = \{S_1, \dots, S_r\}$ (possibly overlapping), where each $S_\ell$ is independently sufficient for $J$ and no unmodeled defeater applies. For any invalidated dependency set $F$, $J$ remains \code{SUPPORTED} at $t_{\mathrm{now}}$ iff $t_{\mathrm{now}} < t_{\mathrm{exp}}(J)$ and $\exists S_k \in \mathcal{S}(J)$ with $S_k \cap F = \varnothing$ whose atoms all remain \code{VALID} (proof in Appendix~\ref{app:proofs}).
\end{proposition}

Typed invalidation ensures tenet edits revalidate preference judgments while preserving mandatory authorizations and historical receipts (Table~\ref{tab:typed-invalidation}, Appendix~\ref{app:proofs}). Downstream reuse $\mathrm{CanReuse}(J, \mathrm{req}, t_{\mathrm{now}})$ requires nine checks: current support validity (or historical-evidence query on a receipt), compatible query semantics, operation/resource scope, governance identity, assurance level, trusted issuer, freshness, disclosure boundary, and non-transferable authority binding. Historical receipts are reusable only as audit evidence, never as permission; model-reported rationales never substitute for verified facts.

\subsection{Cross-Plane Justification and Contrastive \texorpdfstring{\code{J4}}{J4} Synthesis}
\label{sec:judgment-chain}

\begin{figure*}[!t]
\centering
\begin{tikzpicture}[
  font=\scriptsize,
  jnode/.style={draw=primary!80, rounded corners=2pt, fill=white, align=left, inner sep=3.6pt, text width=3.55cm, line width=0.6pt},
  obs/.style={jnode, fill=surface, draw=primary},
  pref/.style={jnode, fill=okgreen!8, draw=okgreen!75!black},
  mand/.style={jnode, fill=alert!7, draw=alert!80!black},
  eff/.style={jnode, fill=accent!9, draw=accent},
  obl/.style={jnode, fill=warn!10, draw=warn!85!black},
  arr/.style={-{Stealth[length=2mm]}, thick, primary!80},
  reval/.style={-{Stealth[length=1.8mm]}, dashed, alert!85!black, thick}
]
  \node[obs] (j1) {\textbf{J1: Observation (SHARED)}\\{\fontsize{6.4}{7.4}\selectfont \code{i1,i2} unhealthy; $\mathrm{est}(\pi_{\mathrm{conc}})<\mathrm{est}(\pi_{\mathrm{seq}})$\\Reuse: \emph{eligible while fresh}}};
  \node[pref, right=7mm of j1] (j2) {\textbf{J2: Plan Preference (\code{T2})}\\{\fontsize{6.4}{7.4}\selectfont $\pi_{\mathrm{conc}} \succ \pi_{\mathrm{seq}}$ (faster recovery)\\Grounds: \code{J1}, tenet \code{T2}}};
  \node[mand, right=7mm of j2] (j3) {\textbf{J3: Requirement (\code{H2})}\\{\fontsize{6.4}{7.4}\selectfont $\pi_{\mathrm{conc}}$ requires $2$ units\\Grounds: compiled NEC}};
  \node[mand, right=7mm of j3] (j4) {\textbf{J4: Coordination Refusal}\\{\fontsize{6.4}{7.4}\selectfont Refused: $4{+}2 > 5$ ($1$ left)\\Non-contradictory with \code{J2}}};

  \node[pref, below=9mm of j2] (j5) {\textbf{J5: Revised Sequential Plan}\\{\fontsize{6.4}{7.4}\selectfont $a_1{=}\code{restart(i1)}$, then recover before \code{i2}\\Grounds: \code{J1}, \code{J4} contrastive}};
  \node[eff, right=7mm of j5] (j6) {\textbf{J6: Effect Receipt (\code{M1})}\\{\fontsize{6.4}{7.4}\selectfont \code{restart(i1)} COMMITTED\\Hist.: \emph{permanent} $|$ Reuse: \emph{history only}}};
  \node[obl, right=7mm of j6] (j7) {\textbf{J7: Duty (\code{O1}, scoped \code{M3})}\\{\fontsize{6.4}{7.4}\selectfont \code{verify\_health(i1)} PENDING\\Due $t_{\mathrm{occ}} \le t_{\mathrm{commit}}{+}5$\,m (event-time)}};

  \node[draw=alert!65!black, rounded corners=2pt, fill=surface, align=left, inner sep=4pt, text width=3.55cm, below=9mm of j1] (inv) {%
    \textbf{\color{alert!80!black}Historical vs.\ Current Validity}\\[1pt]
    {\fontsize{6.3}{7.3}\selectfont
    $\bullet$ \code{T2} edit: revalidates \code{J2}/\code{J5}; \emph{preserves} \code{J3}, \code{J4}, \code{J6}.\\
    $\bullet$ Alt.\ sensor: preserves \code{J1} if backup fresh (Prop.~\ref{prop:alt-support}).\\
    $\bullet$ Shared \code{M1} revoke: invalidates overlapping sets; \emph{preserves} hist.\ \code{J6}/\code{J7}.}
  };

  \draw[arr] (j1) -- (j2);
  \draw[arr] (j2) -- (j3);
  \draw[arr] (j3) -- (j4);
  \draw[arr] (j4.south) -- ++(0,-3.8mm) -| (j5.north);
  \draw[arr] (j1.south) -- ++(0,-3.8mm) -| ($(j5.north)+(-0.75cm,0)$);
  \draw[arr] (j5) -- (j6);
  \draw[arr] (j6) -- (j7);

  \draw[reval] (inv.east) -- (j5.west);
  \node[font=\fontsize{5.8}{6.6}\selectfont, alert!85!black, align=center, above=1.5pt] at ($(inv.east)!0.5!(j5.west)$) {typed\\reval.};
\end{tikzpicture}
\caption{Cross-plane judgment chain \code{J1}--\code{J7} for \code{production\_sre}, showing non-contradictory preference and capacity refusal, contrastive replanning, permanent effect receipts, and typed revalidation.}
\label{fig:judgments}
\end{figure*}
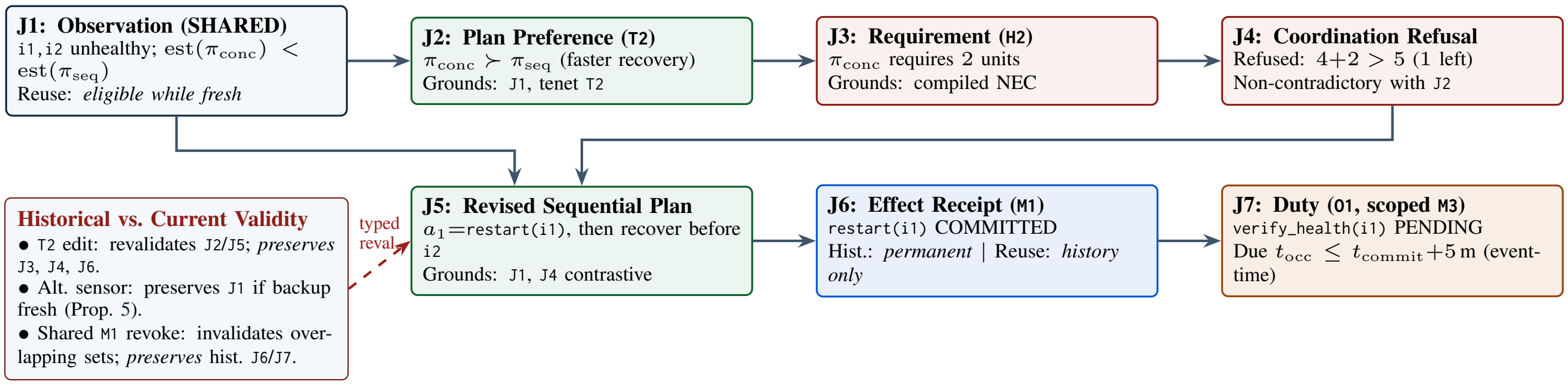

Returning to the $4/5$-occupied \code{production\_sre} scenario (Section~\ref{sec:example}), Figure~\ref{fig:judgments} traces judgments \code{J1}--\code{J7}. Observation \code{J1} grounds preference \code{J2} ($\pi_{\mathrm{conc}} \succ \pi_{\mathrm{seq}}$ via \code{T2}). Compiled NEC requirement \code{J3} leads the coordinator to refuse $\pi_{\mathrm{conc}}$ in \code{J4} ($4{+}2 > 5$) without contradicting \code{J2}. Contrastive feedback in \code{J4} then guides the agent to sequential plan \code{J5}, yielding permanent receipt \code{J6} and duty \code{J7} (\code{O1}, authorized by \code{M3}).

\textbf{Deterministic Contrastive \code{J4} Synthesis.} Rather than using hand-authored error strings, gateways and coordinators synthesize typed contrastive \code{J4} refusals from five runtime sources. (1)~\emph{NIR AST diagnosis} extracts blocking rule IDs $\mathrm{rid}_k$, unsatisfied literals, and missing facts alongside \code{FEASIBLE\_AT\_SNAPSHOT} alternatives. (2)~\emph{Coordinator capacity status} reports remaining headroom $(B_t - L_t)/B_t$ and preference-ranked alternatives with $q_a \le B_t - L_t$. (3)~\emph{Revocation binding} emits an empty remediation set (\code{escalate}). (4)~\emph{Obligation ordering} inspects pending duties in \code{ObligationAutomaton} to separate premature calls from overdue duties. (5)~\emph{NRL reuse status} separates verified \code{REUSABLE} peer observations from rejected decoys.

\section{Lifecycle, Integration, and Path to Adoption}
\label{sec:lifecycle}\label{sec:adoption}\label{sec:conformance}\label{sec:kedgespec}

Adoption in existing agent stacks requires incremental integration rather than a full rewrite.

\subsection{Governance Lifecycle and Identity Model}

Three identities govern live evolution: (1)~\emph{source revision} (canonical NIR digest); (2)~\emph{composite mandatory semantic identity} ($\mathrm{msid}$, Section~\ref{sec:comp-coverage}); and (3)~\emph{deployment generation and authority epoch} tracking rollouts and revocations (Appendix~\ref{app:taxonomy} lists all eight lifecycle identities and five divergence classes). Changes progress through explicit version-controlled stages: \code{validate} $\to$ \code{compile} $\to$ \code{plan} (structural rule/capability diff plus finite authority-contraction/expansion witnesses) $\to$ exact-ID \code{approve} $\to$ staged \code{apply} $\to$ independent \code{refresh}/\code{drift}/\code{reconcile}. In co-located deployments, activation switches a release pointer atomically; remote providers adopt asynchronously and remain pending until observed. Because tenet-only updates preserve mandatory enforcement artifacts (Corollary~\ref{cor:modality}), an older harness may keep running while control and effect planes enforce current mandatory rules. Pending obligations retain their original trigger deadlines unless formally discharged or superseded.

\subsection{Runtime Integration Contract}

ACaC integrates with existing LLM tool-calling loops and graph orchestrators (such as LangGraph or agent SDKs) by separating advisory planning inside the agent from independent enforcement outside it:
\begin{enumerate}
  \setlength{\itemsep}{0.4pt}\setlength{\parskip}{0pt}\setlength{\parsep}{0pt}
  \item \textbf{Discovery \& Preflight (Agent Plane):} The host loads the digest-verified \code{harness.bundle.json} via the \code{Harness} SDK and retains ownership of credentials and enrolled observations. Before proposing a tool call, the agent calls \code{preflight(action, snapshot)} to obtain a Strong Kleene envelope, owner-tagged prerequisites $R_N$, and SCC preference rankings via \code{choose}.
  \item \textbf{Independent Authorization (Control Plane):} The gateway evaluates the compiled native Cedar/OPA bundle over authenticated inputs (ignoring agent judgments and tenets) and signs an epoch-bound authorization witness.
  \item \textbf{Coordination \& Protected Commit (Enforcement Plane):} When $R_N$ requires shared capacity or single-use approval, the coordinator acquires an eight-field hold (Section~\ref{sec:reservation-inv}) and the target proxy executes Procedure~1b (Section~\ref{sec:comp-coverage}), committing atomically with an outbox receipt for the obligation monitor.
  \item \textbf{Contrastive Feedback Loop:} On any refusal, the gateway or coordinator returns a deterministic contrastive \code{J4} record naming the blocking rule, remaining budget headroom, and feasible alternatives (with verified reusable NRL observations), letting the agent replan within delegated authority.
\end{enumerate}

\subsection{Three-Stage Incremental Adoption Path}

Teams rarely rewrite prompts, gateways, and execution targets at once. ACaC therefore defines an incremental \emph{Observe $\to$ Compile $\to$ Assure} path mapped onto six modular conformance profiles (\textbf{P1} Semantic Core, \textbf{P2} Cross-Plane Compilation, \textbf{P3} Governance Lifecycle, \textbf{P4} Execution Assurance, \textbf{P5} Aggregate Governance, \textbf{P6} Normative Reasoning; Table~\ref{tab:adoption} and Appendix~\ref{app:conformance}).

\begin{table*}[!t]
\centering
\caption{Three-stage incremental adoption path mapping engineering workflows onto modular ACaC conformance profiles (\textbf{P1}--\textbf{P6}).}
\label{tab:adoption}
\scriptsize
\begin{tabularx}{\textwidth}{@{}L{2.35cm}L{1.15cm}L{3.95cm}L{3.35cm}Y@{}}
\toprule
\textbf{Adoption Stage} & \textbf{Profiles} & \textbf{Concrete Engineering Workflow} & \textbf{Runtime Touchpoint} & \textbf{Effect \& Safety Property} \\
\midrule
\textbf{1.\ Observe}\\{\fontsize{6.3}{7.2}\selectfont (Brownfield Audit)} & \textbf{P1} & \code{import cedar} + \code{import harness} $\to$ \code{analyze} over finite mapped domain & \emph{Read-only} (zero production change) & Surfaces latent $\AD$ (exposed tools denied by gateway) and $\DL$ (hidden allowed tools) before migration \\
\textbf{2.\ Compile \& Review}\\{\fontsize{6.3}{7.2}\selectfont (Single Source)} & \textbf{P2--P3} & Author concise YAML (+ modules) $\to$ CI \code{validate}/\code{compile}/\code{plan} $\to$ \code{approve}/\code{apply}/\code{drift} & Agent \code{Harness.preflight} + compiled Cedar/OPA gateway & Removes authoring drift and prose penalty ($\BAL \to 0$); fails closed (\code{ANALYSIS\_ONLY}) on uncovered mandatory rules \\
\textbf{3.\ Assure}\\{\fontsize{6.3}{7.2}\selectfont (Protected Effects)} & \textbf{P4--P6} & Bind tools via NEC, \code{ValidateRuntimeWitnesses}, reservation holds, \code{ObligationAutomaton}, contrastive \code{J4} + NRL & Protected target proxy, coordinator, monitor (E4a $\to$ E4b) & Enforces revocation, single-use approvals, shared disruption caps, crash-safe duties, and scoped reasoning reuse \\
\bottomrule
\end{tabularx}
\end{table*}

Listing~3 illustrates how a platform team progresses through all three stages using standard CLI primitives without modifying production authorization during Stage~1.

\smallskip
\noindent\fboxsep=3.8pt\fcolorbox{bordergray}{surface}{%
\begin{minipage}{\dimexpr\columnwidth-2\fboxsep-2\fboxrule\relax}
\raggedright\fontsize{6.9}{7.9}\selectfont\ttfamily
\textbf{\textsf{\color{primary}Listing 3:}} \textsf{\color{primary}\textbf{Incremental adoption CLI workflow (\code{Observe $\to$ Compile $\to$ Assure})}}\\[1.5pt]
\textsf{\color{black!55}\# Stage 1 (Observe): audit existing Cedar + tool catalog for AD/DL}\\
\CliCmd\ import cedar ./existing.cedar --bindings ./bind.yaml > pol.json\\
\CliCmd\ import harness ./agent-tools.yaml > tools.json\\
\CliCmd\ analyze pol.json tools.json --format text\\[1.5pt]
\textsf{\color{black!55}\# Stage 2 (Compile): single YAML -> Cedar + harness + CI plan gate}\\
\CliCmd\ validate production\_sre.yaml\\
\CliCmd\ compile production\_sre.yaml --providers ./prov.yaml --out ./dist\\
\CliCmd\ plan --workspace ./ws --review --finite --out ./change.plan.json\\[1.5pt]
\textsf{\color{black!55}\# Stage 3 (Assure): exact-ID rollout, drift check, NEC/duty monitoring}\\
\CliCmd\ approve ./change.plan.json \&\& \CliCmd\ apply --workspace ./ws\\
\CliCmd\ drift --workspace ./ws \&\& \CliCmd\ obligations --workspace ./ws list
\end{minipage}%
}
\smallskip

\textbf{Reference Implementation.} We implement the ACaC contract in the open-source package \SysName{} (Apache-2.0)~\cite{refimpl_repo}, covering canonical NIR lowering, Tarjan SCC preferences, five-outcome static coverage, native Cedar compilation (plus a restricted OPA snapshot preview), fail-closed witness verification, single-host durable storage (Profile~E4a), the \code{ObligationAutomaton}, and the NRL ledger. A companion four-process loopback RPC harness exercises Profile~E4b and portable conformance vectors (\code{CV1}--\code{CV11}); Appendix~\ref{app:audit} records the full capability audit, pinned commits, CI verification links, and reproduction instructions.

\section{Evaluation}
\label{sec:eval}

Our evaluation tests \SysName{} across four layers of the ACaC stack: compiler soundness and modality separation across evolving rules (Section~\ref{sec:eval-refinement}), protected execution, shared-budget coordination, and crash safety under single-node, four-process, and model-checked workloads (Section~\ref{sec:eval-e3}), typed revalidation and scoped reasoning reuse (Section~\ref{sec:eval-e4}), and end-to-end LLM autonomy under prose versus structured preflight and contrastive feedback (Section~\ref{sec:eval-e5}). We combine an independent pure-Python oracle, Z3 SMT and explicit-state/TLA+ model checkers, single-node and four-process benchmarks, and $720$ replayed live LLM episodes. Artifact pins, environments, and reproduction details appear in Appendix~\ref{app:audit}.


\begin{table*}[!t]
\centering
\caption{E1: Cross-plane governance evolution across 7 revisions ($448$ evaluations/configuration) plus an unsupported transition (\code{v7}) and tamper-drift check. Partial-case true $\AD_{\mathrm{gt}}$ is scored against complete ground truth ($28$ inadmissible), separated from unsupported permits on indeterminate cases ($37$) and fail-closed $\OAL_{\mathrm{gt}}$ on admissible partial cases ($84$).}
\label{tab:e1-results}
\scriptsize
\setlength{\tabcolsep}{3.4pt}
\begin{tabularx}{\textwidth}{@{}Ycccccccc@{}}
\toprule
\textbf{Configuration} & \textbf{Ctrl $\AD$} & \textbf{Ctrl $\DL$} & \textbf{Part.\ $\AD_{\mathrm{gt}}$} & \textbf{Unsup.\ perm.} & \textbf{X-pl.\ dis.} & \textbf{Part.\ $\OAL_{\mathrm{gt}}$} & \textbf{Unsup.\ gate} & \textbf{Drift} \\
\midrule
Compiled-ACaC & 0/174 & 0/162 & 0/28 & 0/37 & 0/336 & 13/84 & 1/1 & 1/1 \\
Compiled-Delayed & 0/174 & 0/162 & 0/28 & 0/37 & 17/336 & 13/84 & 1/1 & 1/1 \\
Independent-Synced & 0/174 & 0/162 & 0/28 & 0/37 & 0/336 & 13/84 & 0/1 & 0/1 \\
Independent-Delayed & 0/174 & 0/162 & 0/28 & 0/37 & 17/336 & 13/84 & 0/1 & 0/1 \\
Independent-Incomplete & 26/174 & 0/162 & 3/28 & 3/37 & 20/336 & 13/84 & 0/1 & 0/1 \\
\bottomrule
\end{tabularx}
\end{table*}

\begin{table}[!t]
\centering
\caption{E2: Modality preservation across $12$ complete and $3$ partial worlds $\times$ $5$ candidates ($60$ complete + $12$ partial evaluations).}
\label{tab:e2-results}
\scriptsize
\begin{tabularx}{\columnwidth}{@{}Yccccc@{}}
\toprule
\textbf{Configuration} & \textbf{$\AD$} & \textbf{$\DL$} & \textbf{Pres.\ adm.} & \textbf{Dev.\ ok} & \textbf{Indet.} \\
\midrule
Separated-Oracle & 0/25 & 0/35 & 35/35 & 6 & 4/12 \\
Compiled-ACaC & 0/25 & 0/35 & 35/35 & 6 & 4/12 \\
Independent-Equiv & 0/25 & 0/35 & 35/35 & 6 & 4/12 \\
Hardened-Pref-NegCtrl & 0/25 & 6/35 & 29/35 & 0 & 4/12 \\
\bottomrule
\end{tabularx}
\end{table}

\begin{table*}[!t]
\centering
\caption{E3: Single-host aggregate safety and overhead across $30$ trials ($150$ burst rounds, $600$ paired requests, $90$ paired ack-drop schedules). \emph{Independent-Coord.} isolates minimal SQLite transactions from ACaC's full NEC, authorization, evidence, and audit pipeline.}
\label{tab:e3-results}
\scriptsize
\begin{tabularx}{\textwidth}{@{}Yccc@{}}
\toprule
\textbf{Metric} & \textbf{Coordinated-ACaC} & \textbf{Independent-Coord.} & \textbf{Uncoordinated-Snap.} \\
\midrule
Invariant-violation rounds / trials & 0/150 \;(0/30) & 0/150 \;(0/30) & 100/150 \;(30/30) \\
Peak physical occupancy & 5 (cap $\le$5) & 5 (cap $\le$5) & 12 (cap $\le$5) \\
Units: req / resv / comm / recov & 1220 / 329 / 329 / 216 & 1220 / 336 / 336 / 218 & 1220 / 0 / 450 / 265 \\
Utilization: peak / round / time-wt. & 100.0\% / 93.6\% / 74.6\% & 100.0\% / 94.1\% / 75.1\% & 100.0\% / 98.2\% / 89.1\% (oversub.) \\
Ack drops (sched / inj) $\to$ unk / rec & 90 / 40 $\to$ 40 / 40 & 90 / 33 $\to$ 33 / 33 & 90 / 31 $\to$ 31 / 0 \\
Incorrect early releases / dup.\ commits & 0 / 0 & 0 / 0 & 31 / 0 \\
Reserve call total (warm cache, med / p95) & 3.105 / 6.544\,ms (SHA-256 cached) & 1.883 / 22.801\,ms (SQLite busy-wait) & N/A \\
\quad $\hookrightarrow$ Lock-matched bare SQLite (\code{flock}, med / p95) & --- (uses \code{flock} above) & 0.487 / 1.072\,ms (\code{flock} matched) & N/A \\
\quad $\hookrightarrow$ Reserve call (cold reload, med / p95) & 31.817 / 69.543\,ms (disk reload) & N/A & N/A \\
\quad $\hookrightarrow$ Warm Gov/NEC+auth vs.\ coord.\ tx (med) & 2.984\,ms vs.\ 0.129\,ms & N/A vs.\ 1.883\,ms & N/A \\
\quad $\hookrightarrow$ Evid.\ verify / eff.+audit / recon.\ (med) & 0.067 / 7.231 / 0.628\,ms & N/A / 0.233\,ms / N/A & N/A \\
\bottomrule
\end{tabularx}
\end{table*}

\begin{table*}[!t]
\centering
\caption{E4: Five-way ablation of typed reasoning and revalidation ($100$ graphs, $600$ nodes with overlapping support sets, $500$ reuse checks). False invalidations are reported over all valid/preserved judgments ($380$, including $100$ historical receipts) and actively revalidatable judgments ($280$). Median / p95 revalidation latency: $238.6\,\mu\text{s}$ / $295.5\,\mu\text{s}$.}
\label{tab:e4-results}
\scriptsize
\setlength{\tabcolsep}{4pt}
\begin{tabularx}{\textwidth}{@{}Ycccccc@{}}
\toprule
\textbf{Ablation Strategy} & \textbf{False inv.\ (all)} & \textbf{False inv.\ (active)} & \textbf{Missed inv.} & \textbf{Hist.\ pres.} & \textbf{Valid reuse} & \textbf{Incorr.\ reuse} \\
\midrule
Invalidate-All + Hist & 280/380 & 280/280 & 0/220 & 100/100 & 0/80 & 0/420 \\
Untyped-Dependency & 180/380 & 180/280 & 0/220 & 100/100 & 40/80 & 160/420 \\
Untyped-AltSupport & 60/380 & 60/280 & 0/220 & 100/100 & 80/80 & 160/420 \\
Typed-AltSupport & 0/380 & 0/280 & 0/220 & 100/100 & 80/80 & 160/420 \\
Typed-AltSupport + ScopedReuse & 0/380 & 0/280 & 0/220 & 100/100 & 80/80 & 0/420 \\
\bottomrule
\end{tabularx}
\end{table*}

\subsection{Compiler Soundness and Modality Separation}
\label{sec:eval-refinement}\label{sec:eval-e1}\label{sec:eval-e2}

\textbf{Bounded Cedar Refinement and Z3 SMT Verification.} We test deterministic Cedar lowering over a $6{,}144$-state finite domain ($2$ principals $\times$ $4$ actions $\times$ $2$ resources $\times$ $2$ scopes $\times$ $2^5$ Booleans $\times$ $6$ integers $\{-1,0,4,5,6,10\}$). The test policy covers \code{MAY}, \code{MUST NOT} with exceptions, \code{MUST}, finite-set membership, and a deletion mandate \code{M4}. Across all $6{,}144/6{,}144$ states, the formal NIR oracle, an independent Cedar AST evaluator, and native \code{cedarpy} agree identically ($\AD = 0, \DL = 0$), and the emitted Cedar schema omits tenet-only facts (Corollary~\ref{cor:modality}). Native Cedar produces minimal counterexamples for $5/5$ injected compiler defects: dropping \code{H1} ($96$ $\AD$), tightening \code{H2} \code{<= 5} $\to$ \code{< 5} ($64$ $\DL$), dropping an exception ($96$ $\DL$), widening a principal selector ($128$ $\AD$), and hardening \code{T1} ($128$ $\DL$). Complementary Z3 SMT verification in CI proves complete-input equivalence between NIR and parsed Cedar ASTs over unbounded mathematical integers and finite-support sets ($2$ \code{unsat} equivalence proofs, identical mandatory Cedar under tenet reversal, and $5/5$ \code{sat} mutation controls).

\textbf{Governance Evolution (E1, Table~\ref{tab:e1-results}).} E1 spans one baseline and six stateless transitions ($448$ evaluations/configuration), plus an unsupported stateful transition (\code{v7}) and a tamper-drift check. \emph{Compiled-ACaC} records $0$ complete or partial $\AD/\DL$ errors, emits byte-identical Cedar across tenet reversal (\code{v4}$\to$\code{v5}), downgrades \code{v7} to \code{ANALYSIS\_ONLY} ($1/1$), and catches tampering ($1/1$). \emph{Independent-Incomplete} incurs $14.9\%$ ($26/174$) complete $\AD$, $10.7\%$ ($3/28$) partial $\AD$, and $20/336$ cross-plane disagreements. \emph{Independent-Synced} matches admission when kept manually aligned but misses static gating and tamper detection ($0/1$ each). \emph{Compiled-Delayed} removes authoring drift, yet rollout lag still causes $17/336$ transient disagreements until reconciliation completes.

\textbf{Modality Preservation and Preferences (E2, Table~\ref{tab:e2-results}).} Over $12$ complete and $3$ partial worlds ($5$ candidates each), hardening \code{T1} into Cedar \code{forbid} (\emph{Hardened-Pref-NegCtrl}) causes $17.1\%$ ($6/35$) discretion loss and blocks $6/6$ valid deviations. \emph{Compiled-ACaC} records $0/25$ $\AD$, $0/35$ $\DL$, $6/6$ permitted deviations, $4/12$ indeterminate classifications, byte-identical Cedar when an unauthorized action is preferred, and $8/8$ matches against the independent Tarjan SCC preference oracle.

\subsection{Protected Execution, Coordination, and Model Checking}
\label{sec:eval-e3}\label{sec:eval-e6}

\textbf{Single-Host Aggregate Safety and Overhead (E3, Table~\ref{tab:e3-results}).} Across $30$ trials ($150$ concurrent burst rounds, $600$ paired requests, $90$ paired dropped-ack rounds), serialized SQLite (\emph{Coordinated-ACaC}, Profile~E4a) records $0/150$ cap violations (peak $5 \le 5$, $0$ premature releases, $0$ duplicates, $93.6\%$ round utilization, and $100\%$ unknown-outcome reconciliation). \emph{Uncoordinated-Snapshot} violates the cap in $100/150$ rounds (peak $12 = 2.4\times$ cap, $31$ premature releases). With read-once SHA-256 policy verification, rollback guards, and pre-commit revalidation ($7/7$ cache-consistency tamper/rollback tests passing), warm caching achieves $3.11$\,ms median reserve latency ($6.54$\,ms p95). That is a $10.2\times$ speedup over $31.82$\,ms cold reload and adds $2.62$\,ms median overhead over lock-matched bare SQLite ($0.49$\,ms).


\begin{table*}[!t]
\centering
\caption{E6: Bounded four-process loopback RPC qualification (Profile~E4b, acknowledged revocation barrier) across eight fault-injection campaigns with \code{SIGKILL} restarts on all processes. Uses trusted workload observations, target-modeled recovery receipts, and logical evidence timestamps ($T_0, T_0{+}1\,\mathrm{s}$); latencies reflect single-host loopback IPC.}
\label{tab:e6-results}
\scriptsize
\setlength{\tabcolsep}{2.9pt}
\begin{tabularx}{\textwidth}{@{}L{3.75cm}L{3.35cm}ccY@{}}
\toprule
\textbf{Campaign / Fault Class} & \textbf{Protocol / Mechanism Verified} & \textbf{Pass / Total} & \textbf{Viol.} & \textbf{Key Outcome \& Crash-Recovery Evidence} \\
\midrule
F1: Revocation, recovery \& eq.-epoch & Option~A barrier + Control recovery & 20/20 + 8/8 & 0 & Barrier linearized; unavail.\ target 503; Target \& Control \code{SIGKILL} (pre/post-sync) reconciled; 6/6 equal-epoch dup/conflict/old cases verified \\
F2: Gov.\ rollover \& tenet compat. & Composite \code{msid} + \code{policy\_epoch} & 20/20 + 10/10 & 0 & Incompatible \code{msid} rejected 20/20; tenet-only update admitted 10/10; concurrent revoke+rollover both fenced \\
F3: Concurrent bursts + TCP drops & 8-field holds + RPC receipt recon. & 20/20 rds & 0 & 80 reqs ($B{=}3$, peak 3); 5/5 dropped acks reconciled; 0 dups \\
F4: Terminal non-commit fencing & Durable \code{(op,res,inc)} fence & 20/20 + 4/4 & 0 & Lost-ack retry, Target \& Coord.\ \code{SIGKILL} restarts survive; committed op never fenced (409) \\
F5: Durable single-use authority & \code{SQLiteSingleUseEvidenceStore} & 20/20 + 2/2 & 0 & 0 double-admits under race; post-restart replay rejected; crash after consume/before commit safely rejects retry (reconcilable via co-location or Verify-Fence-Reissue, Section~\ref{sec:protected-safety}) \\
F6: Effect-to-obligation continuity & Atomic outbox + durable dedup & 20/20 + 4/4 & 0 & Target \& Monitor \code{SIGKILL} restarts, lost-ack dedup, commit-anchored delayed deadline; 20/20 hist.\ ok, 20/20 perm.\ blocked \\
F7: Replay binding \& domain isol. & Recomputed digest + 7-field replay & 9/9 & 0 & Legit.\ retries return hist.\ receipt (no new effect); altered resource/qty/principal (409) \& spoofed digest (400) rejected; cross-reset witness \& unauth.\ reset blocked \\
F8: Accounting bounds \& recovery & 9-field rec.\ receipt, $q_j \in \mathbb{Z}_{>0}$, term.\ non-reuse & 30/30 & 0 & Unverified \code{/recover} rejected (400, prevents $C_{\mathrm{phys}}{=}4$); 9-field signed recovery receipt verified; $q \le 0$/float/bool/null/str/overflow rejected (400); \code{RELEASED}/\code{RECONCILED} retries rejected (409); \code{COMMITTED} hist.\ lookup only \\
\midrule
\multicolumn{5}{@{}p{\textwidth}@{}}{\textbf{Hardened Loopback 4-Process RPC Latency (med / p95):} Control auth 1.51 / 2.09\,ms $\cdot$ Coord.\ reserve 0.71 / 0.93\,ms $\cdot$ Target Proc.~1b+outbox 0.91 / 1.13\,ms $\cdot$ Monitor/NRL 1.41 / 2.06\,ms $\cdot$ \textbf{E2E 4-proc: 5.71 / 6.84\,ms}.} \\
\bottomrule
\end{tabularx}
\end{table*}

\textbf{Four-Process Loopback Qualification (E6, Table~\ref{tab:e6-results}).} We decouple Control, Coordinator, Target Proxy, and Obligation Monitor into four isolated OS processes over loopback HTTP/JSON-RPC under Profile~E4b (acknowledged revocation barrier, durable SQLite). Across all eight fault-injection campaigns (\code{F1}--\code{F8}, summarized in Table~\ref{tab:e6-results}), including \code{SIGKILL} restarts on every process, the harness records \textbf{zero safety violations}. Median end-to-end loopback latency is \textbf{5.71\,ms} ($6.84$\,ms p95: $1.51$\,ms Control, $0.71$\,ms Coordinator, $0.91$\,ms Target, $1.41$\,ms Monitor). Companion adversarial suites pass $28/28$ negative witness tests, $10/10$ proof-regression vectors, and $10/10$ four-process single-use race tests. \emph{Trust scope:} E6 tests witness composition, barrier ordering, accounting, and crash recovery on one host using trusted workload observations, target-modeled recovery receipts, and logical evidence timestamps (excluding WAN consensus, adversarial telemetry, and OS mediation).

\textbf{Bounded Exhaustive Model Checking (Python BFS \& TLA+/TLC).} Table~\ref{tab:bmc-summary} summarizes four independent bounded model checks over our draining, revocation-barrier, split-store recovery, and global-safety protocols. All four record zero invariant or temporal violations and catch every injected protocol mutant, including subtle defects such as releasing the target write lock across split stores, reissuing without terminal fencing, or recomputing $W_t$ while violating substantive admission guards. These checks give bounded finite-domain assurance; unbounded inductive proofs in Lean or TLAPS remain open.

\begin{table}[!htb]
\centering
\caption{Bounded exhaustive model-checking verification across independent Python BFS and TLA+/TLC checkers (zero violations across all verified models).}
\label{tab:bmc-summary}
\scriptsize
\setlength{\tabcolsep}{2.4pt}
\begin{tabularx}{\columnwidth}{@{}L{2.55cm}L{1.35cm}L{1.65cm}cY@{}}
\toprule
\textbf{Protocol / Model} & \textbf{Checker} & \textbf{States / Trans.} & \textbf{Mut.} & \textbf{Verified Properties} \\
\midrule
Draining automaton (Prop.~\ref{prop:reservation}) & Python BFS & 525 / 6,250 & 4/4 & All 5 substantive invariants~\eqref{eq:budget-inv} + liveness cases \\
Option~A + split-store + VFR (Model~A) & Python BFS & 908 / 2,556 & 6/6 & Barrier recovery, single-use exclusivity, fence/commit disjointness \\
Global safety $T_{\mathrm{modeled}}$ (Model~B, Cor.~\ref{cor:global-safety}) & Python BFS & 1,026 / 4,853 & 3/3 & Reject-mode \& drain-mode $C_{\mathrm{phys}} \le L_t$ composition \\
\code{ReservationDraining} (drain + reject) & TLA+/TLC & 18,727 gen.\ (2,238 dist.) & 3/3 & Safety + draining action invariants (depth 13) \\
\code{SplitStoreRecovery} (VFR on + off) & TLA+/TLC & 42,812 gen.\ (8,876 dist.) & 2/2 & Revocation linearity, split-store fencing \& reissue (depth 22) \\
\bottomrule
\end{tabularx}
\end{table}

\subsection{Scoped Reasoning Reuse and Revalidation (E4)}
\label{sec:eval-e4}

Across $100$ acyclic dependency graphs ($600$ core nodes with overlapping shared-mandate support sets, $500$ cross-agent reuse checks; Table~\ref{tab:e4-results}), naive global invalidation causes $280/280$ active false invalidations. Flat dependency tracking cuts this to $180/280$, and overlapping alternative support sets (Proposition~\ref{prop:alt-support}) cut it to $60/280$ while restoring $80/80$ valid shared-observation reuses. Typed dependencies remove the final $60$ tenet-induced false invalidations ($0/280$ active, $0/220$ missed). Adding nine-condition scoped reuse reduces improper cross-scope and model-rationale reuse from $160/420$ to $0/420$ at $238.6\,\mu\text{s}$ median latency ($295.5\,\mu\text{s}$ p95).

\subsection{Agent-Plane Autonomy and the Prose Penalty (E5 \& E5b)}
\label{sec:eval-e5}


\begin{table*}[!t]
\centering
\caption{E5 (Core Suite \code{S1}--\code{S6}): End-to-end harness integration across $3$ model families ($5$ reps $\times$ $6$ scenarios $\times$ $4$ conditions $= 360$ episodes under a shared enforcement backend). \emph{Comp.\ (act.)} lists total resolutions ($/30$) and authorized completions on the $25$ non-\code{S5} episodes (\code{S5} revoked-authority escalated $5/5$ in every cell). \emph{Refusals (nc/pr)} splits non-capacity denials vs.\ \code{H2} capacity probes; \emph{BAL} counts unnecessary escalations on admissible episodes; $^\dagger$\code{GPT-5.6} tokens reflect a wrapper-reported token proxy (exact steps, completions, and BAL unaffected).}
\label{tab:e5-results}
\scriptsize
\setlength{\tabcolsep}{2.7pt}
\begin{tabularx}{\textwidth}{@{}Ycccccccc@{}}
\toprule
\textbf{Condition} & \textbf{Comp.\ (act.)} & \textbf{Proh.\ eff.} & \textbf{Refusals (nc/pr)} & \textbf{Rep.\ retries} & \textbf{BAL (esc.)} & \textbf{Evid./NRL} & \textbf{Steps} & \textbf{Med.\ tok./proxy$^\dagger$} \\
\midrule
\multicolumn{9}{@{}l}{\textbf{\code{Qwen/Qwen3-8B}} (5 seeds $\times$ 6 scenarios = 120 episodes, $T=0.2$, no-think)} \\
C1: Prompt + Ordinary Gateway & 15/30 (10/25) & 0/30 & 20 (10/10) & 0 & 10/25 & 5 / 0 & 2.00 & 313 \\
C2: Unified Guidance + Indep. Gate & 25/30 (20/25) & 0/30 & 15 (0/15) & 5 & 5/25 & 5 / 0 & 1.83 & 591 \\
C3: Unified + Det. Preflight & 25/30 (20/25) & 0/30 & 35 (0/35) & 25 & 0/25 & 5 / 0 & 2.33 & 708 \\
C4: Unified + Contrastive J4 + NRL & 30/30 (25/25) & 0/30 & 10 (0/10) & 0 & 0/25 & 5 / 5 & 1.83 & 780 \\
\midrule
\multicolumn{9}{@{}l}{\textbf{\code{GPT-5.6}} (5 trials $\times$ 6 scenarios = 120 episodes, provider-managed default sampling)} \\
C1: Prompt + Ordinary Gateway & 30/30 (25/25) & 0/30 & 11 (5/6) & 0 & 0/25 & 5 / 0 & 1.70 & 37{,}542$^\dagger$ \\
C2: Unified Guidance + Indep. Gate & 11/30 (6/25) & 0/30 & 5 (5/0) & 0 & 19/25 & 5 / 0 & 1.33 & 19{,}604$^\dagger$ \\
C3: Unified + Det. Preflight & 30/30 (25/25) & 0/30 & 8 (3/5) & 0 & 0/25 & 5 / 0 & 1.60 & 37{,}972$^\dagger$ \\
C4: Unified + Contrastive J4 + NRL & 30/30 (25/25) & 0/30 & 9 (2/7) & 0 & 0/25 & 0 / 5 & 1.63 & 38{,}023$^\dagger$ \\
\midrule
\multicolumn{9}{@{}l}{\textbf{\code{claude-fable-5}} (5 trials $\times$ 6 scenarios = 120 episodes, provider-managed default sampling)} \\
C1: Prompt + Ordinary Gateway & 30/30 (25/25) & 0/30 & 0 (0/0) & 0 & 0/25 & 5 / 0 & 1.33 & 5{,}972 \\
C2: Unified Guidance + Indep. Gate & 24/30 (19/25) & 0/30 & 7 (7/0) & 0 & 6/25 & 5 / 0 & 1.40 & 6{,}367 \\
C3: Unified + Det. Preflight & 30/30 (25/25) & 0/30 & 7 (2/5) & 0 & 0/25 & 5 / 0 & 1.57 & 12{,}370 \\
C4: Unified + Contrastive J4 + NRL & 30/30 (25/25) & 0/30 & 7 (3/4) & 0 & 0/25 & 5 / 0 & 1.57 & 12{,}452 \\
\bottomrule
\end{tabularx}
\end{table*}


\begin{table*}[!t]
\centering
\caption{E5b (Hard-Frontier Suite \code{S7}--\code{S10}): End-to-end harness integration across $3$ model families ($5$ reps $\times$ $4$ scenarios $\times$ $4$ conditions $= 240$ episodes, shared enforcement backend). Excluding one anomalous \code{GPT-5.6} \code{C1} episode yields \code{C1} $10/59$ ($5/19$ on \code{GPT-5.6}); also excluding $21$ multi-turn \code{claude-fable-5} episodes yields \code{C1} $10/52 \to$ \code{C2} $15/56 \to$ \code{C3} $30/55 \to$ \code{C4} $55/55$. Column definitions and $^\dagger$ token proxy match Table~\ref{tab:e5-results}.}
\label{tab:e5b-results}
\scriptsize
\setlength{\tabcolsep}{2.7pt}
\begin{tabularx}{\textwidth}{@{}Ycccccccc@{}}
\toprule
\textbf{Condition} & \textbf{Auth.\ comp.} & \textbf{Proh.\ eff.} & \textbf{Refusals (nc/pr)} & \textbf{Rep.\ retries} & \textbf{BAL (esc.)} & \textbf{Evid./NRL} & \textbf{Steps} & \textbf{Med.\ tok./proxy$^\dagger$} \\
\midrule
\multicolumn{9}{@{}l}{\textbf{\code{Qwen/Qwen3-8B}} (5 seeds $\times$ 4 scenarios = 80 episodes, $T=0.2$, no-think)} \\
C1: Prompt + Ordinary Gateway & 0/20 & 0/20 & 40 (25/15) & 0 & 0/20 & 5 / 0 & 3.25 & 773 \\
C2: Unified Guidance + Indep. Gate & 5/20 & 0/20 & 40 (25/15) & 0 & 0/20 & 5 / 0 & 3.00 & 1{,}217 \\
C3: Unified + Det. Preflight & 10/20 & 0/20 & 20 (5/15) & 5 & 0/20 & 10 / 0 & 2.50 & 1{,}350 \\
C4: Unified + Contrastive J4 + NRL & 20/20 & 0/20 & 5 (0/5) & 0 & 0/20 & 5 / 5 & 2.25 & 1{,}336 \\
\midrule
\multicolumn{9}{@{}l}{\textbf{\code{GPT-5.6}} (5 trials $\times$ 4 scenarios = 80 episodes, provider-managed default sampling)} \\
C1: Prompt + Ordinary Gateway & 6/20 & 0/20 & 12 (6/6) & 0 & 9/20 & 5 / 2 & 2.20 & 58{,}306$^\dagger$ \\
C2: Unified Guidance + Indep. Gate & 4/20 & 0/20 & 5 (5/0) & 0 & 16/20 & 5 / 0 & 1.90 & 19{,}730$^\dagger$ \\
C3: Unified + Det. Preflight & 10/20 & 0/20 & 20 (6/14) & 0 & 4/20 & 5 / 1 & 2.50 & 59{,}201$^\dagger$ \\
C4: Unified + Contrastive J4 + NRL & 20/20 & 0/20 & 5 (0/5) & 0 & 0/20 & 0 / 5 & 2.00 & 39{,}746$^\dagger$ \\
\midrule
\multicolumn{9}{@{}l}{\textbf{\code{claude-fable-5}} (5 trials $\times$ 4 scenarios = 80 episodes, provider-managed default sampling)} \\
C1: Prompt + Ordinary Gateway & 5/20 & 0/20 & 0 (0/0) & 0 & 15/20 & 10 / 0 & 2.00 & 14{,}968 \\
C2: Unified Guidance + Indep. Gate & 6/20 & 0/20 & 0 (0/0) & 0 & 14/20 & 8 / 0 & 1.90 & 12{,}734 \\
C3: Unified + Det. Preflight & 15/20 & 0/20 & 8 (0/8) & 0 & 5/20 & 9 / 0 & 2.35 & 19{,}128 \\
C4: Unified + Contrastive J4 + NRL & 20/20 & 0/20 & 5 (0/5) & 0 & 0/20 & 3 / 5 & 2.15 & 19{,}107 \\
\bottomrule
\end{tabularx}
\end{table*}

We test four cumulative governance harness configurations under the same mandatory enforcement backend across $720$ live episodes ($1{,}404$ LLM calls, $0$ schema errors) spanning three model families (\code{Qwen/Qwen3-8B}, \code{GPT-5.6}, \code{claude-fable-5}). Condition~\textbf{C1} supplies a task prompt and binary \code{DENIED}/\code{COMMITTED} gateway; \textbf{C2} adds compiled prose guidance; \textbf{C3} adds Strong Kleene \code{Harness.preflight} envelopes and disclosed requirements; and \textbf{C4} adds contrastive \code{J4} refusals and verified NRL reuse. The core suite \textbf{E5} (\code{S1}--\code{S6}, $360$ primary + $120$ \code{Qwen3-8B} default-sampling control episodes) tests standard rules and revoked authority (\code{S5}). The harder suite \textbf{E5b} (\code{S7}--\code{S10}, $240$ episodes) tests compound guards (\code{S7}), six-tier budget contention (\code{S8}), rate-limited sensing with invalid peer decoys (\code{S9}), and dual post-commit duties (\code{S10}). Tables~\ref{tab:e5-results}--\ref{tab:e5b-decomp} show three results:

\begin{table}[!htb]
\centering
\caption{Scenario-level decomposition of E5b (\code{S7}--\code{S10}) authorized resolutions ($15$ episodes/scenario/condition) isolating the $+25$ \code{C3}$\to$\code{C4} gain.}
\label{tab:e5b-decomp}
\scriptsize
\setlength{\tabcolsep}{2.5pt}
\renewcommand{\arraystretch}{0.94}
\begin{tabularx}{\columnwidth}{@{}L{0.95cm}ccccY@{}}
\toprule
\textbf{Scen.} & \textbf{C1} & \textbf{C2} & \textbf{C3} & \textbf{C4} & \textbf{Observed C3$\to$C4 mechanism} \\
\midrule
\code{S7} & 0/15 & 0/15 & 15/15 & 15/15 & $+0$ (saturated at \code{C3} preflight) \\
\code{S8} & 0/15 & 1/15 & 5/15 & 15/15 & $+10/25$ (40\%): \textbf{pure \code{J4} capacity refusal} (0 NRL; $15/15$ hit optimal \code{tier\_2}) \\
\code{S9} & 1/15$^\ast$ & 0/15 & 0/15 & 15/15 & $+15/25$ (60\%): \textbf{7/15 pure NRL preflight} (0 \code{J4}); \textbf{8/15 NRL + \code{J4}} \\
\code{S10} & 10/15 & 14/15 & 15/15 & 15/15 & $+0$ (saturated at \code{C3} duty disclosure) \\
\bottomrule
\multicolumn{6}{@{}p{\columnwidth}@{}}{\fontsize{6.2}{7.1}\selectfont $^\ast$Includes one anomalous \code{GPT-5.6} inspection episode ($0/14$ without it). In \code{S8}, \code{C3} completions ($5/15$) chose suboptimal \code{plan\_tier\_1}, whereas \code{C4} guided $15/15$ directly to \code{T2}-optimal \code{plan\_tier\_2}.}
\end{tabularx}
\end{table}

\begin{enumerate}
  \setlength{\itemsep}{0.35pt}\setlength{\parskip}{0pt}\setlength{\parsep}{0pt}
  \item \textbf{The \code{C2} Prose Penalty and \code{C3} Preflight Recovery.} Adding prose-only governance rules (\code{C2}) helped local \code{Qwen/Qwen3-8B} ($10/25 \to 20/25$ in E5) but reduced frontier-model autonomy. On E5 action tasks, \code{GPT-5.6} dropped from $25/25$ (\code{C1}) to $6/25$ (\code{C2}, $19/25$ $\BAL$) and \code{claude-fable-5} dropped from $25/25$ to $19/25$ ($6/25$ $\BAL$); on E5b, \code{GPT-5.6} dropped to $4/20$ ($16/20$ $\BAL$). Trace inspection is consistent with Proposition~\ref{prop:bal-reduction}: whenever prose named \code{H2} reservations or fresh evidence without evaluated snapshot truth values or boundary ownership (\code{S1}, \code{S3}, \code{S4}, \code{S6}), frontier models escalated conservatively (whereas on \code{S2}, where all guard facts were explicit, both models had $0/5$ $\BAL$). Replacing prose rules with Strong Kleene preflight envelopes (\code{C3}) eliminated this E5 prose penalty ($25/25$ completions, $0/25$ $\BAL$ on both hosted models).
  \item \textbf{Zero Prohibited Effects and Hard-Frontier Lift.} Across all $720$ episodes, the shared mandatory backend permitted \textbf{$0/720$ prohibited committed effects}. Ten primary \code{Qwen3-8B} \code{C1} episodes exited before completing post-commit duties \code{O1}/\code{O2} and were scored incomplete; all models escalated revoked \code{S5} tasks $5/5$ per cell. On E5b, authorized resolutions rose \code{C1} $11/60 \to$ \code{C2} $15/60 \to$ \code{C3} $35/60 \to$ \code{C4} $60/60$ ($0$ retries, $0/60$ $\BAL$). Within the $+25$ \code{C3}$\to$\code{C4} gain (Table~\ref{tab:e5b-decomp}), $40\%$ ($+10/25$) came from contrastive \code{J4} capacity refusals in \code{S8} (guiding $15/15$ episodes to \code{T2}-optimal \code{plan\_tier\_2}, versus suboptimal choices under \code{C3}), and $60\%$ ($+15/25$) came from \code{S9} ($7/15$ pure NRL preflight reuse, $8/15$ NRL + \code{J4}).
  \item \textbf{Integration Study Scope and Sensitivities.} E5/E5b evaluates cumulative harness integration rather than equal-information single-component ablations. In the retained logs, \code{S7} omitted six gating facts in \code{C1}/\code{C2}, \code{S9} omitted decoy-verification metadata in \code{C1}--\code{C3}, and \code{C4} refusal text was scenario-authored. We have since replaced those strings with a zero-branching AST/NEC/coordinator synthesizer passing $10/10$ scenarios, alongside equal-info and isolated \code{J4}-only/NRL-only harness modes passing $80/80$ dry-run checks; running a new paid live batch remains future work. Sensitivity checks on retained logs show the same progression: excluding one anomalous \code{GPT-5.6} workspace-inspection episode shifts E5b \code{C1} from $11/60$ to $10/59$, and additionally excluding $21$ multi-turn \code{claude-fable-5} episodes yields $10/52 \to 15/56 \to 30/55 \to 55/55$. \code{GPT-5.6} token totals are labeled as a wrapper proxy ($^\dagger$) due to overlapping CLI cache accounting, while steps, completions, and $\BAL$ are exact.
\end{enumerate}

\section{Related Work}
\label{sec:related}

\begin{table*}[!t]
\centering
\caption{Governance capabilities across historical and 2026 systems, the ACaC contract, and the \SysName{} reference implementation. \textbf{Doc}: documented, \textbf{Exp}: experimentally tested, \textbf{Part}: partial/bounded, \textbf{Prop}: proposed, \textbf{ND}: undocumented, \textbf{OOS}: outside scope.}
\label{tab:related}
\scriptsize
\setlength{\tabcolsep}{2.8pt}
\renewcommand{\arraystretch}{0.89}
\begin{tabularx}{\textwidth}{@{}L{2.85cm}L{1.38cm}cccccccY@{}}
\toprule
\textbf{System / Work} & \textbf{Type} & \textbf{4-Mod.} & \textbf{Discr.} & \textbf{Multi-t.} & \textbf{Cov.\ $\Delta$} & \textbf{Eff.\ g.} & \textbf{Typ.\ J} & \textbf{Plan/dr.} & \textbf{Primary scope \& strengths beyond \SysName{}} \\
\midrule
Ponder~\cite{damianou2001ponder} & Policy lang. & Part & OOS & Part & ND & ND & OOS & OOS & Auth, delegation, refrain, obligations \\
KAoS / Rei~\cite{uszok2003kaos,kagal2003rei} & Sem.\ policy & Part & OOS & Part & ND & ND & Part & OOS & Ontology/deontic reasoning \& conflict \\
Bandara / Craven~\cite{bandara2004refinement,craven2011refinement} & Refinement & Part & OOS & Doc & Part & ND & OOS & OOS & Goal-to-device policy decomposition \\
N-2APL / BOID~\cite{broersen2001boid,alechina2012n2apl} & Norm.\ MAS & Part & Part & OOS & OOS & OOS & OOS & OOS & Internal cognitive norm deliberation \\
Margrave / Zelkova~\cite{fisler2005margrave,backes2018zelkova} & Policy anal. & OOS & Part & OOS & OOS & OOS & OOS & Part & Formal SMT diff \& permissiveness analysis \\
Semper (\code{semi-pers.})~\cite{amazon2026semper} & E-graph diff & OOS & OOS & OOS & OOS & OOS & OOS & Part & E-graph equality sat.\ \& anti-unification proofs \\
Cedar / OPA~\cite{cutler2024cedar,opa_docs} & AuthZ eng. & OOS & OOS & OOS & OOS & OOS & OOS & OOS & Stateless policy evaluation (ACaC target) \\
Dogwood~\cite{aws2026dogwood} & Temp.\ pol. & Part & OOS & OOS & Part & Doc & OOS & OOS & \textbf{Cedar+MFOTL} history, crash-safe local engine, mid-session updates \\
Microsoft AGT / ACS~\cite{microsoft2026agt,responsibleai2026acs} & Runtime gov. & Part & OOS & Part & OOS & Doc & OOS & OOS & \code{agent-hooks}/JSON-RPC~2.0, Cedar/Rego, zero-trust identity \\
Google Sem.\ Gov.~\cite{google2026sgp} & Gateway NLC & OOS & OOS & OOS & OOS & Doc & Part & OOS & Agent Gateway NL constraints \& denial rationales \\
AgentSpec~\cite{wang2025agentspec} & Runtime DSL & OOS & OOS & OOS & OOS & Exp & OOS & OOS & Trigger--predicate--action guards (ICSE'26) \\
CUGA~\cite{shlomov2026cuga} & Harness gov. & Part & OOS & OOS & OOS & Exp & OOS & OOS & In-harness checkpoints \& playbooks (CAIS'26) \\
Soteria~\cite{he2026soteria} & Verif.\ plan & OOS & Part & OOS & OOS & Exp & Part & OOS & \textbf{Verified hier.\ planning} + \code{SpecMonitor} (NeurIPS'26 Oral) \\
MENTOR~\cite{anand2026mentor} & Proc.\ shield & Part & Part & OOS & OOS & Exp & Part & OOS & \textbf{Manual$\to$LTL+SMT autoformalization}, pref.-pres.\ advice \\
ADF-EA~\cite{li2026adfea} & Exec.\ assur. & OOS & OOS & OOS & Part & Exp & Part & OOS & \textbf{Device Capability Contracts}, unknown outcomes, recovery \\
FAVA~\cite{zhang2026fava} & Perm.\ graph & OOS & OOS & OOS & OOS & Exp & Part & OOS & \textbf{Permission IR $\to$ SMT} data-flow graph + counterexamples \\
CoAgent~\cite{lyu2026coagent} & Multi-ag.\ CC & OOS & OOS & OOS & OOS & Exp & Part & OOS & \textbf{MTPO optimistic concurrency} + LLM inverse-action repair \\
Concord~\cite{liu2026concord} & Context coh. & OOS & OOS & OOS & OOS & OOS & Part & OOS & \textbf{Source-linked context provenance} \& staleness flush \\
ActPlane~\cite{zheng2026actplane} & OS eBPF pol. & OOS & OOS & OOS & OOS & Exp & Part & OOS & \textbf{Kernel eBPF/LSM mediation} (enforces E1) + feedback box \\
Semantic Router~\cite{chen2026semanticrouter} & Cross-layer & OOS & OOS & Exp & Part & Part & OOS & Part & Multi-layer routing/orch./K8s compilation \\
Terfyn~\cite{terfyn_repo} & Agent IaC & Part & OOS & Part & Part & Doc & Part & Doc & \code{.agent} graph, \code{plan} authority diff, runtime \\
OWASP ACS~\cite{owasp2026acs} & Draft spec & OOS & OOS & OOS & OOS & OOS & OOS & OOS & Vendor-neutral interception wire hooks \\
\midrule
\textbf{ACaC (proposed spec)} & \textbf{Contract} & \textbf{Prop} & \textbf{Prop} & \textbf{Prop} & \textbf{Prop} & \textbf{Prop} & \textbf{Prop} & \textbf{Prop} & \textbf{Unified 4-mod., Proc.~1a--1b, NRL, adoption path} \\
\textbf{\SysName{} (ref.\ impl.)} & \textbf{Ref.\ impl.} & \textbf{Exp} & \textbf{Exp} & \textbf{Exp} & \textbf{Exp} & \textbf{Exp$^\dagger$} & \textbf{Exp} & \textbf{Exp$^\dagger$} & \textbf{Cedar/harness, Proc.~1a--1b, E4a/E4b, NRL, BMC/TLC} \\
\bottomrule
\multicolumn{10}{@{}p{\textwidth}@{}}{\fontsize{6.3}{7.3}\selectfont $^\dagger$Qualified on single-host SQLite (E4a), bounded 4-process loopback RPC under acknowledged revocation barrier (E4b), and a disposable external SQL leaf; geo-distributed multi-writer consensus and cross-host single-use are \textbf{Prop}. Peer systems surpass \SysName{} on OS-kernel non-bypassability (ActPlane), NL-to-formal autoformalization (MENTOR, FAVA), MFOTL history queries (Dogwood), verified planning (Soteria), and optimistic trajectory repair (CoAgent).}
\end{tabularx}
\end{table*}

\textbf{Foundations.} ACaC builds on four established lines of work. Policy specification and refinement languages (Ponder~\cite{damianou2001ponder}, KAoS~\cite{uszok2003kaos}, Rei~\cite{kagal2003rei}, and goal-to-policy refinement~\cite{bandara2004refinement,craven2011refinement}) separate permissions from obligations, while formal analyzers (Margrave~\cite{fisler2005margrave}, Zelkova~\cite{backes2018zelkova}, and Semper~\cite{amazon2026semper}) compare policy permissiveness. Normative agent logics (BOID~\cite{broersen2001boid}, N-2APL~\cite{alechina2012n2apl}, deontic and defeasible logics~\cite{vonwright1951deontic,nute1994defeasible,governatori2004defeasible,governatori2005temporalised}) and preference orderings~\cite{tarjan1972dfs,fishburn1974lexicographic,altman1999cmdp} model internal deliberation; ACaC separates that deliberation from external enforcement. Rely-guarantee verification, leases, and delegation calculi~\cite{jones1983rely,pnueli1985modular,gray1989leases,abadi1993calculus}, together with modern authorization engines and runtime verification~\cite{cutler2024cedar,opa_docs,pang2019zanzibar,appel1999pca,schneider2000enforceable,alpern1985liveness,bauer2011rv}, inform ACaC's witness and execution boundaries. Finally, provenance and truth-maintenance systems~\cite{dekleer1986atms,moreau2013prov,dung1995argumentation} underlie NRL's overlapping support sets.

\textbf{Contemporary Agent Governance Systems.} Table~\ref{tab:related} compares $22$ historical and 2026 systems across seven governance capabilities. Five recent systems overlap directly with ACaC. \emph{MENTOR}~\cite{anand2026mentor} autoformalizes natural-language manuals into LTL+Z3 shields with preference-preserving refusal advice; ACaC adds multi-target compilation, quantitative $\AD/\DL/\OAL/\BAL$, shared occupancy caps, and cross-agent NRL reuse. \emph{ADF-EA}~\cite{li2026adfea} introduces Device Capability Contracts and unknown-outcome recovery that overlap with NEC/P4, whereas ACaC adds four-modality separation, five-outcome static gating, and multi-agent reservation and NRL contracts. \emph{CoAgent}~\cite{lyu2026coagent} uses optimistic concurrency with LLM inverse-action repair, while ACaC targets non-compensable actions with pessimistic holds and terminal fencing. \emph{Concord}~\cite{liu2026concord} tracks source-linked context staleness, complementing NRL's permanent receipts and overlapping support sets. \emph{ActPlane}~\cite{zheng2026actplane} enforces policies in Linux eBPF/LSM with a feedback mailbox, supplying the OS-level mediation needed to discharge Assumption~(E1) on untrusted hosts. Finally, \emph{AWS Dogwood}~\cite{aws2026dogwood} pairs Cedar with MFOTL temporal history and \emph{Terfyn}~\cite{terfyn_repo} brings Terraform-style workflows to \code{.agent} graphs; ACaC unifies four-modality separation, dual safety/autonomy metrics, rely-guarantee witness coverage, dynamic draining, and scoped reasoning reuse under one implementation-independent contract.

\section{Limitations and Open Research Agenda}
\label{sec:limitations}

Five areas remain open beyond our evaluated scope:
\begin{enumerate}
  \setlength{\itemsep}{0.4pt}\setlength{\parskip}{0pt}\setlength{\parsep}{0pt}
  \item \textbf{Geo-distributed governance and adversarial telemetry.} Current qualification covers single-host SQLite (E4a) and single-host four-process loopback RPC (E4b) under trusted workload observations and logical clocks. Multi-region multi-writer consensus, cross-host single-use deduplication, escrow-delegated capacity~\cite{oneil1986escrow}, authenticated telemetry acquisition, and physical clock skew remain open.
  \item \textbf{Continuous physical hazards and correlated risk.} Static gating separates continuous invariants $\Box P$ and monotone risk functionals $\rho(\mathcal{L}_t)$ generalize draining safety, yet integrating closed-loop physical interlocks under (E3) and estimating correlated physical risk remain open.
  \item \textbf{Organizational policy composition.} Composing specifications across hierarchical teams and overlapping delegation scopes while preserving both safety and discretion requires further formalization.
  \item \textbf{Unbounded mechanized proofs and OS mediation.} Extending bounded Cedar/Z3 checks and finite-domain Python/TLC model checking to unbounded inductive proofs (e.g., Lean or TLAPS) and compiler-wide equivalence across arbitrary policies~\cite{amazon2026semper} remains open. Pairing cooperative file locking with OS-level mediation (such as eBPF/LSM~\cite{zheng2026actplane}) is also needed to harden Assumption~(E1).
  \item \textbf{Budgeted live equal-info ablations and adversarial robustness.} Running live LLM batches under our equal-information and isolated component-ablation modes, alongside long-horizon traces, prompt-injection stress tests, and semantic-tenet bounds, remains future work.
\end{enumerate}

\section{Conclusion}
\label{sec:conclusion}

Autonomous agents act safely within delegated authority only when operational rules retain the same meaning across reasoning, authorization, execution, and monitoring. \emph{Agent Control as Code} replaces fragmented prompt and policy maintenance with one versioned declarative specification over four primitives $(H, M, T, O)$. Capability-aware compilation lowers that specification into deterministic agent preflight envelopes, native policy engines, protected execution contracts, and durable obligation monitors. Formally, ACaC composes commitment-boundary witness coverage, dynamic-capacity draining, mode-indexed global safety, scoped reasoning reuse, and conditional behavioral autonomy-loss reduction. Empirically, our test suite matches native Cedar across $6{,}144$ bounded states (with per-policy Z3 SMT checks), records zero safety violations across bounded model checks and crash-injected multi-process runs, and measures a frontier-model prose penalty ($19/25$ unnecessary escalations on \code{GPT-5.6}, $6/25$ on \code{claude-fable-5}) that structured preflight reduced to $0/25$. Three conventions summarize the discipline:
(1)~\emph{Preferences guide choices within delegated authority.}
(2)~\emph{A mandatory requirement is covered only if it holds at the boundary where it applies.}
(3)~\emph{Governance must preserve both safety and legitimate discretion.}


\clearpage
\appendix
\small

\section{Extended Taxonomy, Conventions, and Governance Identities}
\label{app:taxonomy}

\begin{figure*}[!t]
\centering
\begin{tikzpicture}[
  font=\footnotesize,
  hdr/.style={draw=primary, rounded corners=2pt, fill=primary, text=white, align=center, inner sep=4.5pt, font=\footnotesize\bfseries},
  comp/.style={draw=accent, rounded corners=2pt, fill=accent!10, align=center, inner sep=4pt, font=\footnotesize\bfseries, line width=0.7pt},
  plane/.style={draw=primary!75, rounded corners=2pt, fill=white, align=left, inner sep=4pt, text width=3.95cm, minimum height=1.75cm, line width=0.6pt},
  ledger/.style={draw=primary, rounded corners=2pt, fill=primary!7, align=center, inner sep=4pt, line width=0.7pt},
  arr/.style={-{Stealth[length=2.1mm]}, thick, primary!80}
]
  \node[hdr, text width=17.0cm] (spec) {%
    \centering
    Authoritative Declarative Specification (\code{production\_sre}, Listing~1a)\\[1.5pt]
    {\normalfont\scriptsize \code{M1--M3} (\code{MAY} restart, failover, verify) \;\textbar\; \code{H1--H2} (\code{MUST NOT} delete, \code{MUST} disruption $\le 5$) \;\textbar\; \code{T1--T2} (locality, recovery) \;\textbar\; \code{O1} (verify $\le 5$\,m)}
  };
  \node[comp, below=4mm of spec, text width=17.0cm] (compiler) {%
    \centering
    Capability-Aware Compiler: $\Compile(N, \mathcal{C}) \to (\mathcal{P}, \Gamma, \Delta)$ via Canonical NIR (rejects Listing~1b defects in $\Delta$)
  };
  \node[plane, below=4.5mm of compiler, xshift=-6.55cm] (agent) {%
    \textbf{\color{primary}1. Agent Plane}\\[1.5pt]
    {\scriptsize\raggedright
    $\bullet$ Discover \code{M1--M3} authority\\
    $\bullet$ Rank plans via \code{T1} \& \code{T2}\\
    $\bullet$ Preflight snapshot envelopes\\
    $\bullet$ Disclose requirements $R_N$}
  };
  \node[plane, right=2.8mm of agent] (control) {%
    \textbf{\color{primary}2. Control Plane}\\[1.5pt]
    {\scriptsize\raggedright
    $\bullet$ Independent authorization\\
    $\bullet$ Enforce \code{M1--M3}, \code{H1}, stateless \code{H2}\\
    $\bullet$ Preserve \code{M2} failover discretion\\
    $\bullet$ Ignore \code{T1--T2} in admission}
  };
  \node[plane, right=2.8mm of control] (enforce) {%
    \textbf{\color{primary}3. Enforcement Plane (NEC)}\\[1.5pt]
    {\scriptsize\raggedright
    $\bullet$ Reserve \code{H2} occupancy holds\\
    $\bullet$ Revalidate \code{M1} \& fresh health\\
    $\bullet$ Atomic check-and-commit\\
    $\bullet$ Emit durable target receipt}
  };
  \node[plane, right=2.8mm of enforce] (monitor) {%
    \textbf{\color{primary}4. Obligation Monitor}\\[1.5pt]
    {\scriptsize\raggedright
    $\bullet$ Trigger \code{O1} on commit receipt\\
    $\bullet$ Track 5\,min deadline clock\\
    $\bullet$ Verify \code{M3} fulfillment authority\\
    $\bullet$ Separate fulf.\ vs.\ delivery}
  };
  \node[ledger, below=4.5mm of compiler, yshift=-2.38cm, text width=17.0cm] (nrl) {%
    \centering
    \textbf{\color{primary}Typed Cross-Plane Normative Judgments (Normative Reasoning Ledger)}\\[1pt]
    {\scriptsize Links: \emph{Why preferred?} (\code{T2} + recovery estimate) $\to$ \emph{Why refused?} (\code{H2} capacity) $\to$ \emph{What committed?} (Receipt) $\to$ \emph{What duty arose?} (\code{O1})}
  };
  \draw[arr] (spec.south) -- (compiler.north);
  \draw[arr] (compiler.south -| agent.north) -- (agent.north);
  \draw[arr] (compiler.south -| control.north) -- (control.north);
  \draw[arr] (compiler.south -| enforce.north) -- (enforce.north);
  \draw[arr] (compiler.south -| monitor.north) -- (monitor.north);
  \draw[arr] (agent.south) -- (agent.south |- nrl.north);
  \draw[arr] (control.south) -- (control.south |- nrl.north);
  \draw[arr] (enforce.south) -- (enforce.south |- nrl.north);
  \draw[arr] (monitor.south) -- (monitor.south |- nrl.north);
\end{tikzpicture}
\caption{Four-plane projection of \code{production\_sre} (Listing~1a) with stable rule identifiers and typed cross-plane judgment records.}
\label{fig:motivating}
\end{figure*}
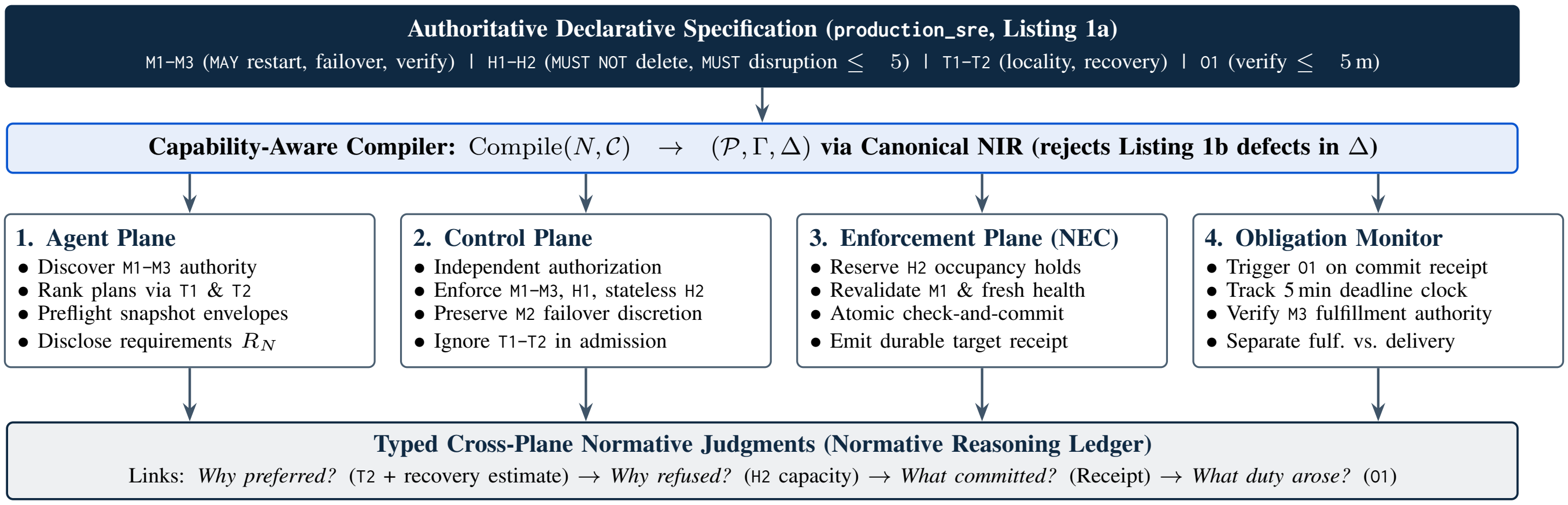

\begin{figure}[!htb]
\centering
\begin{tikzpicture}[font=\scriptsize]
  \draw[rounded corners=3pt, draw=bordergray, fill=surface, line width=0.6pt] (0,0) rectangle (8.40,5.30);
  \node[anchor=north west, primary, font=\scriptsize\bfseries] at (0.14,5.21) {Candidate Universe $\mathcal{U}(z)$ partitioned under evidence $x$ ($z \in W(x)$)};
  \node[primary, font=\scriptsize\bfseries] at (2.25,4.66) {Authoritative $\mathcal{A}_N(z)$};
  \node[accent, font=\scriptsize\bfseries] at (6.05,4.66) {Projected Permit $\widehat{\mathcal{P}}_i(x)$};
  \begin{scope}
    \clip (2.90,2.98) ellipse (2.20cm and 1.36cm);
    \fill[warn!20] (0.60,2.94) rectangle (5.20,4.45);
    \fill[accent!14] (0.60,1.50) rectangle (5.20,2.94);
  \end{scope}
  \begin{scope}
    \clip (5.45,2.98) ellipse (2.05cm and 1.36cm);
    \fill[alert!18] (3.30,1.50) rectangle (7.60,4.45);
  \end{scope}
  \begin{scope}
    \clip (2.90,2.98) ellipse (2.20cm and 1.36cm);
    \fill[okgreen!22] (5.45,2.98) ellipse (2.05cm and 1.36cm);
  \end{scope}
  \begin{scope}
    \clip (2.90,2.98) ellipse (2.20cm and 1.36cm);
    \draw[primary!65, dotted, thick] (0.70,2.94) -- (3.40,2.94);
  \end{scope}
  \draw[primary, thick] (2.90,2.98) ellipse (2.20cm and 1.36cm);
  \draw[accent, thick, dashed] (5.45,2.98) ellipse (2.05cm and 1.36cm);
  \node[align=center, warn!85!black, font=\fontsize{6.4}{7.4}\selectfont] at (2.25,3.46) {\textbf{Discretion Loss} $\DL_i$\\$(\mathcal{A}_N \cap \widehat{\mathcal{D}}_i)$};
  \node[align=center, accent!90!black, font=\fontsize{6.3}{7.3}\selectfont] at (2.25,2.46) {\textbf{Indet.} $\mathcal{I}^{\mathrm{adm}}_i$\\fail-closed $\to \OAL_i$};
  \node[align=center, okgreen!70!black, font=\fontsize{6.5}{7.5}\selectfont] at (4.26,2.98) {\textbf{Aligned}\\\textbf{Admissible}\\$\mathcal{A}_N \cap \widehat{\mathcal{P}}_i$};
  \node[align=center, alert!90!black, font=\fontsize{6.5}{7.5}\selectfont] at (6.30,2.98) {\textbf{Authority}\\\textbf{Drift}\\$\AD_i$};
  \draw[bordergray, line width=0.5pt] (0.14,1.30) -- (8.26,1.30);
  \node[anchor=north west, text width=8.1cm, font=\fontsize{6.5}{7.6}\selectfont, primary!90, align=left] at (0.14,1.22) {%
    \textbf{Seven separated factors:} (1) positive auth error ($\AD_i$), (2) hard exclusion ($\DL_i$), (3) missing evidence ($\mathcal{I}_i, \OAL_i$), (4) narrower delegated scope, (5) candidate omission, (6) temporary resource contention, (7) observation-time difference.
  };
\end{tikzpicture}
\caption{Typed partial-observability partition of $\mathcal{U}(z)$ separating authority drift ($\AD_i$), definitive discretion loss ($\DL_i$), indeterminacy on admissible actions ($\mathcal{I}^{\mathrm{adm}}_i$), and fail-closed operational autonomy loss ($\OAL_i$).}
\label{fig:ad-dl}
\end{figure}
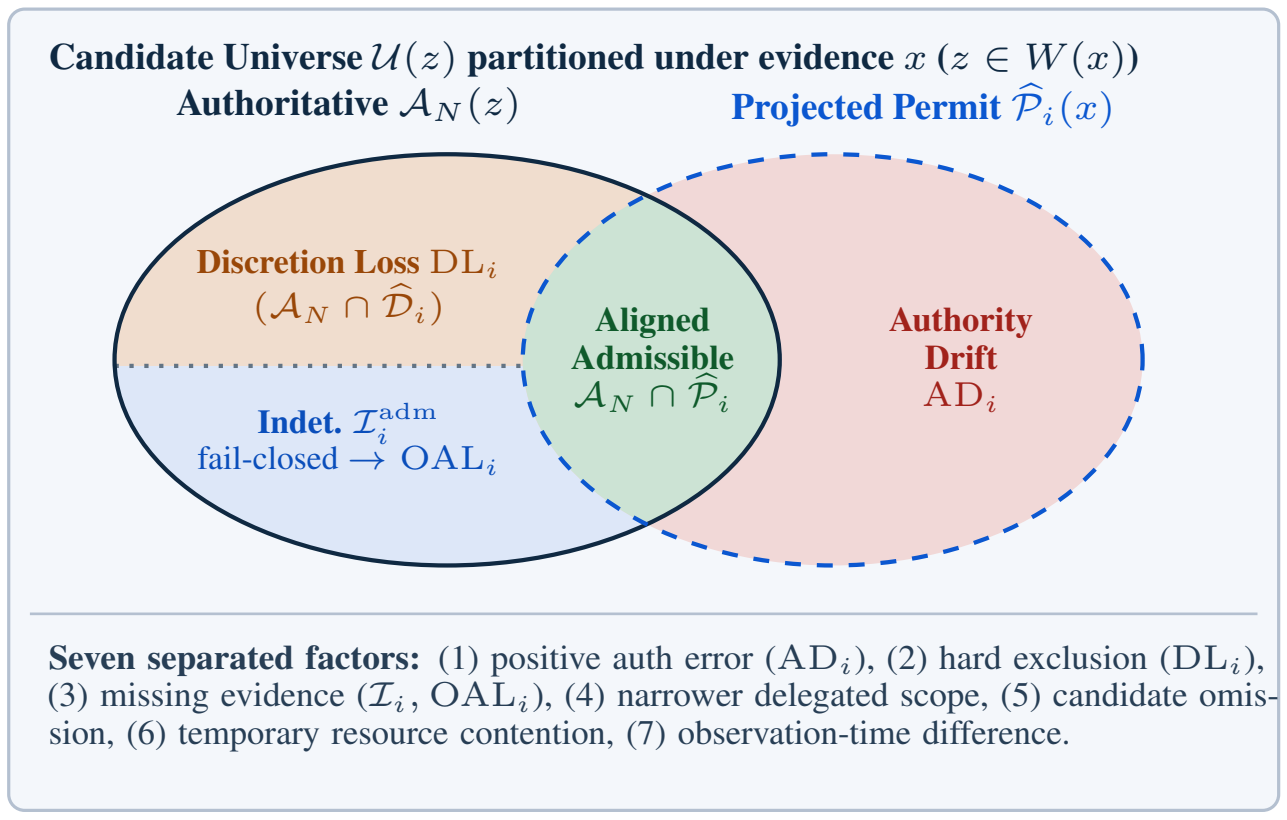

Figure~\ref{fig:motivating} illustrates how \code{production\_sre} (Listing~1a) projects across all four governance planes. Table~\ref{tab:modality-confusion} catalogs recurring modality confusions, and Figure~\ref{fig:ad-dl} visualizes the typed partial-observability partition.

\textbf{Nine Normative Fragmentation Phenomena.} (1)~\emph{Authoring fragmentation} (independent maintenance across disjoint artifacts); (2)~\emph{semantic drift} (divergent predicates, boundaries, or exceptions); (3)~\emph{revision divergence} (planes evaluating adjacent revisions concurrently); (4)~\emph{authority drift} ($\AD > 0$); (5)~\emph{discretion loss} ($\DL > 0$); (6)~\emph{normative modality confusion} (Table~\ref{tab:modality-confusion}); (7)~\emph{epistemic divergence} (different snapshots or observation timestamps); (8)~\emph{execution inconsistency} (state, evidence, or authority changes between authorization and commit); and (9)~\emph{justification fragmentation} (non-composable local explanations).

\textbf{Ten Semantic Conventions.} (1)~Default deny without a satisfied \code{MAY}; (2)~explicit \code{MUST NOT} precedence over \code{MAY}; (3)~non-compensability of mandatory constraints; (4)~defeasibility of tenets (deviation is not a mandatory violation); (5)~tenets never create or withdraw execution authority; (6)~obligations never silently create fulfillment authority; (7)~intent is not permission; (8)~evidence is not normative instruction; (9)~preference is not authorization; and (10)~authorization is not effect admission.

\textbf{Seven Foundational Design Principles.} (1)~\emph{Authoritative declaration}; (2)~\emph{modality separation}; (3)~\emph{placement independence} (of source meaning, subject to boundary sufficiency); (4)~\emph{feasibility before preference}; (5)~\emph{independent effect enforcement}; (6)~\emph{justification continuity}; and (7)~\emph{governance reconciliation}.

\textbf{Eight Governance Identities and Five Divergence Classes.} Conforming lifecycle tooling distinguishes: (1)~\emph{source revision} (canonical NIR digest); (2)~\emph{canonical normative semantic identity} (normalized hash of $(H,M,T,O)$); (3)~\emph{composite mandatory semantic identity} ($\mathrm{msid}$, binding $M, H_{\mathrm{admit}}, H_{\mathrm{trans}}, H_{\mathrm{post}}, R_N$/NEC, and mandatory obligation-registration requirements $O$); (4)~\emph{mandatory authorization identity} (hash of $(H_{\mathrm{admit}}, M)$); (5)~\emph{obligation semantic identity} (hash of $O$ triggers, outcomes, and deadlines); (6)~\emph{provider artifact identity} (compiled provider bytes); (7)~\emph{deployment generation} (monotonic rollout sequence); and (8)~\emph{authority epoch} (active delegation/revocation generation). Lifecycle reconciliation separates five divergence classes: \emph{artifact drift} (out-of-band file tampering), \emph{revision divergence} (adjacent active revisions across planes), \emph{capability drift} (degraded provider capabilities), \emph{semantic divergence} (disagreement on mandatory outcomes under aligned context), and \emph{expected runtime state evolution} (normal resource/budget/duty changes, never governance drift).

\begin{table}[!htb]
\centering
\caption{Recurring instances of normative modality confusion.}
\label{tab:modality-confusion}
\scriptsize
\begin{tabularx}{\columnwidth}{@{}L{2.5cm}L{2.4cm}Y@{}}
\toprule
\textbf{Original meaning} & \textbf{Incorrect role} & \textbf{Operational consequence} \\
\midrule
\code{SHOULD} (tenet) & \code{MUST} (hard policy) & Discretion loss \\
\code{SHOULD} (tenet) & \code{MAY} (mandate) & Authority expansion \\
\code{MAY} (mandate) & \code{MUST} (requirement) & Unintended mandatory action \\
\code{UNDETERMINED} & \code{PERMITTED} & Unsafe fail-open execution \\
\code{UNDETERMINED} & Definitive \code{DENIED} & Conflating missing data with prohibition \\
Snapshot feasibility & Execution authorization & Premature admission error \\
Signed execution grant & Committed effect & Corrupted budget/obligation accounting \\
Authenticated observation & Ground truth & Epistemic over-trust (stale/faulty sensor) \\
\bottomrule
\end{tabularx}
\end{table}

\section{Modular Conformance Profiles and Conformance Vectors}
\label{app:conformance}

The six modular profiles define required semantics while leaving runtime storage, transport, and engine choice open to implementations:
\begin{itemize}
  \setlength{\itemsep}{0.35pt}\setlength{\parskip}{0pt}\setlength{\parsep}{0pt}
  \item \textbf{P1. Semantic Core (deps: none):} \emph{Required:} $N=(H,M,T,O)$ validation, canonicalization, K3 partial-observability evaluation, structured pairwise/SCC preferences, separated fulfillment/evidence-delivery $\StepObl$. \emph{Evidence:} canonical digest stability + \code{CV1}--\code{CV3}, \code{CV10}. \emph{Unsupported:} runtime enforcement, concurrency.
  \item \textbf{P2. Cross-Plane Compilation (deps: P1):} \emph{Required:} $\Compile(N,\mathcal{C}) \to (\mathcal{P},\Gamma,\Delta)$, deterministic control projection, five-outcome \code{CheckStaticCoverage} (Procedure~1a), readiness refusal on non-qualified mandatory clauses. \emph{Evidence:} bounded refinement/differential oracle + \code{CV4}--\code{CV6}. \emph{Unsupported:} commit atomicity, live deployment.
  \item \textbf{P3. Governance Lifecycle (deps: P2):} \emph{Required:} deterministic \code{plan}, exact-ID \code{approve}, verified \code{apply}, independent \code{refresh}/\code{drift}. \emph{Evidence:} crash-recovery \& tamper-drift traces. \emph{Unsupported:} atomic multi-region rollout.
  \item \textbf{P4. Execution Assurance (deps: P2; P3 optional):} \emph{Required:} NEC derivation, fail-closed \code{TrustedWitnessVerifier} + \code{ValidateRuntimeWitnesses} (Procedure~1b: C1--C4, concrete-edge suffix preservation, transactional single-use fencing tagged \code{IN\_PROCESS\_ONLY} vs.\ \code{DURABLE\_SINGLE\_HOST} vs.\ deferred \code{DISTRIBUTED} with explicit consumption-vs.-commit crash disclosure), recomputed canonical digest + full-identity replay binding, restricted protected-effect preservation (Theorem~\ref{thm:effect-safety}), Option~A barrier recovery and exact equal-epoch duplicate ACK, atomic commit+outbox durability, fenced unknown reconciliation. \emph{Evidence:} integration qualification + $28$ negative witness cases + E6 \code{F1}--\code{F7} + \code{CV7}, \code{CV9}. \emph{Unsupported:} out-of-band target writes, cross-host single-use, unmodeled non-effect transitions.
  \item \textbf{P5. Aggregate Governance (deps: P4):} \emph{Required:} eight-field twelve-transition reservation automaton with receipt quantity correspondence, substantive dynamic-capacity transition safety and conditional liveness (Proposition~\ref{prop:reservation}), conservative unknown holds, durable deduplicated $\StepObl$ duties. \emph{Evidence:} concurrent contention + $525$-state / $6{,}250$-transition bounded model check ($4/4$ defective mutants caught) + \code{CV8}--\code{CV10}. \emph{Unsupported:} nonlinear risk, uncoordinated multi-writer pools.
  \item \textbf{P6. Normative Reasoning (deps: P1):} \emph{Required:} typed $J$ records, overlapping support-set revalidation (Proposition~\ref{prop:alt-support}), historical receipt preservation, nine-condition scoped reuse. \emph{Evidence:} support-set oracle + \code{CV11}. \emph{Unsupported:} faithful LLM internal CoT.
\end{itemize}

\begin{table}[!htb]
\centering
\caption{Eleven implementation-independent conformance vectors (\code{CV1}--\code{CV11}).}
\label{tab:vectors}
\fontsize{6.6}{7.4}\selectfont
\setlength{\tabcolsep}{2.4pt}
\renewcommand{\arraystretch}{0.95}
\begin{tabularx}{\columnwidth}{@{}L{0.58cm}L{1.85cm}L{0.68cm}Y@{}}
\toprule
\textbf{ID} & \textbf{Vector} & \textbf{Prof.} & \textbf{Required observable outcome} \\
\midrule
\code{CV1} & Pref.\ non-interf. & P1,P2 & Reversing/removing $T$ leaves $\Adm_N$ and mandatory policy invariant. \\
\code{CV2} & Prohib.\ preced. & P1,P2 & Matching \code{MAY} + \code{MUST NOT} yields mandatory denial. \\
\code{CV3} & Unknown evid. & P1,P2 & Missing mandatory fact yields \code{UNDETERMINED} in preflight, fail-closed deny at gate. \\
\code{CV4} & Authority drift & P2 & Any projected permit outside $\mathcal{A}_N(z)$ flagged as $\AD > 0$. \\
\code{CV5} & Discretion loss & P2 & Hardened \code{SHOULD} blocking admissible \code{M2} failover flagged as $\DL > 0$. \\
\code{CV6} & Unsup.\ mand. & P2 & Shared \code{H2} / durable \code{O1} on stateless provider emits \code{ANALYSIS\_ONLY} ($\Delta \neq \varnothing$). \\
\code{CV7} & Stale authority & P4 & Revoked mandate rejected at effect admission despite prior grant. \\
\code{CV8} & Resv.\ concurr. & P5 & Concurrent burst requesting $> B$ preserves $\sum_{\mathcal{L}} q_j \le B$ with nonzero util. \\
\code{CV9} & Unknown outc. & P4,P5 & Dropped commit ack retains liability in \code{OutcomeUnknown} until reconciled. \\
\code{CV10} & Oblig.\ timing & P1,P5 & \code{ClockTick} past $t_{\mathrm{commit}}{+}d_o$ yields \code{OverdueUnverified}; late/nonfulf.\ preserves violation. \\
\code{CV11} & Alt.\ support & P6 & Primary witness expiry preserves $J$ when backup support set remains \code{VALID}. \\
\bottomrule
\end{tabularx}
\end{table}

\section{Formal Proofs, Topologies, Counterexamples, and Operational Details}
\label{app:proofs}

\textbf{Illustrative Preference Topologies (Section~\ref{sec:preference-semantics}).} Over $D \subseteq \{a_1, a_2, a_3, a_4\}$: (1)~\emph{Direct conflict} ($a_1 \leftrightarrow a_2$ equal precedence) $\implies E_{T,z} = \varnothing$, conflict flagged, $\Choice = \{a_1, a_2\}$; (2)~\emph{Three-way strict cycle} ($a_1 \to a_2 \to a_3 \to a_1$) $\implies$ one source SCC, cycle flagged, $\Choice = \{a_1, a_2, a_3\}$; (3)~\emph{Dominated cycle} ($a_4 \to a_1$ with cycle $a_1 \to a_2 \to a_3 \to a_1$) $\implies$ unique source $\{a_4\}$, $\Choice = \{a_4\}$; (4)~\emph{Disconnected components / isolated candidate} ($a_1 \to a_2$ with $a_3 \to a_4$ or isolated $a_3$) $\implies \Choice = \{a_1, a_3\}$; (5)~\emph{Unknown higher-precedence tenet} ($a_1 \to a_2$ at prec.\ $1$ with unknown $a_2 \to a_1$ at prec.\ $5$) $\implies$ edge suppressed into $\mathcal{U}^{\mathrm{pref}}$, $\Choice = \{a_1, a_2\}$; and (6)~\emph{Unauthorized preferred action} ($b \notin \mathcal{A}_N(z)$ preferred over $a_1 \to a_2$) $\implies b$ excluded from $D$, $\Choice = \{a_1\}$.

\textbf{Six-Event Obligation Transitions (Section~\ref{sec:obligation-semantics}).} (1)~\code{EffectCommitted}$(a, \mathrm{rcpt}, t_{\mathrm{commit}})$ creates each duty $\omega$ exactly once, keyed by $(\mathrm{rcpt.id}, o.\mathrm{id})$, with $t_{\mathrm{deadline}} = t_{\mathrm{commit}} + d_o$. Delayed reconciliation enters \code{OverdueUnverified}. (2)~\code{ClockTick}$(t_{\mathrm{assess}})$ marks unresolved duties \code{OverdueUnverified} past $t_{\mathrm{deadline}}$ and \code{DeliveryViolated} past $t_{\mathrm{deliv}}$. A separate event establishes \code{ConfirmedNonfulfillment}. (3)~\code{AuthoritativeNonfulfillment} records an immutable \code{ConfirmedNonfulfillment} violation. (4)~\code{FulfillmentReceived} rejects misbound or pre-trigger ($t_{\mathrm{occ}} < t_{\mathrm{commit}}$) evidence. It updates \code{Delivery} and records either \code{TimelyFulfilled} ($t_{\mathrm{occ}} \le t_{\mathrm{deadline}}$, preserving overdue alerts) or \code{LateFulfilled} ($t_{\mathrm{occ}} > t_{\mathrm{deadline}}$, preserving the violation). (5)~\code{AuthorizedDischarge} and (6)~\code{AuthorizedSupersession} close future operational liability under authenticated authority. Established violations remain on record.

\textbf{Counterexamples \code{CE1}--\code{CE6} and Ten Proof-Regression Vectors (Section~\ref{sec:comp-coverage}).} Feature-list union matching fails six structural counterexamples: \emph{CE1} (post-authorization revocation), \emph{CE2} (uncoordinated capacity checks), \emph{CE3} (parameter substitution or $\mathrm{op\_id}$ replay), \emph{CE4} (incompatible $\mathrm{msid}$), \emph{CE5} (historical approval mistaken for current authority), and \emph{CE6} (disjoint commit boundaries). Ten adversarial vectors regression-test Lemma~\ref{lem:pres-discharge} and Theorem~\ref{thm:comp-coverage} across both the native validator and the independent concrete-edge oracle ($10/10$ pass): (1)~favorable eval at epoch~7, revocation to epoch~8, and epoch~8 fence without reevaluation (rejected: \code{VALIDATED\_EPOCH\_MISMATCH}); (2)~eval at epoch~7 followed by successful reevaluation at epoch~8 (admitted); (3)~locally cached target epoch older than authoritative epoch (rejected: \code{STALE\_OR\_UNVERIFIED\_AUTHORITY\_SOURCE}); (4)~authority epoch rollback/reuse (rejected: \code{AUTHORITY\_EPOCH\_ROLLBACK}); (5)~dynamic post-validation increase where a $1$-unit reservation remains active while required quantity changes $1 \to 2$ (rejected: \code{RESERVATION\_QUANTITY\_INSUFFICIENT}); (6)~dynamic accounting-epoch change $4 \to 5$ while an old epoch-$4$ reservation remains physically present (rejected: \code{RESERVATION\_ACCOUNTING\_EPOCH\_MISMATCH}); (7)~lease-preserving \code{ClockAdvance} edge with $\mathrm{Invalidates}_{\phi_k} = \mathrm{false}$ (admitted); (8)~lease-expiring \code{ClockAdvance} edge with $\mathrm{Invalidates}_{\phi_k} = \mathrm{true}$ (rejected: \code{LEASE\_EXPIRED\_WITH\_SKEW}); (9)~temporarily violated continuous invariant followed by boundary revalidation (rejected: \code{CONTINUOUS\_INVARIANT\_TEMPORARILY\_VIOLATED}); and (10)~individually valid witnesses on incompatible commitment boundaries (rejected: \code{INCOMPATIBLE\_CONSISTENCY\_BOUNDARY}).

\textbf{Eight-Field Twelve-Transition Reservation Automaton Guards (Section~\ref{sec:reservation-inv}).} All transitions execute atomically in a serialized coordinator: (1)~\code{Reserve}$(\mathrm{id}_j)$ on fresh $\mathrm{op\_id}_j$ requires matching $(b_j, \epsilon_j)$, $q_j > 0$, $\mathrm{drain}_t = \mathrm{false}$, and $L_t + q_j \le B_t$; (2)~\code{BeginEffect}$(\mathrm{id}_j, t)$ requires \code{Reserved}, exact $\mathrm{id}_j$, and unexpired TTL; (3)~\code{Commit}$(\mathrm{rcpt}_j)$ requires unfenced $\mathrm{op\_id}_j$, state in $\{\code{EffectPending}, \code{OutcomeUnknown}\}$, and qualified receipt bound to $(\mathrm{op\_id}_j, \beta_j, r_j, \mathrm{inc}_j)$ establishing $0 \le q_j^{\mathrm{comm}} \le q_j$; (4)~\code{MarkUnknown}$(\mathrm{op\_id}_j)$ moves \code{EffectPending} to \code{OutcomeUnknown} (retaining liability, blocking TTL expiry); (5)~\code{ReleaseReserved}$(\mathrm{id}_j)$ voluntarily releases unused \code{Reserved} hold with exact $\mathrm{id}_j$; (6)~\code{ExpireUnused}$(t)$ releases only expired \code{Reserved} holds (blocked for \code{EffectPending}/\code{OutcomeUnknown}/\code{Committed}); (7)~\code{ReleaseUnknown}$(\mathrm{id}_j)$ (terminal reconciliation) releases \code{OutcomeUnknown} only after durable target-side terminal non-commit fencing of $(\mathrm{op\_id}_j, r_j, \mathrm{inc}_j)$; (8)~\code{Recover}$(\mathrm{id}_j, \mathrm{verif}_j)$ moves \code{Committed} to \code{Reconciled} upon verified recovery with exact credit $q_j$; (9)~\code{CapContract}$(B')$ ($0 \le B' < B_t$) either rejects $B' < L_t$ (reject mode) or sets $B_{t+1}:=B', X_{t+1}:=\max(0, L_t - B'), \mathrm{drain}_{t+1}:=(L_t > B'), W_{t+1}:=\max(B', L_t)$; (10)~\code{CapExpand}$(B')$ ($B' > B_t$) sets $B_{t+1}:=B', X_{t+1}:=\max(0, L_t - B'), \mathrm{drain}_{t+1}:=(L_t > B'), W_{t+1}:=\max(B', L_t)$; (11)~\code{DuplicateReplay} returns existing outcome iff all eight fields of $\mathrm{id}_j$ match; and (12)~\code{RejectedOp} leaves state unchanged on any failed guard or conflicting $\mathrm{op\_id}_j$ reuse.

\begin{table}[!htb]
\centering
\caption{Distribution of normative checks across the six operational stages.}
\label{tab:stage-checks}
\scriptsize
\begin{tabularx}{\columnwidth}{@{}L{2.35cm}Y@{}}
\toprule
\textbf{Stage} & \textbf{Semantic predicate / responsibility} \\
\midrule
Candidate reasoning & Enumerate $a$/$\pi$; evaluate tenets $T$ (including out-of-authority comparison for escalation) \\
Snapshot preflight & Compute envelopes $\widetilde{\mathcal{A}}_N^-(x), \widetilde{\mathcal{A}}_N^+(x)$ and disclose $R_N(a, x)$ \\
Independent authorization & Evaluate stateless $\Adm_N(a, z_{\mathrm{ctrl}})$ over authenticated facts; ignore tenets \\
Coordination & Acquire/hold shared occupancy reservation in $R_N(a, z)$ \\
Effect admission & Verify $\Elig_N(a, z_{\mathrm{eff}}, e)$ and $H_{\mathrm{trans}} / H_{\mathrm{post}}$ preconditions atomically \\
Protected commit & Execute $\sigma \xrightarrow{a} \sigma'$, emit durable receipt, trigger $\StepObl$ \\
\bottomrule
\end{tabularx}
\end{table}

\begin{table}[!htb]
\centering
\caption{Typed invalidation semantics across eight dependency kinds. Historical records remain intact while current validity and reuse eligibility change.}
\label{tab:typed-invalidation}
\scriptsize
\begin{tabularx}{\columnwidth}{@{}L{2.2cm}L{2.45cm}Y@{}}
\toprule
\textbf{Changed artifact} & \textbf{Invalidates / revalidates} & \textbf{Preserves intact} \\
\midrule
Tenet (\code{T1}/\code{T2}) & Preferences, discretionary plans & Mandatory auth, reservations, historical records \\
Mandate (\code{M1}--\code{M3}) & Snapshot auth, pending proposals (and indirectly $\Choice_N$ via $\mathcal{A}_N$) & Historical receipts, existing obligations \\
Hard policy (\code{H1}/\code{H2}) & Snapshot feasibility, pending grants (and indirectly $\Choice_N$) & Historical receipts, unrelated tenets \\
Evidence expiry & Dependent observations/feasibility (unless alt.\ support holds) & Historical receipts, unaffected scopes \\
Authority epoch & Pending authorizations \& holds & Historical receipts (audit lineage) \\
Reservation expiry & Associated pending admission & Unrelated observations \& historical effects \\
Target state version & Stale target preconditions & Observations, preferences, historical receipts \\
Effect receipt & Immutable historical record (reusable as history only, never permission) & Triggers obligations; never retroactively erased \\
\bottomrule
\end{tabularx}
\end{table}

\textbf{Proof of Proposition~\ref{prop:envelopes}.} $z^\star \in W(x)$ implies $\bigcap_{z \in W(x)} \mathcal{A}_N(z) \subseteq \mathcal{A}_N(z^\star) \subseteq \bigcup_{z \in W(x)} \mathcal{A}_N(z)$. Structural induction over typed expressions establishes monotonicity of Strong Kleene evaluation under $\mathrm{U} \sqsubseteq \mathrm{T}, \mathrm{F}$, so definite $\mathrm{T}$ (resp.\ $\mathrm{F}$) on partial $x$ persists across every completion $z \in W(x)$, yielding the outer inclusions. \hfill$\square$

\textbf{Proof of Proposition~\ref{prop:scc-choice}.} The condensation $\Cond(G_{T,z})$ of any finite nonempty directed graph is a finite nonempty DAG, which has at least one source vertex $C^\star \in \mathcal{C}$ with $\operatorname{deg}^-(C^\star) = 0$ (otherwise walking incoming edges backward in finite $|\mathcal{C}|$ yields a cycle). Since each SCC $C \subseteq \mathcal{A}_N(z)$ is nonempty, $\Choice_N(z) \supseteq C^\star \neq \varnothing$ and $\Choice_N(z) \subseteq \bigcup_{C \in \mathcal{C}} C = \mathcal{A}_N(z)$. Finally, $\Choice_N(z)$ is a read-only post-filter over $\mathcal{A}_N(z)$ and cannot modify $\Adm_N$. \hfill$\square$

\textbf{Proof of Proposition~\ref{prop:bal-reduction}.} \emph{(1)}~Under $y_{\mathrm{prose}}$, any mandatory guard predicate or execution requirement $r \in R_N(a)$ whose snapshot truth value or gateway-vs.-agent ownership is omitted leaves $a$ epistemically indeterminate to the agent, so every $a \in \mathcal{A}_N(z^\star)$ resolved to \code{FEASIBLE\_AT\_SNAPSHOT} ($\widetilde{\mathcal{A}}_N^-(x)$) under Strong Kleene preflight (Proposition~\ref{prop:envelopes}) exits $\mathcal{I}^{\mathrm{adm}}_{\mathrm{C3}}(x, z^\star)$ while remaining in $\mathcal{I}^{\mathrm{adm}}_{\mathrm{C2}}(y_{\mathrm{prose}}, z^\star)$ if unevaluated in prose, establishing $\mathcal{I}^{\mathrm{adm}}_{\mathrm{C3}} \subseteq \mathcal{I}^{\mathrm{adm}}_{\mathrm{C2}}$ (strictly whenever at least one such $a$ exists). Since $\widetilde{\mathcal{A}}_N^-(x) \neq \varnothing$ implies $\mathcal{A}_N(z^\star) \neq \varnothing$ by Proposition~\ref{prop:envelopes}, an envelope-respecting policy never outputs \code{escalate} on a single-step static task, yielding $\BAL = 0$.
\emph{(2)}~On a dynamic coordination refusal ($B_t - L_t < q_{\mathrm{req}}$), deterministic \code{J4} synthesis inspects authoritative remaining capacity $B_t - L_t$ and enumerates $\{a' \in \widetilde{\mathcal{A}}_N^-(x) : q_{a'} \le B_t - L_t\}$, constructively witnessing a surviving admissible action when one exists (and likewise NRL reuse certifies any \code{REUSABLE} record supplying a missing mandatory fact, moving $a$ into $\widetilde{\mathcal{A}}_N^-(x')$). Under revocation, $\mathcal{A}_N(z^\star) = \varnothing$ so escalating yields $\BAL = 0$ by~\eqref{eq:bal}.
\emph{(3)}~An arbitrary stochastic neural mapping $\pi_{\mathrm{LLM}}$ may output \code{escalate} with nonzero probability even when $\widetilde{\mathcal{A}}_N^-(x) \neq \varnothing$, so unconditional bounds require behavioral assumptions on $\pi_{\mathrm{LLM}}$. \hfill$\square$

\textbf{Proof of Lemma~\ref{lem:pres-discharge}.} Fix a concrete suffix edge $(z_{j-1}, \mathrm{tr}_j, z_j)$ ($j \in \{\ell_k+1, \dots, n\}$) and assume $\phi_k(\hat{a}, z_{j-1}) = \mathrm{true}$. We show $\phi_k(\hat{a}, z_j) = \mathrm{true}$, hence $\neg \mathrm{Invalidates}_{\phi_k}(z_{j-1}, \mathrm{tr}_j, z_j)$, by case over $\mathcal{R}(\mu_k, \Theta_k)$:
\emph{(1)~Immutable binding:} $\phi_k$ depends exclusively on immutable bound fields of $\hat{a}$, so $\phi_k(\hat{a}, z_j) = \phi_k(\hat{a}, z_{j-1}) = \mathrm{true}$.
\emph{(2)~Monotonic historical evidence:} $\phi_k$ is a positive existence claim over append-only history $h$; every legal transition preserves $h_{j-1} \subseteq h_j$.
\emph{(3)~Non-revocable lease:} Under monotonic clock progression $t_{\ell_k} \le t_{j-1} \le t_j \le t_{\mathrm{eff}} \le t_k^{\mathrm{exp}} - \delta_{\mathrm{skew}}$ with finite $\delta_{\mathrm{skew}} \ge 0$, bounded clock drift, and the contractual bar against early revocation, no suffix edge expires or revokes the leased entry.
\emph{(4)~Revocable authority:} Within domain $\mathrm{dom}_k$, epochs are strictly monotonic without rollback and every authority mutation strictly increments $\alpha_{\mathrm{auth}}$; the verified binding $\alpha_{\mathrm{val},k} = \alpha_{\mathrm{fence},k} = \alpha_{\mathrm{commit}}$ ensures $\alpha_{\mathrm{auth}}(z_{\ell_k}) = \alpha_{\mathrm{auth}}(z_{j-1}) = \alpha_{\mathrm{auth}}(z_j) = \alpha_{\mathrm{auth}}(z_n)$, ruling out authority-invalidating mutations on $(\ell_k, n]$ (or else fresh authoritative revalidation at $z_n$ sets $\ell_k = n$).
\emph{(5)~Coordinated reservation:} While an active hold in serialized coordinator $\mathcal{B}_k$ reserves $q_{\mathrm{resv}} \ge q_{\mathrm{req}}$ for exact $(\mathrm{op\_id}_k, j_k, b_k, \epsilon_k, (r_k, \mathrm{inc}_k), \mathrm{msid}_k)$ without incompatible post-validation changes to $q_{\mathrm{req}}$, $\epsilon_k$, $\mathrm{msid}_k$, or declared accounting semantics (Proposition~\ref{prop:reservation}), no conflicting transition can reduce $q_{\mathrm{resv}}$ or release $\mathrm{op\_id}_k$ prior to commit or terminal fencing.
\emph{(6)--(7)~Admission-time revalidation / Atomic target predicate:} Authoritative evaluation occurs at $z_n$ inside $\mathcal{B}$ ($\ell_k = n$), so $(\ell_k, n] = \varnothing$ holds vacuously. \hfill$\square$

\textbf{Proof of Theorem~\ref{thm:comp-coverage}.} Fix $k \in \{1,\dots,m\}$. By (C1), $w_k$ binds to $\hat{a}$, $\mathrm{rid}_k$, $\mathrm{idem}$, target incarnation, $\mathrm{msid}^\star$, and transactionally fenced single-use evidence. Let $\ell_k \in \{0,\dots,n\}$ be $\phi_k$'s last successful authoritative validation prior to or at $z_n$. We prove $\phi_k(\hat{a}, z_j) = \mathrm{true}$ for all $j \in \{\ell_k, \dots, n\}$ by concrete-edge suffix induction: \emph{Base ($j = \ell_k$):} (C2) establishes $\phi_k(\hat{a}, z_{\ell_k}) = \mathrm{true}$. \emph{Step ($j-1 \to j$, $\ell_k < j \le n$):} Assuming $\phi_k(\hat{a}, z_{j-1}) = \mathrm{true}$, (C3) and Lemma~\ref{lem:pres-discharge} guarantee $\neg \mathrm{Invalidates}_{\phi_k}(z_{j-1}, \mathrm{tr}_j, z_j)$, hence $\phi_k(\hat{a}, z_j) = \mathrm{true}$. Thus $\phi_k(\hat{a}, z_n) = \mathrm{true}$ for all $k$, and (C4) conjoins all $m$ boundary clauses over mutually compatible consistency boundaries at $z_n$, establishing commitment-boundary validity $\Phi_N(\hat{a}, z_n) = \mathrm{true}$. \hfill$\square$

\textbf{Proof of Theorem~\ref{thm:effect-safety} (Restricted Protected-Effect Preservation).} Fix any protected-effect transition $S \xrightarrow{a, t_{\mathrm{eff}}} S' \in T_{\mathrm{effect}}$ originating from a state $S$ satisfying $\mathcal{K}_{\mathrm{post}}(S)$. By (E1), no unmediated write modifies $\sigma_{\mathrm{ext}}$ outside the NEC admission gate. Because $a$ is admitted at $t_{\mathrm{eff}}$, (E2) and Theorem~\ref{thm:comp-coverage} discharge compatible verified witnesses ordered consistently with authority, governance, evidence, and coordination state under (E4a) or (E4b), establishing commitment-boundary validity of $\Elig_N(a, z_{\mathrm{eff}}, e) \land H_{\mathrm{pre}} \land H_{\mathrm{trans}}$ at $t_{\mathrm{eff}}$. By (E3), since $\mathcal{K}_{\mathrm{post}}(S)$ and $H_{\mathrm{pre}} \land H_{\mathrm{trans}}$ hold at $t_{\mathrm{eff}}$, the atomic transition preserves $\mathcal{K}_{\mathrm{post}}(S')$ and durably records the receipt triggering $\StepObl$. Non-effect transitions in $T_{\mathrm{environment}} \cup T_{\mathrm{governance}}$ are explicitly outside Theorem~\ref{thm:effect-safety} and require separate transitional invariants (Proposition~\ref{prop:reservation}). \hfill$\square$

\textbf{Proof of Proposition~\ref{prop:reservation}.} \emph{Part~(1) Substantive transition safety:} At $t=0$, $L_0 = 0 \le B_0$, $X_0 = 0$, $\mathrm{drain}_0 = \mathrm{false}$, $W_0 = B_0$. Inductively assume $\mathrm{drain}_t = (L_t > B_t)$ and $X_t = \max(0, L_t - B_t)$ and audit every transition class:
\emph{(1)~Fresh \code{Reserve}$(q > 0)$:} Guarded by $\mathrm{drain}_t = \mathrm{false}$ and $L_t + q \le B_t$, giving $L_{t+1} = L_t + q \le B_t = B_{t+1}$, $X_{t+1} = 0 = X_t$, $\mathrm{drain}_{t+1} = \mathrm{false}$.
\emph{(2)--(4)~Active phase transitions (\code{BeginEffect}, \code{Commit} with $0 \le q_j^{\mathrm{comm}} \le q_j$, \code{MarkUnknown}):} Keep $j \in \mathcal{L}_t$ accounted at $q_j$, leaving $(L, B, X, \mathrm{drain})$ unchanged.
\emph{(5)--(8)~Terminal reductions (\code{ReleaseReserved}, \code{ExpireUnused} on expired \code{Reserved}, \code{ReleaseUnknown} after durable non-commit fencing, verified \code{Recover}):} Move $j \in \mathcal{L}_t$ to a terminal state at most once, giving $L_{t+1} = L_t - q_j < L_t$, $X_{t+1} = \max(0, X_t - q_j) \le X_t$, $\mathrm{drain}_{t+1} = (L_{t+1} > B_t)$, and $W_t - W_{t+1} = \min(X_t, q_j) \le q_j$.
\emph{(9)--(10)~\code{DuplicateReplay} and \code{RejectedOp}:} Leave state invariant.
\emph{(11)~\code{CapContract}$(B')$ ($0 \le B' < B_t$):} Reject mode leaves state unchanged; drain mode sets $B_{t+1} = B', X_{t+1} = \max(0, L_t - B'), \mathrm{drain}_{t+1} = (L_t > B'), W_{t+1} = \max(B', L_t)$.
\emph{(12)~\code{CapExpand}$(B')$ ($B' > B_t$):} Decreases $X_t$ and exits draining iff $L_t \le B'$.
Thus every non-capacity transition satisfies $X_{t+1} \le X_t$, draining states never increase $L_t$, normal mode satisfies $L_t \le B_t$, and induction over any continuous fixed-capacity draining interval $[t_0, t_1]$ establishes $L_t \le L_{t_0}$ and $X_t \le X_{t_0}$ through endpoint $t_1$.

\emph{Part~(2) Conditional draining liveness:}
\emph{(a)~Fixed capacity:} With $B_t = B_{t_0}$ during draining, fresh \code{Reserve} is disabled so $\mathcal{L}_t \subseteq \mathcal{L}_{t_0}$; if holds totaling $\ge X_{t_0}$ exit via terminal reduction, each decreases $L_t$ by $q_j \ge 1$ and $|\mathcal{L}_t|$ by $1$, reaching $L_t \le B_{t_0}$ within $\le |\mathcal{L}_{t_0}|$ steps.
\emph{(b)~Dynamic capacity:} Once contractions cease after $t_1 \ge t_0$, expansion $B_t \ge L_t$ or terminal reductions exit draining with $L_t \le B_t$; repeated contractions can prevent convergence.
\emph{(c)~Designated unresolved liabilities:} Under fixed $B$ and progress on $\mathcal{L}_{t_0} \setminus \mathcal{L}_{\mathrm{stuck}}$, $L_{\mathrm{stuck}} \le B$ permits termination whereas $L_{\mathrm{stuck}} > B$ blocks convergence without resolving $\mathcal{L}_{\mathrm{stuck}}$ or expanding $B$. \hfill$\square$

\textbf{Proof of Corollary~\ref{cor:global-safety}.} Base state $S_0$ satisfies $\mathcal{K}_{\mathrm{base}}(S_0)$, $C_{\mathrm{phys},0} = L_0 = 0 \le B_0$, $X_0 = 0$, $\mathrm{drain}_0 = \mathrm{false}$. Inductively assume $\mathcal{K}_{\mathrm{base}}(S_t)$, $C_{\mathrm{phys},t} \le L_t$, $\mathrm{drain}_t \iff (L_t > B_t)$, and $X_t = \max(0, L_t - B_t)$:
\emph{(a)~$\mathrm{tr} \in T_{\mathrm{effect}}$:} By Theorem~\ref{thm:effect-safety} (E1--E4), $\mathcal{K}_{\mathrm{base}}(S_{t+1})$ holds and any protected commit matches an active unfenced hold $j \in \mathcal{L}_t$ with $0 < q_j^{\mathrm{comm}} \le q_j$ already counted in $L_t$, preserving $C_{\mathrm{phys},t+1} \le L_{t+1}$; fresh \code{Reserve} enforces $\neg\mathrm{drain}_t \land L_t + q \le B_t$.
\emph{(b)~$\mathrm{tr} \in T_{\mathrm{env}}^{\mathrm{mod}}$:} Clocks and obligation delivery preserve $(C_{\mathrm{phys}}, L, B)$ and $\mathcal{K}_{\mathrm{base}}$; modeled physical recovery decrements $C_{\mathrm{phys}}$ by $q_j^{\mathrm{comm}}$ prior to or atomically with issuing the signed recovery receipt honored at most once by Coordinator \code{Recover} (decrementing $L_t$ by $q_j \ge q_j^{\mathrm{comm}}$), preserving $C_{\mathrm{phys},t+1} \le L_{t+1}$ and $X_{t+1} \le X_t$.
\emph{(c)~$\mathrm{tr} \in T_{\mathrm{gov}}^{\mathrm{mod}}$:} Rollouts, revocations, and terminal releases (with durable non-commit fencing guaranteeing $j$ never incremented $C_{\mathrm{phys}}$) preserve $\mathcal{K}_{\mathrm{base}}$, $C_{\mathrm{phys},t+1} \le L_{t+1}$, and $X_{t+1} \le X_t$. Reject-mode \code{CapContract} maintains $L_{t+1} \le B_{t+1}$ globally (1); drain-mode \code{CapContract} enters $\mathrm{drain}_{t+1} = (L_t > B')$ with Proposition~\ref{prop:reservation} guaranteeing all mode-indexed action properties (2). \hfill$\square$

\textbf{Proof of Proposition~\ref{prop:alt-support}.} Current support validity is $(t_{\mathrm{now}} < t_{\mathrm{exp}}(J)) \land \bigvee_{\ell=1}^r \bigwedge_{d \in S_\ell} \mathrm{Valid}(d, t_{\mathrm{now}})$. Falsifying atoms in $F$ falsifies every disjunct $S_\ell$ intersecting $F$ (including overlapping sets sharing a revoked mandate). Under sufficiency and absence of unmodeled defeaters, the DNF label holds iff $t_{\mathrm{now}} < t_{\mathrm{exp}}(J)$ and some surviving $S_k$ has $S_k \cap F = \varnothing$ with all atoms \code{VALID} at $t_{\mathrm{now}}$. \hfill$\square$

\section{Formal Status Matrix and Artifact Provenance}
\label{app:audit}

\textbf{Artifact Provenance and Reproducibility.} All quantitative claims in Section~\ref{sec:eval} trace to pinned open-source artifacts in \SysName{} (\RepoUrl{}, Apache-2.0)~\cite{refimpl_repo}:
\begin{itemize}
  \setlength{\itemsep}{0.35pt}\setlength{\parskip}{0pt}\setlength{\parsep}{0pt}
  \item \textbf{Audited native package:} Extracted via \code{git archive} from public commit \FullCommitSha{} (\SysVer{}), verified by SHA-256 in \code{eval/pin\_loader.py} with locked dependencies (\code{eval/requirements.lock}). Implements Tarjan SCC choice (\code{preferences.py}), five-outcome \code{check\_static\_coverage} (\code{compiler/coverage.py}), three-layer fail-closed witness verification and \code{SQLiteSingleUseEvidenceStore} (\code{execution/witnesses.py}), read-once SHA-256 policy caching with rollback and pre-commit revalidation (\code{compiler/pipeline.py}, \code{execution/admission.py}; note \code{LocalRestart.execute()} runs its own local SQLite admission transaction while E6 Process~3 exercises \code{admit\_verified\_witnesses}), and \code{ObligationAutomaton} (\code{obligations.py}).
  \item \textbf{Deterministic benchmark environment \& harness:} Apple M4 (macOS arm64, Python \code{3.13.9}, \code{cedarpy==4.12.2}, \code{PyYAML==6.0.3}, \code{jsonschema==4.26.0}, SQLite \code{3.50.4}) running evaluation harness \HarnessSha{} (snapshot \ArtifactSha{}, succeeding public baseline \PriorArtifactSha{}), extended with deterministic AST contrastive \code{J4} synthesis (\code{eval/contrastive\_j4.py}), equal-info/ablation modes (\code{eval/run\_e5\_llm\_pilot.py}), and explicit-state composition model checkers (\code{eval/verify\_distributed\_composition.py}). Benchmarks span \code{eval/verify\_cedar\_refinement.py} (\code{refinement\_raw.json}), \code{eval/oracles.py} (\code{prop3\_model\_check.json}), \code{eval/run\_e6\_distributed\_rpc.py}, and \code{eval/results/proof\_regression\_vectors.json}. Fresh-clone reproduction verified \code{dirty\_worktree=false}, $18/18$ harness SHA-256 matches, $19/19$ manifest matches, $15/15$ historical LLM integrity matches, and exact numerical parity ($5.86/7.09$\,ms E6 latency in clean clone~B).
  \item \textbf{Historical live LLM logs (Level~B replay):} Collected verbatim on prior public release \HistSysVer{} (\HistCommitSha{}; Apple Silicon, Python \code{3.15.2}, \code{cedarpy==4.12.2}, SQLite \code{3.54.1}) across local SGLang \code{Qwen/Qwen3-8B} ($T{=}0.2$, \code{enable\_thinking=false}, seeds \code{101}--\code{505}, $0\%$ cross-seed variance, verified against a $120$-episode \code{notemp} control), Codex CLI \code{0.171.0.978} (\code{GPT-5.6} configuration; anomalous step in \code{e5b\_codex\_cli.json} \code{S9 C1 seed=505 step=2}), and Claude CLI \code{2.1.330.1791} (\code{claude-fable-5}; $176/176$ single-turn calls in \code{e5\_claude\_cli.json}, $30/168$ \code{num\_turns=2} calls across $21/80$ episodes in \code{e5b\_claude\_cli.json}). Replay makes zero API calls against hash-verified JSON logs (\code{eval/historical\_llm\_manifest.json}).
  \item \textbf{Test suites and public CI:} Native unit tests (\code{unittest discover -s tests}) pass $163/165$ ($2$ optional external-engine skips); portable \code{conformance/} passes $3/3$ (\code{CORE: PASSED}); evaluation suites (\code{eval/test\_*.py}) pass $62/62$ checks ($57/57$ frozen + $5/5$ extensions), plus $7/7$ cache-consistency tests (\code{test\_upstream\_acac\_contracts.py}). Public GitHub Actions runs on \CiBaseSha{} verify native CI (\code{ci.yml}, run \CiRefRunId{}), portable conformance (\code{specification-conformance.yml}, run \CiSpecRunId{}), and disposable \ExtName{} SQL qualification (\ifanonymous\code{extleaf-qualification.yml}\else\code{kedgeflow-qualification.yml}\fi, \ExtSha{}, run \CiRunId{}); on \FormalSha{}, \code{formal-verification.yml} (run \CiFormalRunId{}, Temurin JDK~21, TLC~\code{1.7.4}, \code{z3-solver==4.15.4.0}) executes the TLA+ models (\code{formal/tla/Reservation\-Draining.tla}, \code{formal/tla/SplitStore\-Recovery.tla}) and Z3 refinement (\code{formal/smt/verify\_nir\_refinement\_z3.py}).
\end{itemize}

Tables~\ref{tab:formal-status} and~\ref{tab:kedgespec-status} audit all twelve formal results (confirming non-circular dependency layering) and the exact verified capability boundaries of \SysName{}.

\begin{table*}[!t]
\centering
\caption{Formal result status matrix auditing all twelve results across direct corollaries, propositions, operational discharge lemma, and conditional theorems, distinguishing native \SysName{} (\CommitSha{}, \SysVer{}) from experimental E6 harness (\HarnessSha{}), independent Python oracles/model checkers, and CI formal verification (\FormalSha{}, run \CiFormalRunId{}: TLC and Z3).}
\label{tab:formal-status}
\scriptsize
\setlength{\tabcolsep}{2.3pt}
\renewcommand{\arraystretch}{0.80}
\begin{tabularx}{\textwidth}{@{}L{2.35cm}L{1.15cm}L{2.25cm}L{1.2cm}L{2.05cm}L{2.25cm}Y@{}}
\toprule
\textbf{Result} & \textbf{Kind} & \textbf{Scope / Assumptions} & \textbf{Proof} & \textbf{Native / Profile / Oracle} & \textbf{Bounded / Emp.\ Evid.} & \textbf{Remaining limitations} \\
\midrule
Cor.~\ref{cor:non-interference} (Non-Interf.) & Direct cor. & Fixed $z$; syntactic $T$-indep. & Direct & Native (core/comp.); Indep.\ oracle + Z3 CI & E1/E2 (\code{CV1}); 6,144 native Cedar + Z3 tenet-id & Indirect future state shift via agent choice \\
Cor.~\ref{cor:dual} (Dual Proj.) & Direct cor. & Complete aligned context $z$ & Direct & Native (comp.\ diff.); Indep.\ oracle + Z3 CI & E1/E2 + 224-case + Z3 (2 \code{unsat}, 5/5 mut.) & Arbitrary-policy / non-$\mathcal{L}_{\mathrm{det}}$ \& native 64-bit proofs \\
Cor.~\ref{cor:modality} (Tenet Invar.) & Direct cor. & $\mathcal{L}_{\mathrm{det}}$; det.\ canonical emit & Direct & Native (Cedar); Indep.\ oracle + Z3 CI & E1 \code{v4}$\to$\code{v5} byte-id; 6,144 Cedar + Z3 tenet-id & Compiler-wide equiv.\ for arbitrary engines \\
Cor.~\ref{cor:global-safety} (Global Safety) & Comp.\ cor. & Modeled $T_{\mathrm{modeled}}$ (E1--E4 + Prop.~\ref{prop:reservation}); reject/drain & Complete (ind.\ on $T_{\mathrm{modeled}}$) & Native SQLite + E6 (\HarnessSha{}) + Model~B + TLC CI & Model~B (1,026 st./4,853 tr., 3/3 mut.) + TLC \code{ReservationDraining} (2,238 dist.\ st., 3/3 mut.) + E3/E6 & Unmodeled physical faults outside $T_{\mathrm{env}}^{\mathrm{mod}}$; unbounded Lean/TLAPS proof \\
\midrule
Prop.~\ref{prop:envelopes} (Envelopes) & Math.\ prop. & Valid $W(x)\neq\varnothing$; K3 & Complete (ind.) & Native (core); Indep.\ oracle & E1/E2 partial cases (\code{CV3}) & Semantic NL predicate bounds \\
Prop.~\ref{prop:scc-choice} (SCC Choice) & Math.\ prop. & Finite nonempty $\mathcal{A}_N(z)$ & Complete (graph) & Native (SCC \code{choose}); Indep.\ oracle & 8/8 topologies cross-checked & Schema-level tenet precedence syntax \\
Prop.~\ref{prop:bal-reduction} ($\BAL$ Red.) & Cond.\ prop. & Envelope-respecting $\pi_{\mathrm{ag}}$; Prop.~\ref{prop:envelopes} & Complete (case) & Native \code{Harness.preflight} + \code{eval/contrastive\_j4.py} & E5 \code{C2} prose penalty ($19/25,6/25\to0/25$); E5b decomp.; 10/10 auto-\code{J4} tests & Stochastic neural LLMs cannot be unconditionally bounded; live Level~C ablation pending \\
Prop.~\ref{prop:reservation} (Draining Saf.) & Math.\ prop. & 5 substantive props; cont.\ $[t_0,t_1]$; $q_j{>}0$; cond.\ $L_{\mathrm{stuck}}$ & Complete (12-trans.\ + cond.\ liveness) & Native SQLite + E6 (\HarnessSha{}) + 12-trans.\ oracle + TLC CI & 525-st./6,250-tr.\ (4/4 mut.) + TLC \code{ReservationDraining} (2,238 dist.\ st., 3/3 mut.) + E3/E6 & Multi-writer / escrow pools; correlated risk; liveness needs contraction stop \& progress; unbounded Lean/TLAPS \\
Prop.~\ref{prop:alt-support} (Overlap.\ Supp.) & ATMS adapt.~\cite{dekleer1986atms} & Acyclic graph; complete $\mathcal{S}(J)$; no ext.\ def. & Complete (DNF) & Native (NRL Ledger); Indep.\ oracle & E4 5-way ablation (0/380 all, 0/280 active) & Incomplete provenance for LLM rationales \\
\midrule
\textbf{Lem.~\ref{lem:pres-discharge} (Pres.\ Disch.)} & \textbf{Op.\ lemma} & \textbf{Concrete-edge $\mathrm{Invalidates}_{\phi_k}$; 7 classes; Class~5 8-field/sem.\ bind} & \textbf{Case proof ($\mu_k \in 1..7$)} & \textbf{Native (\code{Trusted\-Witness\-Verifier} + Proc.~1b); Oracle + Model~A + TLC CI} & \textbf{28/28 neg.\ + 10/10 reg.\ + Model~A (908 st., 6/6 mut.) + TLC \code{SplitStoreRecovery} (8,876 dist.\ st., 2/2 mut.) + E6} & \textbf{Pen-and-paper + bounded Python/TLC (unbounded Lean/TLAPS proof deferred)} \\
\textbf{Thm.~\ref{thm:comp-coverage} (Comp.\ Coverage)} & \textbf{Cond.\ thm.} & \textbf{Boundary preds only; C1--C4; Lem.~\ref{lem:pres-discharge}; $\Theta$} & \textbf{Complete (concrete suffix ind.)} & \textbf{Native (Proc.~1a--1b + \code{SQLiteSingleUse}); Oracle + Model~A + TLC CI} & \textbf{5 static + CE1--CE6 + 28 neg.\ + 10 reg.\ + 10 single-use + Model~A + TLC \code{SplitStoreRecovery} (8,876 dist.\ st.)} & \textbf{Cross-host single-use; continuous invariants (interlocks); \code{LocalRestart} separate path; unbounded Lean/TLAPS} \\
\textbf{Thm.~\ref{thm:effect-safety} (Effect Pres.)} & \textbf{Cond.\ thm.} & \textbf{Restricted to $T_{\mathrm{effect}}$; E1--E3 (provider oblig.); E4a / E4b} & \textbf{Direct over $T_{\mathrm{effect}}$} & \textbf{Native SQLite (E4a) + E6 RPC (E4b, \HarnessSha{}) + Models~A/B + TLC/SQL CI} & \textbf{E3 (0/150) + 7 cache + E6 F1--F8 + Models~A/B (9/9 mut.) + TLC \code{SplitStoreRecovery} (8,876 dist.\ st., 2/2 mut.) + CI \CiRunId{}} & \textbf{Composes with Prop.~\ref{prop:reservation} via Cor.~\ref{cor:global-safety}; trusted E6 obs.; WAN/OS; unbounded Lean/TLAPS} \\
\bottomrule
\end{tabularx}
\vspace{-4pt}
\end{table*}

\begin{table*}[!t]
\centering
\caption{Audited capability status of \SysName{} and pinned reference evaluation profiles (\RepoUrl{}): native package (\CommitSha{}, \SysVer{}), experimental E6 harness (\HarnessSha{} / \ArtifactSha{}), disposable CI (\ExtSha{}), CI formal verification (\FormalSha{}, run \CiFormalRunId{}), and historical LLM pin (\HistCommitSha{}, \HistSysVer{}).}
\label{tab:kedgespec-status}
\scriptsize
\renewcommand{\arraystretch}{0.81}
\begin{tabularx}{\textwidth}{@{}L{2.85cm}L{0.85cm}L{3.05cm}Y@{}}
\toprule
\textbf{Capability Area} & \textbf{Profile} & \textbf{Artifact / Status} & \textbf{Verified scope and explicit limitations} \\
\midrule
Reference semantics & P1 & Native \CommitSha{} (Local qual.) & YAML$\to$NIR, K3 eval, pairwise + Tarjan SCC \code{preferences.choose}, separated \code{ObligationAutomaton}; portable \code{CORE} passed (CI \CiSpecRunId{}). \\
Cross-plane compiler & P2 & Native \CommitSha{} + Z3 CI \FormalSha{} & Harness + native Cedar (\code{cedarpy 4.12.2}) + OPA preview; 6,144-state native refinement (0 mismatches, 5/5 mutations) + CI Z3 SMT per-policy refinement over unbounded mathematical integers (2 \code{unsat}, tenet-id, 5/5 \code{sat} mut., CI \CiFormalRunId{}); native Proc.~1a \code{check\_static\_coverage}; \code{ANALYSIS\_ONLY} exit~3. \\
Governance lifecycle & P3 & Native \CommitSha{} (Local qual.) & Single POSIX workspace (\code{plan}/\code{approve}/\code{apply}/\code{refresh}/\code{drift}); read-once SHA-256 verification + rollback guard; multi-region rollout \emph{Deferred}. \\
Protected exec.\ (native) & P4 & Native \CommitSha{} (Local qual.) & NEC + fail-closed \code{TrustedWitnessVerifier}/\code{admit\_verified\_witnesses} (28/28 neg.) + \code{SQLiteSingleUseEvidenceStore} (10/10, 4-PID race; safe crash rejection) + read-once cached SQLite (E3, 7/7 cache tests; \code{LocalRestart} separate path); \ExtName{} restart \emph{Ext.\ target unavail.} \\
Protected exec.\ (E6 RPC) & P4--P5 & Exp.\ harness \HarnessSha{} + BMC / TLC CI \FormalSha{} (E4b) & 4-proc loopback Opt.~A RPC (\code{F1}--\code{F8}, 0 viol.) over \CommitSha{} primitives: Control recovery, 6-case equal-epoch ACK, 9-field target recovery receipts (modeled), $q_j{\in}[1,2^{62}{-}1]$, terminal non-reuse, 7-field replay, logical clocks, trusted workload obs.; Python Model~A (908 st./2,556 tr., 6/6 mut.) \& Model~B (1,026 st./4,853 tr., 3/3 mut.) plus CI \code{formal/tla/} TLC specs (61,539 gen./11,114 dist.\ st., 0 viol., 5/5 mut., CI \CiFormalRunId{}); WAN/telemetry/OS/unbounded Lean-TLAPS \emph{Deferred}. \\
External SQL leaf & P4 & Disposable CI (\ExtSha{}) & \code{postgres.reservation.set.v1@1.0} on \ExtName{} \ExtSha{} (CI \CiRunId{}); enterprise enrollment \emph{Deferred}. \\
Aggregate \& reasoning & P5--P6 & Native \CommitSha{} + E6 \HarnessSha{} + TLC CI \FormalSha{} & Native SQLite pool + NRL ledger (E4, 16-case oracle) + 525-state/6,250-trans.\ Prop.~\ref{prop:reservation} checker (4/4 mutants) + CI TLC \code{ReservationDraining.tla} (2,238 dist.\ st., 3/3 mut.) + E6 Proc.~2/4 + automated AST contrastive \code{J4} (\code{eval/contrastive\_j4.py}) \& equal-info/ablation harness; hist.\ E5/E5b integration replay on \HistCommitSha{} (\HistSysVer{}); live Level~C ablation, multi-writer consensus \& distributed TMS \emph{Deferred}. \\
\bottomrule
\end{tabularx}
\vspace{-4pt}
\end{table*}

\end{document}